\documentclass[10pt,twocolumn,letterpaper]{article}

\usepackage[pagenumbers]{wacv}

\usepackage[utf8]{inputenc} %
\usepackage[T1]{fontenc}    %
\usepackage{url}            %
\usepackage{booktabs}       %
\usepackage{amsfonts}       %
\usepackage{nicefrac}       %
\usepackage{microtype}      %
\usepackage{xcolor}         %

\usepackage{graphicx}
\usepackage{amsmath}
\usepackage{amssymb}
\usepackage{algorithm}
\usepackage{algpseudocode}
\usepackage{pifont}
\usepackage{multirow}
\usepackage{soul}        %
\usepackage{pgfplots}    %
\pgfplotsset{compat=1.18}

\newcommand{\cmark}{\textcolor{green!60!black}{\ding{51}}}  %
\newcommand{\pmark}{\textcolor{orange!90!black}{$\triangle$}} %
\newcommand{\xmark}{\textcolor{red!70!black}{\ding{55}}}    %

\definecolor{lightgray}{gray}{0.85}
\sethlcolor{lightgray}

\AtBeginDocument{\crefname{appendix}{Sec.}{Secs.}\Crefname{appendix}{Sec.}{Secs.}}

\definecolor{wacvblue}{rgb}{0.21,0.49,0.74}
\usepackage[pagebackref,breaklinks,colorlinks,allcolors=wacvblue]{hyperref}

\def\wacvPaperID{1121} %
\def\confName{WACV}
\def\confYear{2027}

\title{SynthGD: Leveraging Image Generation for Synthetic Graphic Design Data}

\author{Julian Jorge Andrade Guerreiro \qquad Hideki Nakayama\\
The University of Tokyo\\
{\tt\small \{guerreiro,nakayama\}@nlab.ci.i.u-tokyo.ac.jp}
}

\begin{document}
\AddToHookNext{shipout/foreground}{%
  \put(0pt,\dimexpr-\paperheight+0.2in\relax){\makebox[\paperwidth][c]{%
    \parbox[b]{\textwidth}{\normalfont\scriptsize
      \copyright~2027 IEEE. Personal use of this material is permitted. Permission from IEEE must be obtained for all other uses, in any current or future media, including reprinting/republishing this material for advertising or promotional purposes, creating new collective works, for resale or redistribution to servers or lists, or reuse of any copyrighted component of this work in other works.}}}}
\maketitle

\begin{abstract}
Graphic design can be encountered in a variety of situations in our daily lives, where it is used to attract attention, advertise products, or simply communicate information. Recent generative models have shown promising results in creating graphic designs, but they heavily rely on large amounts of closed-source data. Unlike simple raster images, graphic design data is layered, consisting of an arrangement of various elements, such as images, shapes, or text, which makes it more difficult to collect at scale. Public datasets are small, whereas crawling design templates online is constrained by permission and copyright restrictions. To address this limitation, we propose a data pipeline that leverages state-of-the-art image generation models to create synthetic, structured graphic design data. Specifically, we process raster images of graphic designs created by an image generation model and use an image-to-layer model to decompose the designs into raster elements. After classifying each element as an image, shape or text, we reconstruct text elements by detecting fonts and fitting them with a text renderer. Quantitative and qualitative evaluations, including user studies, confirm that our synthetic data generation approach produces graphic designs on par with real-world references. We further validate that training on our synthetic data improves performance on a downstream task, namely, layout generation. The dataset and code are publicly available at \href{https://julianguerreiro.github.io/synthgd}{\nolinkurl{julianguerreiro.github.io/synthgd}}.
\end{abstract}

\section{Introduction}
\label{sec:intro}

\begin{figure}[t]
  \centering
  \includegraphics[width=\linewidth]{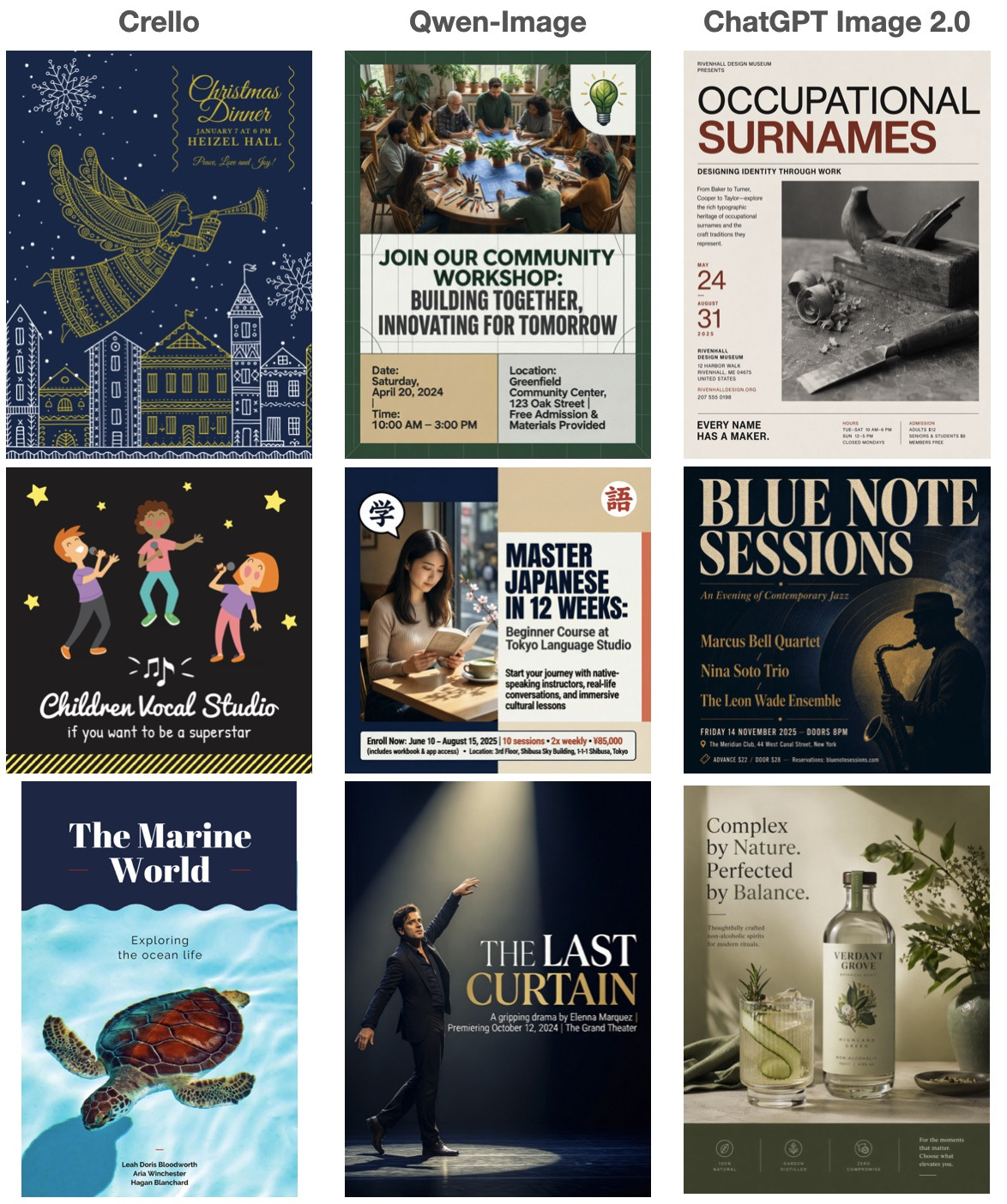}
  \caption{\textbf{Motivation for using synthetic data.} Image generation models, like Qwen-Image~\cite{wu2025qwen_image} and GPT Image 2~\cite{gpt_image_2}, can create raster images of designs on par with the quality of samples in the commonly used graphic design dataset Crello~\cite{yamaguchi2021canvasvae}.}
  \label{fig:motivation}
\end{figure}

\begin{figure*}[t]
  \centering
  \includegraphics[width=\linewidth]{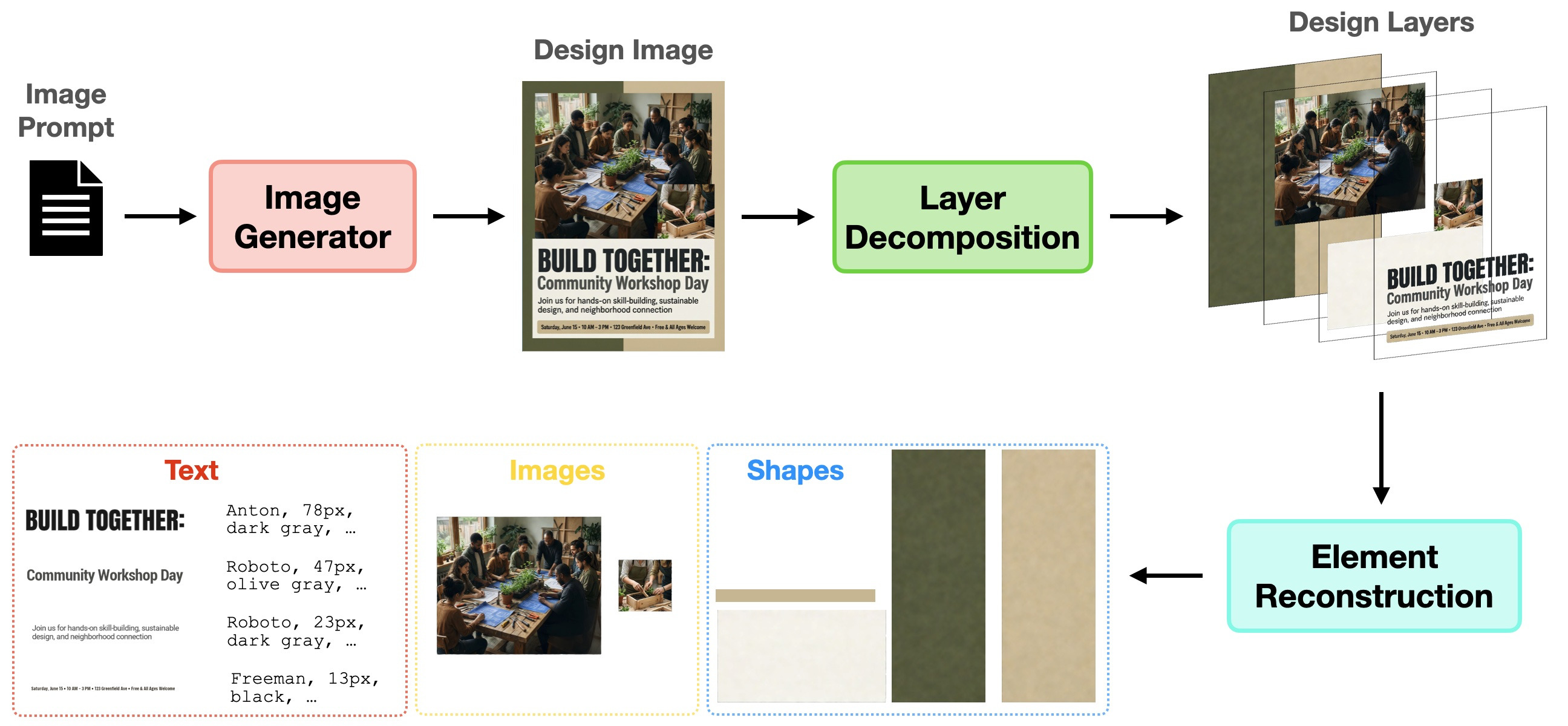}
  \caption{\textbf{Overview of our synthetic graphic design data generation pipeline.} Starting from controllable design prompts, we generate raster graphic designs, decompose them into layers, recover editable elements and typography, and re-render the final structured representation.}
  \label{fig:main_overview}
\end{figure*}

Graphic design appears in many forms of visual communication, including posters, magazine covers, social media graphics and advertisements. Unlike natural images, graphic designs are layered and editable artifacts composed of text, images and shapes, each with its own geometry, rendering order and attributes. Text elements additionally require content and typography, such as font family, size, color and spacing. This structure is lost when a design is stored only as a raster image, limiting research on tasks that require object-level control, including layout~\cite{lin2025elements,chen2025rethinking}, design~\cite{jia2024cole,wang2025designdiffusion,qu2025igd}, poster~\cite{chen2025posta,zhang2025creatiposter,gao2025postermaker,wei2025postercopilot} and infographic generation~\cite{peng2025bizgen}.

However, large, open and fully editable graphic design datasets remain scarce. Many layout and document datasets provide only bounding boxes and element categories~\cite{deka2017rico,zhong2019publaynet,li2020docbank,pfitzmann2022doclaynet}, while content-aware datasets often consider only a background image or merge several elements into one raster layer~\cite{zhou2022composition,hsu2023posterlayout,wang2025sega}. Fully structured datasets, such as Crello~\cite{yamaguchi2021canvasvae} and CreativePSD~\cite{shuai2026psdesigner}, are valuable but relatively small and based on data crawled from the internet. This lack of data remains a major bottleneck for reproducible graphic design research.

Synthetic data offers a scalable alternative and allows the distribution to be controlled through prompts, for example, toward specific formats, domains, dense layouts or multilingual text. Recent image generation models can already produce compelling graphic designs, as illustrated in Figure~\ref{fig:motivation}, but only as raster images without editable elements or typography. Thus, directly using their outputs does not provide the structured data required for graphic design research.

To bridge this gap, we propose \textbf{SynthGD}, an automated pipeline for constructing structured synthetic graphic design datasets. As shown in Figure~\ref{fig:main_overview}, we first generate raster designs from controllable prompts and decompose them into visual layers. We then detect and classify individual elements as images, shapes or text. For text, we recover the content and typography using OCR, font matching and font fitting. Finally, the elements are assembled into a renderer-compatible representation and re-rendered to validate the reconstruction.

Using SynthGD, we construct two datasets, SynthCrello and SynthWiki, containing layered visual elements, text, typography and rendering metadata. We evaluate the generated images, the visual and structural fidelity of their reconstructions, and the recovered elements through quantitative metrics and two user studies. We further show that adding data generated using SynthGD to the training data improves the downstream task of layout generation in both in- and out-of-distribution test settings. Although our approach avoids directly crawling and redistributing design templates, it does not completely eliminate provenance concerns, as the training data of upstream generators is not fully documented.

Our contributions are summarized as follows:
\begin{itemize}
  \item We propose SynthGD, a scalable pipeline that converts generated raster designs into editable layered representations with visual elements, text content, typography and rendering metadata.
  \item We construct SynthCrello and SynthWiki and show through quantitative and human evaluation that their reconstructed designs are comparable to real design data. We will release the datasets and pipeline code to support reproducible research.
  \item We demonstrate that augmenting Crello with SynthGD improves LaDeCo layout generation on both the Crello and LICA~\cite{hirsch2026lica} datasets.
\end{itemize}

\section{Related Work}

\subsection{Layout and Design-related Datasets}
\begin{table*}[t]
\centering
\caption{\textbf{Comparison of openly available graphic design and layout datasets.} Our synthetic design dataset includes element \textit{Content}, provides \textit{Font} information for text, and is split into fully decomposable \textit{Layers}. \textit{No Crawl} indicates that a dataset was created without directly collecting existing design templates. \textit{No Fillers} marks whether the design contents do not contain placeholder text or images. Our pipeline also supports any \textit{Language} that can be rendered by the image generator and is supported by the OCR and font detection model.}
\label{tab:datasets}
\setlength{\tabcolsep}{3.2pt}
\begin{tabular}{llrcccccl}
\toprule
\textbf{Dataset} & \textbf{Source} & \textbf{Size} & \textbf{Content} & \textbf{Fonts} & \textbf{Layers} & \textbf{No Crawl} & \textbf{No Fillers} & \textbf{Language} \\
\midrule
RICO~\cite{deka2017rico}
  & Mobile UIs
  & 72k
  & \xmark
  & \xmark
  & \xmark
  & \xmark 
  & \textcolor{gray}{-}
  & English \\
 
PubLayNet~\cite{zhong2019publaynet}
  & Scientific PDFs
  & 360k
  & \xmark
  & \xmark
  & \xmark
  & \xmark 
  & \textcolor{gray}{-}
  & English \\
 
DocBank~\cite{li2020docbank}
  & Documents
  & 500k
  & \xmark
  & \xmark
  & \xmark
  & \xmark 
  & \textcolor{gray}{-}
  & English \\
 
DocLayNet~\cite{pfitzmann2022doclaynet}
  & Documents
  & 81k
  & \xmark
  & \xmark
  & \xmark
  & \xmark
  & \textcolor{gray}{-}
  & English \\
 
Magazine~\cite{zheng2019content}
  & Magazine layouts 
  & 4k
  & \xmark
  & \xmark
  & \xmark
  & \xmark 
  & \textcolor{gray}{-}
  & English \\

\midrule

CGL~\cite{zhou2022composition}
  & E-commerce ads
  & 60k
  & \pmark
  & \xmark
  & \xmark
  & \xmark 
  & \textcolor{gray}{-}
  & Chinese \\
 
PKU ~\cite{hsu2023posterlayout}
  & E-commerce ads
  & 10k
  & \pmark
  & \xmark
  & \xmark
  & \xmark 
  & \textcolor{gray}{-}
  & Chinese \\

PrismLayers~\cite{chen2025prismlayers}
  & Synthetic graphics
  & 200k
  & \cmark
  & \xmark
  & \cmark
  & \cmark 
  & \cmark
  & English \\
  
GenPoster-100K~\cite{wang2025sega}
  & Graphic posters 
  & 105k
  & \cmark
  & \cmark
  & \pmark
  & \xmark 
  & \xmark
  & English \\
  
\midrule
 
CreativePSD~\cite{shuai2026psdesigner}
  & PSD files
  & 10k
  & \cmark
  & \cmark
  & \cmark
  & \xmark 
  & \cmark
  & Chinese \\

Crello~\cite{yamaguchi2021canvasvae}
  & Graphic designs
  & 23k
  & \cmark
  & \cmark
  & \cmark
  & \xmark 
  & \cmark
  & English \scriptsize\textcolor{gray}{+some Russian} \\

LICA~\cite{hirsch2026lica}
  & Human annotators
  & 1k
  & \cmark
  & \cmark
  & \cmark
  & \cmark
  & \xmark
  & English \\

\textbf{Ours}
  & Synthetic designs
  & $>$100k
  & \cmark
  & \cmark
  & \cmark
  & \cmark 
  & \cmark
  & English \scriptsize\textcolor{gray}{+supports more} \\
 
\bottomrule
\end{tabular}%
\end{table*}

Existing datasets, summarized in Table~\ref{tab:datasets}, can generally be classified into content-agnostic and content-aware datasets. Content-agnostic datasets, like RICO~\cite{deka2017rico} or PubLayNet~\cite{zhong2019publaynet}, only consider the layout of the source data and typically include a type attribute, such as text or image. While datasets like CGL~\cite{zhou2022composition} and PKU~\cite{hsu2023posterlayout} have been described as content-aware, the word \textit{content} refers solely to the background image and does not include the content of any elements to be placed. PrismLayers~\cite{chen2025prismlayers} provides synthetically generated layered design data, where all elements are represented as images, even text elements. On the other hand, GenPoster-100k~\cite{wang2025sega} includes font information but does not provide the fully layered design. Instead, some visual design elements are already combined as a background image. Only Crello~\cite{yamaguchi2021canvasvae}, CreativePSD~\cite{shuai2026psdesigner}, and LICA~\cite{hirsch2026lica} provide graphic design data that include all relevant content and layer information for each design element. However, these datasets are relatively small. Additionally, Crello and CreativePSD were obtained through web crawling, which may raise copyright and ethical concerns. While LICA obtained layered designs through third-party human annotators and reports collecting 1.55M designs, the current public release contains only about 1k layouts~\cite{lica_release2026}. Moreover, LICA and GenPoster-100K include designs with placeholder text such as ``Lorem ipsum'', limiting the semantic usefulness of their text content.

\subsection{Layout and Design Generation Methods}
Early works~\cite{odonavan2014, odonovan2015} tackled automated layout generation for graphic design using rule-based approaches and did not have to rely on large datasets. However, with the success of deep learning, it became apparent that collecting large amounts of data for model training was unavoidable. As layout data from documents (PubLayNet~\cite{zhong2019publaynet}) and UIs (RICO~\cite{deka2017rico}) became available, various content-agnostic layout generation approaches~\cite{inoue2023layoutdm, gupta2021layouttransformer, feng2023layoutgpt, chai2023layoutdm, tang2024layoutnuwa, guerreiro2024layoutflow} started to emerge. At the same time, other work~\cite{zhou2022composition,hsu2023posterlayout} started focusing on conditioning layout generation on a background image, particularly for advertisement posters. Due to limited data, training a full graphic layout or design generation model that can consider multiple elements and layers still remains challenging. While Crello has been used to train various models~\cite{lin2025elements,lin2026relayout,patnaik2025aesthetiq,inoue2024opencole}, works such as LaDeCo~\cite{lin2025elements} and Graphist~\cite{cheng2025graphic} have demonstrated that openly available data remains insufficient and increasing dataset size leads to significant improvements in performance. This lack of data affects various works that tackle similar tasks, such as design generation~\cite{jia2024cole,wang2025designdiffusion,qu2025igd}, poster generation~\cite{chen2025posta,zhang2025creatiposter,gao2025postermaker,wei2025postercopilot} or infographic generation~\cite{peng2025bizgen}. All of these works rely on in-house and unpublished datasets, making it impossible to reproduce results and slowing further progress in the field for researchers without access to private data. To address the need for more openly available data, we propose a data generation pipeline that could enable more research in these areas.

\section{Generating Synthetic Graphic Design Data}

As illustrated in Figure~\ref{fig:main_overview}, our data generation pipeline can be divided into three stages: an image generation step, a layer decomposition step and an element reconstruction step. While the first two parts are mainly handled by large pre-trained models, the final element reconstruction stage requires a series of more complex sub-steps to recover structured, editable graphic design data.

\begin{figure*}
  \centering
  \begin{subfigure}{0.38\linewidth}
    \includegraphics[width=\linewidth]{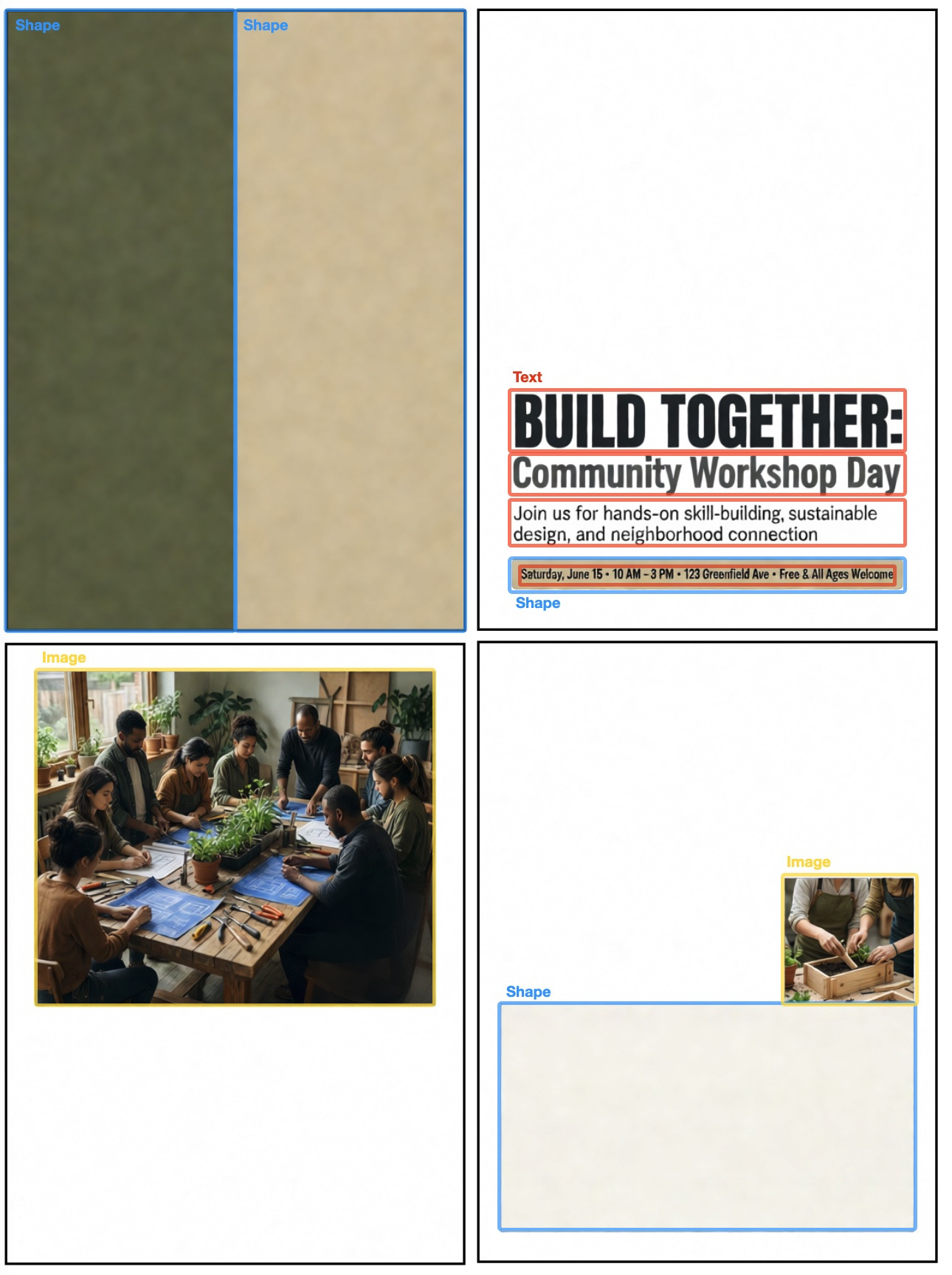}
    \caption{Element Detection}
    \label{fig:elem_detection}
  \end{subfigure}
  \hfill
  \begin{subfigure}{0.55\linewidth}
    \includegraphics[width=\linewidth]{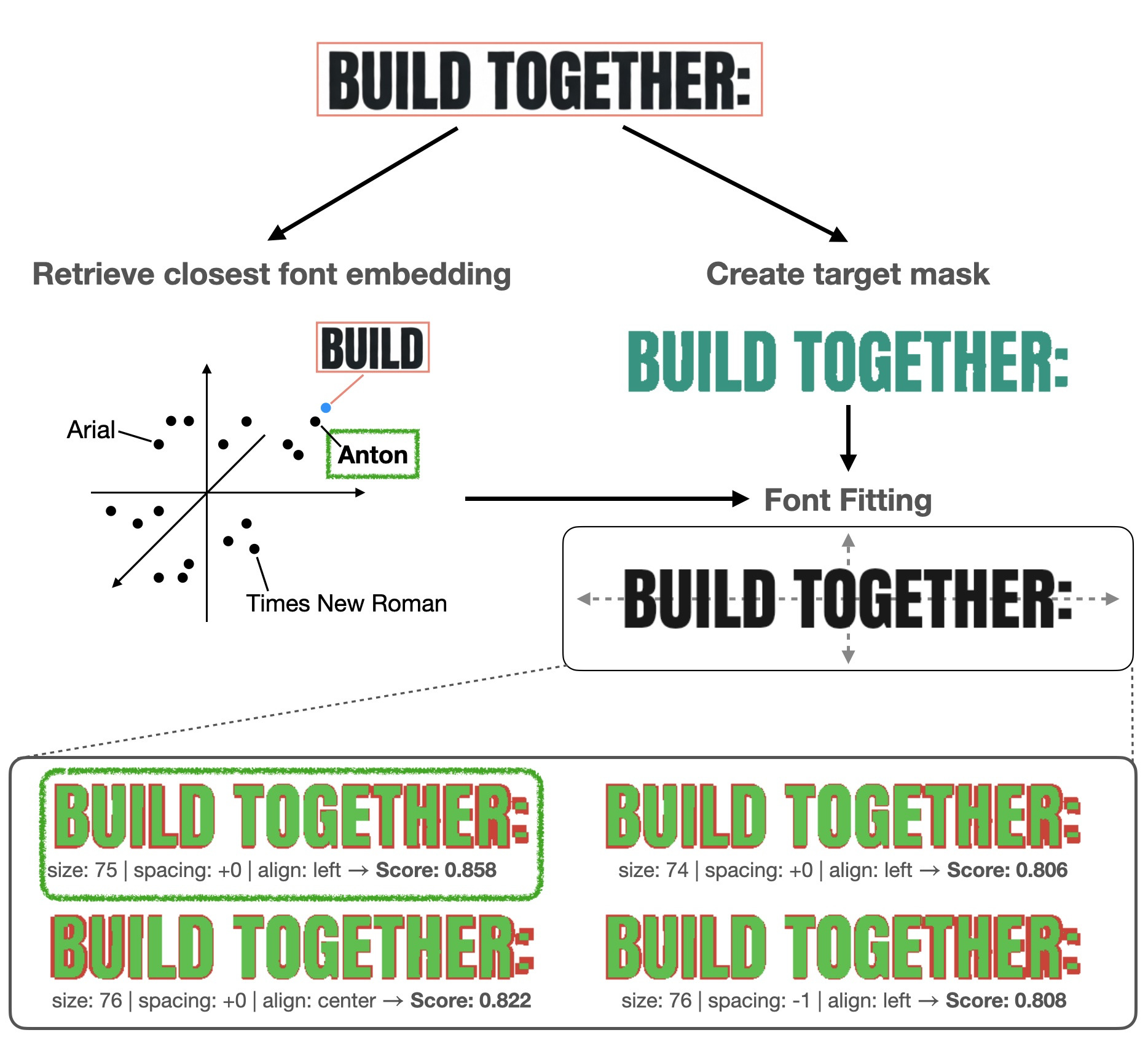}
    \caption{Font Reconstruction}
    \label{fig:font_reconstruction}
  \end{subfigure}
  \caption{\textbf{Overview of the Element Reconstruction stage.} (a) During the Element Detection stage, elements are first identified in every layer and are then categorized into text, shapes or images. (b) Given the cropped image of text, we first identify the font family and search over various font settings to fit the rendered text to the target mask.}
  \label{fig:elem_rec}
\end{figure*}

\subsection{Design Image Generation}
In the first stage, we leverage state-of-the-art image generation models to produce raster images of graphic designs, which serve as the basis for the dataset. Ultimately, we aim to reconstruct the generated raster image as closely as possible using the decomposed elements obtained through the subsequent steps. The generated images can be seen as an upper bound on quality, and it is thus essential to ensure that the output images produce aesthetically pleasing designs. Therefore, choosing an image generation model that reliably produces legible text is crucial.

Since image generation models are likely trained on a large number of graphic design images of varying quality, it is necessary to steer the generation toward high-quality designs by choosing appropriate input prompts. In particular, we find a large gap in prompting between open-weight and closed-source image generation models. While open-weight models, such as Qwen-Image~\cite{wu2025qwen_image}, require detailed prompts explicitly specifying all the text that should be included in the design, the closed-source model GPT Image 2 can produce graphic design images based on a short topic sentence. Therefore, we employ different prompting strategies depending on the image generation model. The exact prompts are provided in \cref{sec:supp_prompting} of the Supplementary Material.

\subsection{Layer Decomposition}
After generating the raster image, the flat design is decomposed into a set of visual layers. Ideally, we would isolate each element into its own layer according to its rendering order. In practice, however, we use the layer decomposition model Qwen-Image-Layered~\cite{yin2025qwenlayered}, which requires specifying the number of layers in advance. Still, we observe that the model tends to separate the original image into layers with non-overlapping elements. Therefore, we follow the recommended four-layer setting, in which the first layer typically contains the background and the last two layers contain text.

\begin{table*}[t]
\centering
\caption{\textbf{Quantitative evaluation of generated and reconstructed designs.} The \textit{MLLM Judge} scores are obtained using GPT-5~\cite{openai2025gpt5} following the rubric proposed in \cite{jia2024cole,inoue2024opencole}. We evaluate the generated images before and after processing with our pipeline. \textit{RGB $L_1$} measures the difference between the generated and reconstructed images, while \textit{Font Fit} and \textit{$\alpha$-IoU} evaluate the recovery of typography and element masks, respectively. Except for the MLLM Judge, which is based on 1000 random samples, metrics are calculated on the entire dataset.}
\label{tab:quant_results}
\begin{tabular}{l l c c c c c}
\toprule
& & \textbf{Generation} & \multicolumn{2}{c}{\textbf{Reconstruction}}& \multicolumn{2}{c}{\textbf{Decomposition}}\\
\cmidrule(lr){3-3}
\cmidrule(lr){4-5}
\cmidrule(lr){6-7}
\textbf{Dataset} & \textbf{Subset}
& MLLM Judge$\uparrow$
& MLLM Judge$\uparrow$
& RGB $L_1$$\downarrow$
 &Font Fit$\uparrow$& $\alpha$-IoU$\uparrow$ \\
\midrule

\multirow{1}{*}{\textit{Crello \scriptsize\textcolor{gray}{(Reference)}}}
& \textit{Random}  & \textit{37.79} & \textit{37.79} & --  &--& -- \\

\midrule

\multirow{6}{*}{SynthCrello}
& \textcolor{gray}{Short Description}  & \textcolor{gray}{36.85}          & --             & --              &--& -- \\
& Long Description   & 39.19          & 36.22          & 13.76           &\textbf{0.677}&  \textbf{0.744} \\
& Base Prompt        & 41.41          & 38.00          & \textbf{12.50}  &0.540&  0.691 \\
& Formatted Prompt   & \textbf{41.61} & \textbf{38.09} & 14.21           &0.575&  0.703\\
& Detailed Prompt    & 41.53          & 37.67          & 14.38           &0.558&  0.728\\
& Long Text Prompt   & 41.41          & 37.74          & 14.56           &0.546&  0.727\\

\midrule

\multirow{3}{*}{SynthWiki}
& Initial Prompt     & 43.18          & 41.65          & \textbf{14.40}  &0.548& \textbf{0.738} \\
& Refined Prompt     & \textbf{43.71}          & 41.29          & 26.79  &0.526& 0.731 \\
& Flat Designs       & 43.44          & \textbf{42.65}          & 24.02  &\textbf{0.580}&  0.692\\

\bottomrule
\end{tabular}
\end{table*}

\subsection{Element Reconstruction}

Based on the design image and its layers, the final element reconstruction stage includes detecting, grouping and classifying elements as well as obtaining any information required to fully reconstruct the design image with a graphics renderer. For text, in particular, we are interested in estimating all relevant font-related information. As a result, the element reconstruction represents the most involved stage and can be further broken down into three sub-stages. In the following, we focus on high-level descriptions but provide more technical details in \cref{sec:supp_reconstruction}.

\paragraph{Detecting Design Elements}
Given the layers from the previous step, the element detection sub-stage aims to identify elements, output bounding boxes and classify each element into one of three categories: image, shape or text. Since the layer decomposition has already roughly separated elements into non-overlapping regions, images and shapes can typically be identified by simply looking at connected regions in each layer. In order to differentiate between images and shapes, we use various image statistics, such as the Laplacian variance, spectral slope and Canny edge detection~\cite{canny}, to assign flat, low-textured and monochrome elements to shapes and treat the remaining non-text elements as images. 

Text elements are identified using Optical Character Recognition (OCR), which provides word-level bounding-box predictions. While in a perfect setting, it would be sufficient to apply OCR only to the layer images, we also run the OCR model on the original design image for greater robustness. In practice, due to the fixed output resolution of the Qwen-Image-Layered model, smaller text can become illegible in layer images, but can still be captured by OCR in the original design image. In a subsequent step, the word-level bounding boxes are combined into groups of text that visually and semantically belong together. We experimented with heuristic approaches based on bounding-box proximity and size, but found that leveraging a multimodal large language model, such as Qwen3-VL~\cite{bai2025qwen3_vl}, yielded highly reliable semantic annotations. In addition to the text grouping information, we also prompt the model to estimate font metrics, such as font size or color. Although the outputs tend to be imprecise, they provide a rough starting point for the next sub-stage. Overall, the metadata provided by the vision-language model helps the method leverage semantic information that would otherwise be hard to capture, such as hierarchical text groupings.

\paragraph{Matching and Fitting Fonts}
For each detected text element, the pipeline estimates the font family and related typographic attributes needed to reproduce the original design's appearance. Font matching links observed text crops to candidate fonts from an available font collection, while font fitting adjusts the rendering parameters so that the selected font aligns with the observed text geometry and visual footprint.

As illustrated in Figure~\ref{fig:elem_rec}, the retrieved closest matching font is rendered multiple times and compared against a pixel target mask. We use a coarse-to-fine hierarchical grid search over the top-$k$ retrieved font candidates, font size, letter spacing, line height, text alignment, and small positional offsets. A coarse geometry pass first retains the most promising font-size pairs, and a pixel-level search then optimizes the remaining rendering parameters. Based on a fitting score that considers various aspects, such as the absolute error and IoU (\cref{sec:supp_font_fitting}), we choose the font metrics with the highest score. The fitting score also enables us to filter out any designs where it is hard to find a suitable font (\cref{sec:supp_yield}).

\subsection{Rendering the Design}
The final stage assembles the recovered elements into a renderer-compatible design representation and renders the full design image. Text elements are rendered with matched and fitted typography, while non-textual visual regions are reinserted into the composition based on their recovered geometry and layer ordering. The rendered output can then be compared with the original generated image to assess how much of the visual appearance and structure has been recovered.

\section{Experiments}
To verify the effectiveness of SynthGD, we systematically conduct experiments evaluating each step of the pipeline. 
First, we verify our main assumption that image generation models produce images of designs at the same level of quality as those in a real dataset. Then, we evaluate how well our pipeline can obtain structured representations and reconstruct the generated design images. Lastly, we demonstrate that our synthetic data can be used for a downstream task, specifically Layout Generation.

\subsection{Implementation Details}
For the image generation stage, we evaluate two different models: the open-weight Qwen-Image-2512~\cite{wu2025qwen_image} and the closed-source GPT Image 2~\cite{gpt_image_2}. Since the two models process prompts differently, we use model-specific prompting strategies. For layer decomposition, we employ Qwen-Image-Layered~\cite{yin2025qwenlayered}. The element reconstruction stage uses PaddleOCR 3.3~\cite{cui2025paddleocr30technicalreport} for text detection and the open-source font recognition model Lens~\cite{mixfont_lens_2026} to embed text crops and retrieve candidate fonts. Lens supports 983 font families, which we use as the font vocabulary for our experiments. Owing to varying GPU availability, we used multiple GPU types. On an NVIDIA GH200, our pipeline takes about 100 seconds per design. We provide additional information, including the GPUs we used and a full breakdown of inference costs, in \cref{sec:supp_implementation}.

\paragraph{Synthetic Datasets}
We create two synthetic datasets, each of which can be further split into smaller subsets. The first dataset, \textbf{SynthCrello}, was generated based on prompts derived from Crello. Specifically, we use Qwen3-VL-30B-A3B-Instruct~\cite{bai2025qwen3_vl} to extract three types of descriptions from Crello images:
\begin{itemize}
    \item \textbf{Long Description:} A detailed description of the design, including the contained text and the main visual elements.
    \item \textbf{Short Description:} A concise two-to-three-sentence description of the topic and visual style.
    \item \textbf{Base Prompt:} A one-sentence topic used together with a simple image generation prompt.
\end{itemize}
In addition to these description levels, we use the base prompt with four prompt templates to investigate the impact of different prompt structures. Using Qwen-Image-2512, we obtain more than 127k synthetic design images, roughly five times the size of the Crello dataset.

For the second dataset \textbf{SynthWiki}, we collect selected Wikipedia article titles and category names using the Wikimedia API~\cite{wikimedia_api_2026} and use them as design topics to prompt GPT Image 2. In total, SynthWiki contains around 10k generated design images across three different prompt formats. We provide additional dataset details and examples in \cref{sec:supp_dataset,sec:supp_qualitative}.
\begin{table}[t]
\centering
\caption{\textbf{Comparative user-study results.} We randomly select 20 samples from each dataset, totaling 60 comparisons performed by each of the 25 participants. The \hl{most picked method} is highlighted in gray. The pick rate refers to the highlighted method.}
\label{tab:user_comparison}
\setlength{\tabcolsep}{5.0pt}
\begin{tabular}{l l r}
\toprule
\textbf{Comparison} &  \textbf{Picks (Ties)} & \textbf{Pick Rate} \\
\midrule
SynthCrello vs. \hl{Crello}     & 226/\hl{241} (33) & 51.6\% \\
\hl{SynthWiki } vs. Crello       & \hl{237}/231 (32) & 50.6\% \\
\hl{SynthWiki } vs. SynthCrello & \hl{242}/226 (32) & 51.7\% \\
\bottomrule
\end{tabular}
\end{table}

\begin{table}[t]
\centering
\caption{\textbf{Decomposition user-study results.}
  Eight annotators with design experience each manually reviewed a total of 939 design elements and rated each design on a scale from 1 to 5.}
\label{tab:user_decomposition}
\setlength{\tabcolsep}{4pt}
\begin{tabular}{@{}l c c c c c@{}}
\toprule
& \textbf{Design} & \multicolumn{4}{c}{\textbf{Element Acceptance} (\%)} \\
\cmidrule(lr){2-2}\cmidrule(lr){3-6}
\textbf{Source} & Score$\uparrow$ & Overall$\uparrow$ & Text$\uparrow$ & Image$\uparrow$ & Shape$\uparrow$ \\
\midrule
Crello & \textbf{4.39} & \textbf{96.1} & 93.0 & 92.0 & \textbf{98.7} \\
SynthCrello & 4.38 & 95.3 & \textbf{93.2} & \textbf{95.8} & 97.9 \\
SynthWiki & 3.89 & 89.1 & 89.8 & 84.6 & 89.5 \\
\bottomrule
\end{tabular}
\end{table}

\begin{figure*}[t]
  \centering
  \includegraphics[width=\linewidth]{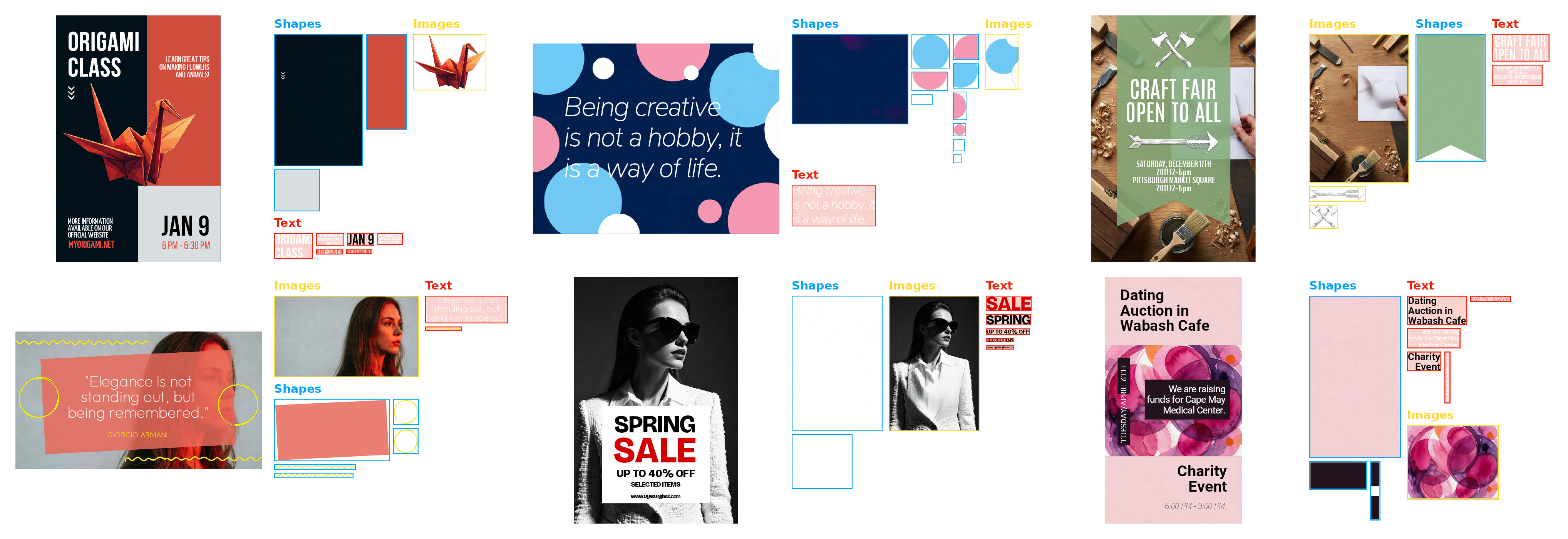}
  \vspace{0.5em}
  \includegraphics[width=\linewidth]{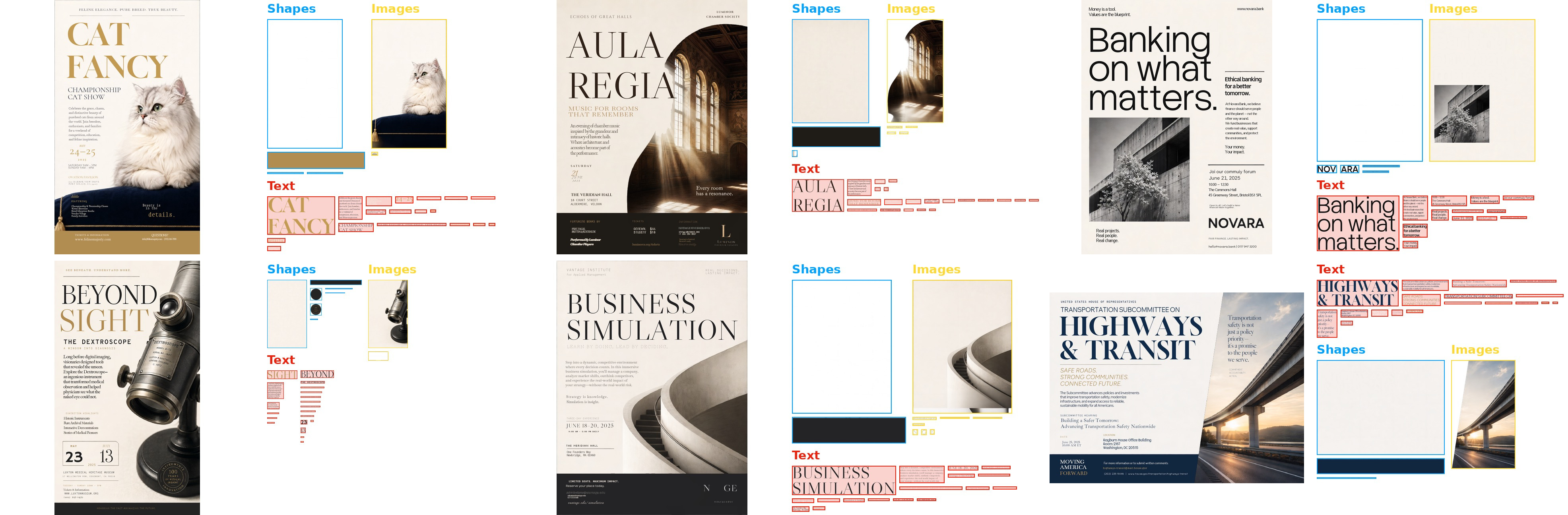}
  \caption{\textbf{Qualitative examples obtained with our synthetic graphic design pipeline.} We show the final design and its decomposed elements by categories. Every text element is rendered according to the font information obtained through the font reconstruction stage.}
  \label{fig:qual_results}
\end{figure*}

\subsection{Generated Design Image Quality}
To verify our motivation, that image generation models are able to create raster images of designs on par with the current Crello dataset, we use an MLLM-as-a-Judge approach, following OpenCOLE~\cite{inoue2024opencole} (\cref{sec:supp_judge}). As shown in the \textit{Generation} column of Table~\ref{tab:quant_results}, all generated images, with the exception of short descriptions, produce a better MLLM Judge score than the Crello reference. As SynthWiki appears to outperform SynthCrello by around 2 points, GPT Image 2 seems to create designs that are better aligned with the MLLM judge ratings. Due to poor performance on the short-description prompts, we decided not to proceed with the generated images in subsequent steps.

\subsection{Synthetic Structured Data Quality}
\paragraph{Reconstruction Quality}
Having established the quality of the generated design images, we next evaluate how much of this quality is preserved when converting them into structured, editable representations. In Table~\ref{tab:quant_results}, reconstruction reduces the MLLM Judge score of SynthCrello by around 3 points. Nevertheless, all reconstructed SynthCrello variants receive scores between 36.22 and 38.09 and, except for the long-description setting, remain close to or above the Crello reference score. The decrease is smaller for SynthWiki, whose reconstructed designs retain scores well above the Crello reference. These results show that most of the visual quality of the generated images is preserved throughout the reconstruction pipeline. \cref{sec:supp_validation} validates the pipeline stages on Crello.

However, reconstructing a visually similar raster image alone does not guarantee that the recovered representation is useful as structured graphic design data. We therefore complement the MLLM Judge score and RGB $L_1$ distance with two metrics that more directly evaluate the element reconstruction. The $\alpha$-IoU evaluates the decomposition via the soft IoU~\cite{suzuki2025layerd} between each layer's alpha and the rendered alpha of its recovered elements (see \cref{sec:supp_recon_metrics}). The font-fitting score compares each fitted text rendering with its target text mask and evaluates whether the recovered typography reproduces the original text geometry.

For SynthCrello, $\alpha$-IoU ranges from 0.691 to 0.744, while the font-fitting score ranges from 0.540 to 0.677. The long-description setting performs best on both metrics, suggesting that more detailed prompts lead to designs whose visual elements and typography can be recovered more reliably. For SynthWiki, the initial-prompt setting obtains the highest $\alpha$-IoU of 0.738, whereas the flat-design setting achieves the highest font-fitting score of 0.580. Notably, the prompting strategy that produces the highest MLLM Judge score does not necessarily yield the best structural reconstruction. This difference highlights why generation quality, visual reconstruction quality, decomposition quality and font fitting provide complementary views of the pipeline.

\paragraph{Comparative User Study}
Finally, we verify that our synthetic data also holds up under human evaluation. We conduct a comparative user study (\cref{sec:supp_user_comparison}) with 25 participants and 1,500 pairwise judgments. Participants compare original Crello designs, reconstructed SynthCrello designs and reconstructed SynthWiki designs. Table~\ref{tab:user_comparison} reports the pick rate among non-tied responses. All three comparisons are close to an even split. Crello is preferred over SynthCrello in 51.6\% of the non-tied comparisons, while SynthWiki is preferred over Crello and SynthCrello in 50.6\% and 51.7\% of the comparisons, respectively. Thus, participants do not show a clear overall preference for real over synthetic data. Together with the quantitative results, this indicates that the reconstructed synthetic designs are comparable in perceived quality to the real Crello reference.
\begin{table*}[t]
\centering
\caption{\textbf{Layout generation results on the Crello and LICA test sets.} Following the architecture and settings in LaDeCo~\cite{lin2025elements}, we investigate if adding SynthGD to the training process improves performance. The \textit{MLLM Judge} scores and \textit{Layout Metrics} follow LaDeCo, while we also report glyph-level metrics that evaluate rendered text rather than bounding boxes alone. \textit{T-Ov.\ } measures the overlap of rendered text pixels, and \textit{Box.\ } measures how much text overflows out of its predicted layout box. \textit{Reference} rows are the ground-truth layouts, scored with the same metrics. Bold denotes the better of the two generated results per metric.}
\label{tab:downstream_layout}
\setlength{\tabcolsep}{4.5pt}
\begin{tabular}{@{}c l c c c c c c c c@{}}
\toprule
& & \textbf{MLLM Judge} & \multicolumn{5}{c}{\textbf{Layout Metrics}} & \multicolumn{2}{c}{\textbf{Rendered Text}} \\
\cmidrule(lr){3-3}\cmidrule(lr){4-8}\cmidrule(lr){9-10}
\textbf{Test Data} & \textbf{Training Data} & Total$\uparrow$ & Val.$\uparrow$ & Ove.$\downarrow$ & Ali.$\downarrow$ & Und.$_l\uparrow$ & Und.$_s\uparrow$ & T-Ov.$\downarrow$ & Box.$\downarrow$ \\
\midrule

\multirow{3}{*}{Crello}
  & \textit{Reference}
    & \textit{35.27} & \textit{0.9265} & \textit{0.0768} & \textit{0.0015} & \textit{0.6848} & \textit{0.6732} & \textit{0.1043} & \textit{0.1122} \\
\cmidrule(lr){2-10}
  & Crello
    & 29.00 & 0.9326 & \textbf{0.0809} & 0.0012 & 0.7018 & 0.6670 & 0.2618 & 0.1528 \\
  & Crello + SynthGD
    & \textbf{30.26} & \textbf{0.9365} & 0.0907 & \textbf{0.0010} & \textbf{0.7258} & \textbf{0.7087} & \textbf{0.2386} & \textbf{0.1086} \\

\midrule

\multirow{3}{*}{LICA}
  & \textit{Reference}
    & \textit{36.13} & \textit{0.9445} & \textit{0.0169} & \textit{0.0001} & \textit{0.9264} & \textit{0.8668} & \textit{0.0239} & \textit{0.0110} \\
\cmidrule(lr){2-10}
  & Crello
    & 29.62 & \textbf{0.9311} & \textbf{0.0580} & 0.0004 & 0.7759 & 0.7202 & 0.2105 & 0.1644 \\
  & Crello + SynthGD
    & \textbf{30.99} & 0.9274 & 0.0668 & 0.0004 & \textbf{0.8156} & \textbf{0.7685} & \textbf{0.1845} & \textbf{0.0656} \\

\bottomrule
\end{tabular}
\end{table*}

\paragraph{Decomposition User Study}
While the comparative study evaluates the complete rendered designs, our second user study (\cref{sec:supp_user_decomposition}) focuses specifically on whether the decomposition produced valid, reusable elements. Eight raters with design experience each review 20 designs per source, yielding 7,512 element reviews. As shown in Table~\ref{tab:user_decomposition}, SynthCrello nearly matches Crello both in mean design score and overall element acceptance. On the other hand, SynthWiki achieves only a mean design score of 3.89 with an overall element acceptance rate of 89.1\%. The most common issue noted by the raters for SynthWiki is poor typography, likely due to the higher number of smaller text elements. Still, every element category achieves an acceptance rate above 84\%. These findings support the conclusion that the recovered layers are not only visually faithful after rendering but also judged to be valid individual design elements.

\paragraph{Qualitative Results}
The qualitative examples in Figure~\ref{fig:qual_results} further support the quantitative results. The reconstructions preserve the overall appearance while recovering shapes, images, text and typography. They also recover complex elements such as partial circles and wavy lines. Additional examples and failure cases are provided in \cref{sec:supp_qualitative,sec:supp_failures}.

\subsection{Downstream Task Evaluation}

Finally, we investigate whether the reconstructed designs are useful as training data for a downstream task. Specifically, we follow LaDeCo~\cite{lin2025elements}, a layout generation model, and train the same architecture with the same hyperparameters on Crello alone and on Crello together with synthetic data obtained via SynthGD (mixture and training budgets in \cref{sec:supp_ladeco_settings}). As shown in Table~\ref{tab:downstream_layout}, we evaluate the generated designs using the same metrics as LaDeCo. However, for the MLLM-as-a-Judge scores, we updated the model to GPT-5. Since the layout metrics operate only on bounding boxes, we also measure the actual text mask overlap and the fraction of rendered text outside its predicted box.

In addition to the Crello test set, we verify the generalization capabilities of the trained models on LICA~\cite{hirsch2026lica}, which is out-of-distribution (\cref{sec:supp_lica}). Adding SynthGD improves the MLLM Judge score on both test sets. We also observe consistent improvements in underlay placement and rendered text. Similarly, the fraction of text outside its predicted box decreases from 0.1528 to 0.1086 on Crello and from 0.1644 to 0.0656 on LICA, whereas the bounding-box overlap slightly worsens. Overall, the results show that adding SynthGD improves the visual quality and several important layout properties. More details can be found in \cref{sec:supp_downstream_layout}.

\section{Limitations and Ethical Considerations}
While we demonstrate the effectiveness and usefulness of SynthGD, several areas for improvement remain for future work, such as better layer separation or typography recovery. 

Unlike template crawling, SynthGD does not redistribute existing designs (\cref{sec:supp_diversity}). However, synthetic data does not resolve all concerns about data provenance. Upstream generators may rely on data with unclear licenses or consent, while SynthCrello derives topics from Crello. In the future, these concerns could be reduced by using generators trained on images obtained with permission, such as Adobe Firefly~\cite{adobe_firefly_training} and FIBO~\cite{gutflaish2025fibo}. We tested FIBO for this purpose but found its graphic design quality insufficient, particularly for text generation. For the data release, we will document the data sources and relevant upstream terms, screen for sensitive content, and support removal requests. We discuss the additional limitations and licensing of SynthGD in more detail in \cref{sec:supp_limitations,sec:supp_licensing}.

\section{Conclusion}
Our results show that generated designs can be transformed into editable data on par with existing design datasets. The reconstructions match real references in human evaluations, while training with the resulting data improves layout generation both in-domain and out-of-domain. While SynthGD represents an important first step toward making design data more accessible, we expect that stronger backbone models will further improve the quality of the generated outputs. We also see potential for SynthGD to support other downstream tasks in the future.

\clearpage
\section*{Acknowledgements}
This work was supported by JSPS KAKENHI Grant Numbers JP23K28139 and JP25H01149.

{
    \small
    \bibliographystyle{ieeenat_fullname}
    \bibliography{main}
}

\renewcommand{\dblfloatpagefraction}{0.6}
\setcounter{dbltopnumber}{3}
\twocolumn[\centering\Large\bfseries Supplementary Material\vspace{1.5em}]
\appendix

\newcommand{\promptbox}[2]{%
\par\medskip\noindent
\colorbox{black!5}{%
  \begin{minipage}{\dimexpr\linewidth-2\fboxsep\relax}%
  \vspace{2pt}%
  {\footnotesize\textbf{#1}}\par\vspace{2pt}%
  {\footnotesize\ttfamily\raggedright #2\par}%
  \vspace{2pt}%
  \end{minipage}}\par\medskip%
}

\definecolor{basehl}{HTML}{FFD9CC}   %
\definecolor{fmthl}{HTML}{CDE7F0}    %
\definecolor{dethl}{HTML}{FFEDA1}    %
\definecolor{lnghl}{HTML}{CDEBC8}    %
\DeclareRobustCommand{\hlbase}[1]{{\sethlcolor{basehl}\hl{#1}}}
\DeclareRobustCommand{\hlfmt}[1]{{\sethlcolor{fmthl}\hl{#1}}}
\DeclareRobustCommand{\hldet}[1]{{\sethlcolor{dethl}\hl{#1}}}
\DeclareRobustCommand{\hllng}[1]{{\sethlcolor{lnghl}\hl{#1}}}
\DeclareRobustCommand{\tagbase}{\colorbox{basehl}{Base}}
\DeclareRobustCommand{\tagfmt}{\colorbox{fmthl}{Formatted}}
\DeclareRobustCommand{\tagdet}{\colorbox{dethl}{Detailed}}
\DeclareRobustCommand{\taglng}{\colorbox{lnghl}{Long-Text}}

\noindent
This supplementary material is organized in five parts.
The \textbf{dataset} (\cref{sec:supp_dataset,sec:supp_diversity,sec:supp_ethics})
documents what we release, how diverse it is, and under which terms, while \textbf{pipeline details} (\cref{sec:supp_prompting,sec:supp_reconstruction,sec:supp_implementation})
expand the method description of the main paper stage by stage.
\textbf{Additional experiments}
(\cref{sec:supp_validation,sec:supp_judge,sec:supp_user_study,sec:supp_downstream_layout})
follow the same order as the experiments in the main paper.
\textbf{Analysis} (\cref{sec:supp_failures,sec:supp_limitations}) collects the
failure modes and the scope limits of the current pipeline. Finally,
\textbf{qualitative results} (\cref{sec:supp_qualitative}) show curated and
randomly sampled reconstructions.

\section{Dataset Details and Statistics}
\label{sec:supp_dataset}

\subsection{SynthCrello}
\paragraph{SynthCrello composition.}
SynthCrello reuses the $21{,}195$ designs of the Crello~\cite{yamaguchi2021canvasvae} training and validation splits as topic anchors. For each anchor, we generate one design per prompt variant, yielding six subsets of equal cardinality ($6 \times 21{,}195 = 127{,}170$ images in total). The short-description subset is dropped after the generation-quality evaluation in Table~2 of the main paper, and the reconstruction pipeline is run on the $19{,}372$ training anchors from the remaining five subsets, yielding the $96{,}860$ structured designs over which the statistics below are computed.

\Cref{tab:supp_dataset_stats} summarizes the element-level statistics of the reconstructed designs. Across the five SynthCrello subsets, the average design contains between $7.81$ and $9.44$ elements, with the long-description subset producing the densest designs, and more than $98\%$ of their designs fall within the $\leq 25$-element cap that is commonly used for training layout generation models. The text element count is stable across prompt variants (between $3.50$ and $3.93$ text blocks per design on average), suggesting that prompt structure primarily affects the visual rather than the textual density of the generated designs. The SynthWiki subsets are considerably denser, averaging $20.91$ to $28.46$ elements and $13.60$ to $17.81$ text blocks per design, so only $41.1\%$ to $79.9\%$ of them stay within the same cap.

\begin{table*}[t]
\centering

\caption{\textbf{Element statistics of the released SynthGD subsets.} For every subset, we report the number of reconstructed designs, the mean and median number of elements per design, the mean number of elements of each type, the fraction of designs within the $\leq 25$-element cap commonly used to train layout generation models, and the fraction retained by the quality gates described in \cref{sec:supp_yield}. Statistics are computed over the complete reconstructed train subsets. Crello is listed as a reference.}
\label{tab:supp_dataset_stats}
\setlength{\tabcolsep}{3.5pt}
\begin{tabular}{llrcrrrrr}
\toprule
& & & \multicolumn{1}{c}{Elements/design} & \multicolumn{3}{c}{Mean per design} & & \\
\cmidrule(lr){4-4}\cmidrule(lr){5-7}
\textbf{Dataset} & \textbf{Subset} & \textbf{Designs} & mean (med.) & Text & Image & Shape & $\leq 25$ (\%) & Kept (\%) \\
\midrule
\textit{Crello} & Train Set & \textit{19{,}372} & \textit{10.69 (10)} & \textit{4.24} & \textit{0.91} & \textit{5.53} & \textit{97.5} & \textit{--} \\
\midrule
\multirow{5}{*}{SynthCrello}
& Long Description  & 19{,}372 & 9.44 (8) & 3.70 & 2.81 & 2.93 & 98.2 & 91.8 \\
& Base Prompt       & 19{,}372 & 8.14 (7) & 3.69 & 3.74 & 0.70 & 99.0 & 88.8 \\
& Formatted Prompt  & 19{,}372 & 7.81 (7) & 3.50 & 3.31 & 1.00 & 99.1 & 89.4 \\
& Detailed Prompt   & 19{,}372 & 8.05 (7) & 3.73 & 3.36 & 0.96 & 99.3 & 88.1 \\
& Long Text Prompt  & 19{,}372 & 8.33 (7) & 3.93 & 3.43 & 0.97 & 99.1 & 87.5 \\
\midrule
\multirow{3}{*}{SynthWiki}
& Initial Prompt    &  5{,}050 & 28.46 (28) & 16.31 & 6.63 & 5.52 & 41.1 & 70.1 \\
& Refined Prompt    &  2{,}010 & 20.91 (20) & 13.60 & 4.09 & 3.22 & 79.9 & 49.2 \\
& Flat Designs      &  2{,}216 & 25.97 (25) & 17.81 & 2.93 & 5.23 & 51.5 & 68.6 \\
\bottomrule
\end{tabular}

\end{table*}

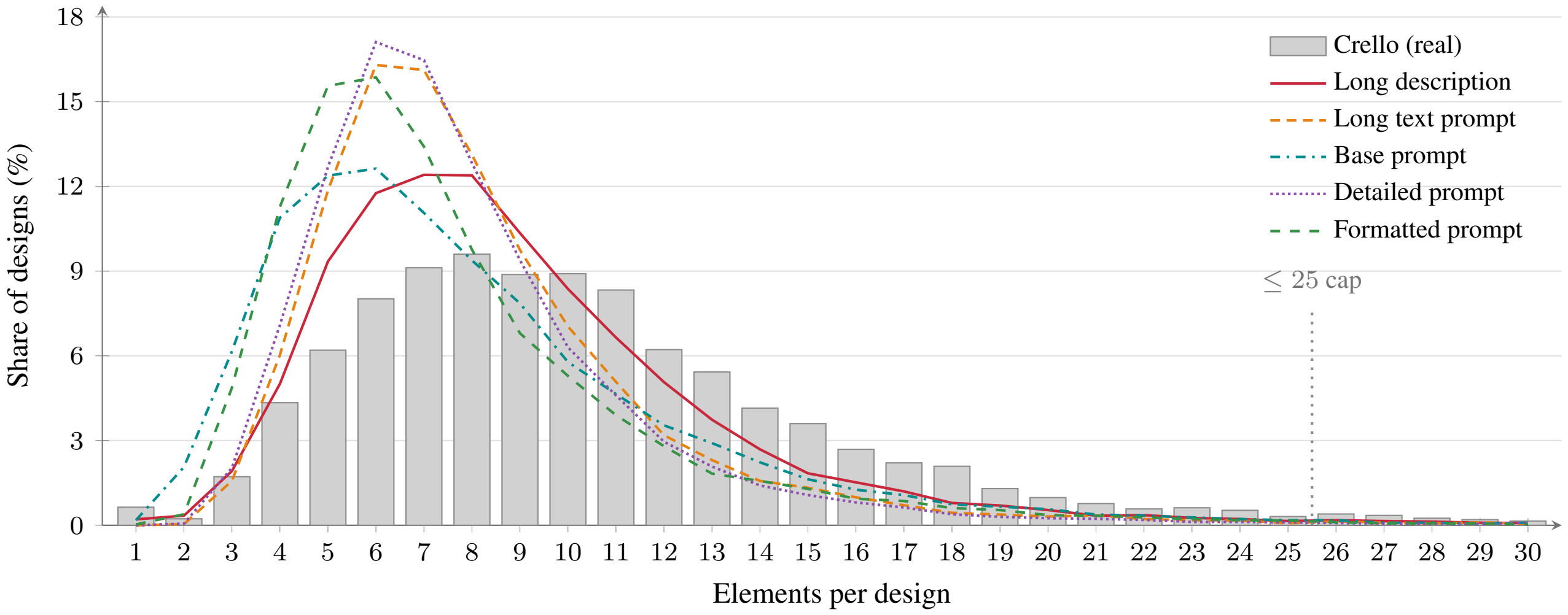
\begin{figure*}[t]
\centering
\definecolor{hLong}{RGB}{200,40,60}
\definecolor{hLtxt}{RGB}{230,130,20}
\definecolor{hBase}{RGB}{0,140,140}
\definecolor{hDet}{RGB}{140,80,175}
\definecolor{hFmt}{RGB}{55,145,70}
\begin{tikzpicture}
\begin{axis}[
  width=0.90\textwidth, height=5.6cm, scale only axis,
  xlabel={Elements per design}, ylabel={Share of designs (\%)},
  xmin=0.3, xmax=30.7, ymin=0, ymax=18.4,
  xtick={1,2,3,4,5,6,7,8,9,10,11,12,13,14,15,16,17,18,19,20,21,22,23,24,25,26,27,28,29,30},
  ytick={0,3,6,9,12,15,18},
  tick label style={font=\footnotesize}, label style={font=\small},
  legend cell align={left},
  legend style={font=\footnotesize, draw=none, fill=none, row sep=0.5pt,
                at={(0.985,0.97)}, anchor=north east},
  axis lines=left, axis line style={draw=black!55},
  ymajorgrids, grid style={black!12},
  clip=false,
]
\addplot[ybar, area legend, bar width=11pt, fill=black!18, draw=black!45] coordinates {
(1,0.64) (2,0.23) (3,1.72) (4,4.34) (5,6.20) (6,8.02) (7,9.12) (8,9.60) (9,8.88) (10,8.91)
(11,8.33) (12,6.22) (13,5.43) (14,4.15) (15,3.60) (16,2.69) (17,2.21) (18,2.09) (19,1.30) (20,0.98)
(21,0.77) (22,0.58) (23,0.62) (24,0.53) (25,0.31) (26,0.40) (27,0.35) (28,0.25) (29,0.20) (30,0.15)};
\addlegendentry{Crello (real)}
\addplot[thick, hLong, mark=none] coordinates {
(1,0.21) (2,0.34) (3,1.92) (4,5.01) (5,9.34) (6,11.76) (7,12.41) (8,12.39) (9,10.35) (10,8.37)
(11,6.65) (12,5.07) (13,3.74) (14,2.69) (15,1.84) (16,1.52) (17,1.20) (18,0.79) (19,0.70) (20,0.54)
(21,0.34) (22,0.36) (23,0.26) (24,0.22) (25,0.15) (26,0.18) (27,0.15) (28,0.13) (29,0.09) (30,0.08)};
\addlegendentry{Long description}
\addplot[thick, densely dashed, hLtxt, mark=none] coordinates {
(1,0.00) (2,0.04) (3,1.57) (4,6.03) (5,11.86) (6,16.30) (7,16.12) (8,13.12) (9,9.75) (10,7.04)
(11,5.08) (12,3.19) (13,2.31) (14,1.57) (15,1.33) (16,0.99) (17,0.71) (18,0.44) (19,0.38) (20,0.31)
(21,0.35) (22,0.22) (23,0.18) (24,0.17) (25,0.07) (26,0.14) (27,0.09) (28,0.07) (29,0.10) (30,0.06)};
\addlegendentry{Long text prompt}
\addplot[thick, dash dot, hBase, mark=none] coordinates {
(1,0.18) (2,2.06) (3,6.16) (4,10.89) (5,12.38) (6,12.63) (7,11.06) (8,9.38) (9,7.86) (10,5.78)
(11,4.65) (12,3.54) (13,2.91) (14,2.23) (15,1.63) (16,1.26) (17,1.07) (18,0.74) (19,0.66) (20,0.57)
(21,0.38) (22,0.34) (23,0.28) (24,0.22) (25,0.18) (26,0.18) (27,0.09) (28,0.09) (29,0.06) (30,0.09)};
\addlegendentry{Base prompt}
\addplot[thick, densely dotted, hDet, mark=none] coordinates {
(1,0.00) (2,0.06) (3,2.03) (4,7.09) (5,12.69) (6,17.11) (7,16.47) (8,12.83) (9,9.39) (10,6.30)
(11,4.60) (12,2.96) (13,2.08) (14,1.41) (15,1.07) (16,0.81) (17,0.63) (18,0.39) (19,0.30) (20,0.25)
(21,0.23) (22,0.19) (23,0.12) (24,0.12) (25,0.10) (26,0.08) (27,0.06) (28,0.05) (29,0.05) (30,0.09)};
\addlegendentry{Detailed prompt}
\addplot[thick, dashed, hFmt, mark=none] coordinates {
(1,0.03) (2,0.39) (3,4.87) (4,11.28) (5,15.56) (6,15.86) (7,13.41) (8,9.76) (9,6.80) (10,5.29)
(11,3.90) (12,2.80) (13,1.83) (14,1.57) (15,1.29) (16,0.94) (17,0.86) (18,0.61) (19,0.54) (20,0.36)
(21,0.34) (22,0.28) (23,0.22) (24,0.18) (25,0.17) (26,0.11) (27,0.07) (28,0.07) (29,0.06) (30,0.03)};
\addlegendentry{Formatted prompt}
\draw[black!45, dotted, thick] (axis cs:25.5,0) -- (axis cs:25.5,7.6);
\node[anchor=south, font=\footnotesize, text=black!55] at (axis cs:25.5,7.8) {$\leq 25$ cap};
\end{axis}
\end{tikzpicture}
\caption{\textbf{Distribution of element counts per design.} The Bars represent the real Crello reference, and the curves illustrate the five SynthCrello subsets. The prompt variants differ mainly in the tail weight, rather than in the distribution's shape. The axis is truncated at $30$, beyond which $1.20\%$ of the Crello designs and between $0.41\%$ and $1.20\%$ of the SynthCrello designs lie. The dotted line marks the $\leq 25$-element cap commonly used to train layout generation models.}
\label{fig:supp_element_hist}
\end{figure*}

The element type that varies most strongly across prompt variants is the shape. Long descriptions enumerate the text and visual elements of a Crello design verbatim, so the generator reproduces the flat vector fills that Crello templates are built from, whereas topic-based prompts yield more photographic imagery that the pipeline classifies as image elements. Compared with the real Crello reference in the same table, the reconstructed SynthCrello designs are slightly sparser overall ($7.81$ to $9.44$ elements versus $10.69$) and contain somewhat fewer text elements ($3.50$ to $3.93$ versus $4.24$). \Cref{fig:supp_element_hist} shows that the difference is a shift of the whole distribution rather than a change in its shape, and that both datasets place almost all of their mass below the $25$-element cap. The image and shape counts are not directly comparable to Crello's, as our pipeline sometimes misclassifies shapes as image elements.

\subsection{SynthWiki}

SynthWiki is built from Wikipedia article and category titles rather than from Crello designs. The topic crawl described in \cref{sec:supp_prompting}  produces $9{,}318$ unique \texttt{(domain, subdomain, subject)} triples. Each of the three prompt templates was run on its own batch of topics, giving $5{,}050$ designs for the initial template, $2{,}010$ for the refined template and $2{,}216$ for the flat-design template, or $9{,}276$ generated and reconstructed designs in total. The batches were drawn independently, so a small number of topics recur across subsets ($173$ shared between the initial and refined subsets, $43$ between the refined and flat-design subsets, and none between the initial and flat-design subsets). Each design was requested at one of three aspect ratios sampled uniformly, which GPT Image 2 returns as $1536 \times 1152$, $1152 \times 1536$ and $1024 \times 1792$ pixels, so the three ratios are represented in roughly equal proportion in every subset.

\Cref{tab:supp_dataset_stats} reports the element statistics alongside those of SynthCrello. SynthWiki designs are considerably denser, with $20.91$ to $28.46$ elements per design compared to $7.81$ to $9.44$ for SynthCrello, and the difference is driven primarily by text. A SynthWiki design carries between $13.60$ and $17.81$ text elements, roughly four times as many as a SynthCrello design. This is a direct consequence of the prompt templates, which ask for a headline, supporting body copy and at least one further text block, and it explains both the lower $\leq 25$-element retention and the higher incidence of typography issues reported by the raters of the decomposition study in \cref{sec:supp_user_study}.

\subsection{Record Format, Splits and Pipeline Yield}
\label{sec:supp_yield}

\paragraph{Record format.}
Every design follows the Crello record schema, so existing Crello loaders can read SynthGD without modification. \Cref{tab:supp_record_schema} groups the released fields by function. Per-element fields are parallel lists in z-order, and SynthGD-specific metadata makes the filtering decisions below reproducible.

\newcommand{\newfield}[1]{\begingroup\setlength{\fboxsep}{1pt}\colorbox{yellow!35}{\color{black}\strut\texttt{#1}}\endgroup}
\begin{table*}[t]
\centering
\captionsetup{skip=3pt}
\caption{\textbf{Released record schema.} Exact column names and their contents in the Hugging Face dataset. Fields \colorbox{yellow!35}{\color{black}\strut highlighted in yellow} are introduced by SynthGD, while the remaining fields follow the Crello schema. Fields marked with $\dagger$ are retained for compatibility and currently contain a fixed or empty value.}
\label{tab:supp_record_schema}
\scriptsize
\setlength{\tabcolsep}{7pt}
\renewcommand{\arraystretch}{1.0}
\begin{tabular}{@{}p{0.38\linewidth}p{0.55\linewidth}@{}}
\toprule
\textbf{Key} & \textbf{Description} \\
\midrule
\multicolumn{2}{@{}l}{\textbf{Per-design fields}} \\
\addlinespace[1pt]
\texttt{id} & Unique design identifier. \\
\texttt{length} & Number of elements in the design. \\
\texttt{group}$^\dagger$ & Crello-compatible group identifier; currently set to zero. \\
\texttt{format}$^\dagger$ & Crello-compatible format identifier; currently set to zero. \\
\texttt{canvas\_width} & Canvas width in pixels. \\
\texttt{canvas\_height} & Canvas height in pixels. \\
\texttt{category}$^\dagger$ & Crello-compatible category identifier; currently set to zero. \\
\texttt{title}$^\dagger$ & Crello-compatible design title; currently empty. \\
\texttt{suitability}$^\dagger$ & Crello-compatible suitability labels; currently an empty list. \\
\texttt{keywords}$^\dagger$ & Crello-compatible keyword list; currently empty. \\
\texttt{industries}$^\dagger$ & Crello-compatible industry labels; currently an empty list. \\
\texttt{preview} & Composite rendering of the complete reconstructed design. \\
\texttt{cluster\_index}$^\dagger$ & Crello-compatible cluster identifier; currently set to zero. \\
\newfield{design\_text\_json} & Path recorded for the structured VLM description used during reconstruction. \\
\newfield{text\_deduplication} & Statistics from matching and deduplicating VLM and OCR text. \\
\newfield{layers} & Records for the decomposed source layers used to reconstruct the design. \\
\newfield{text\_layout\_num\_text\_elements} & Number of text elements included in the layout analysis. \\
\newfield{text\_layout\_text\_ink\_px} & Total number of rendered text-ink pixels. \\
\newfield{text\_layout\_overlap\_px} & Number of text-ink pixels shared by multiple text elements. \\
\newfield{text\_layout\_overlap\_ratio} & Design-wide fraction of text ink that overlaps other text. \\
\newfield{text\_layout\_max\_element\_overlap\_ratio} & Largest overlap fraction observed for any text element. \\
\newfield{text\_layout\_num\_overlapping\_pairs} & Number of text-element pairs with overlapping ink. \\
\newfield{text\_layout\_num\_probed\_pairs} & Number of text-element pairs tested for overlap. \\
\newfield{text\_layout\_outside\_px} & Number of rendered glyph pixels outside the canvas. \\
\newfield{text\_layout\_overflow\_ratio} & Design-wide fraction of glyph pixels outside the canvas. \\
\newfield{text\_layout\_max\_element\_overflow\_ratio} & Largest overflow fraction observed for any text element. \\
\newfield{text\_layout\_num\_overflowing\_elements} & Number of text elements extending beyond the canvas. \\
\newfield{text\_layout\_detail\_json} & JSON details for overlapping pairs and overflowing elements. \\
\midrule
\multicolumn{2}{@{}l}{\textbf{Per-element fields (parallel lists in z-order)}} \\
\addlinespace[1pt]
\texttt{type} & Element class: \texttt{TextElement}, \texttt{ImageElement}, or \texttt{ShapeElement}. \\
\texttt{left} & Horizontal position of the element. \\
\texttt{top} & Vertical position of the element. \\
\texttt{width} & Element width. \\
\texttt{height} & Element height. \\
\texttt{angle} & Element rotation angle. \\
\texttt{opacity} & Element opacity. \\
\texttt{color} & Recovered element color values. \\
\texttt{image} & Rendered RGBA element image. \\
\texttt{text} & Recovered text string; empty for non-text elements. \\
\texttt{font} & Recovered font-family name. \\
\texttt{font\_size} & Fitted font size. \\
\texttt{font\_bold} & Character-level bold-style indicators. \\
\texttt{font\_italic} & Character-level italic-style indicators. \\
\texttt{text\_line} & Character-level line assignments. \\
\texttt{text\_color} & Character-level text colors. \\
\texttt{text\_align} & Text alignment: \texttt{left}, \texttt{center}, or \texttt{right}. \\
\texttt{capitalize} & Whether capitalization is applied. \\
\texttt{line\_height} & Fitted line-height factor. \\
\texttt{letter\_spacing} & Fitted inter-character spacing. \\
\newfield{element\_metadata} & Per-element reconstruction metadata, including fitting scores and intermediate predictions. \\
\bottomrule
\end{tabular}
\end{table*}

\paragraph{Filtering.}
The reconstruction pipeline itself does not discard designs. Instead, we keep a record of scoring metrics, which can serve as the basis for filtering. For our considerations, we chose the following thresholds. Text elements whose font-fitting score falls below $0.12$ are dropped, which removes about $3\%$ of the fitted text elements at the default threshold (\cref{sec:supp_threshold_sensitivity}), and elements that cannot be classified as text, image or shape are discarded during element detection. What varies across subsets is how many of the resulting records pass the quality gates we ship alongside the data.
Each design is rejected if any of the following conditions occur:
\begin{itemize}
    \item the fraction of words detected by OCR versus the final obtained text is below $0.80$
    \item the RGB $L_1$ error against the generated image is above $30$
    \item the share of text pixels overlapping other text is above $1\%$
    \item the share of text pixels outside the canvas is above $5\%$
    \item the worst per-element values of those last two quantities are above $0.35$ and $0.50$
    \item the element count is above $60$
\end{itemize}
The last column of \cref{tab:supp_dataset_stats} reports the share retained under this rule. Between $87.5\%$ and $91.8\%$ of SynthCrello designs pass, whereas SynthWiki retains between $49.2\%$ and $70.1\%$, which again reflects its much denser typography. We release every design along with its per-design scores and gate outcomes, rather than only the retained subset, because the appropriate operating point depends on the downstream task and because the rejected designs remain useful for studying the failure modes in \cref{sec:supp_failures}.

\subsection{Canvas Resolutions}
\label{sec:supp_canvas}

\begin{figure*}[t]
\centering
\definecolor{rCrello}{RGB}{80,80,80}
\definecolor{rSC}{RGB}{200,40,60}
\definecolor{rSW}{RGB}{0,120,150}
\begin{tikzpicture}
\begin{axis}[
  width=0.88\textwidth, height=5.4cm, scale only axis,
  xmode=log, ymode=log, log basis x=2, log basis y=10,
  xlabel={Canvas aspect ratio (width\,:\,height)},
  ylabel={Canvas area (megapixels)},
  xmin=0.22, xmax=10.0, ymin=0.025, ymax=8.0,
  xtick={0.25,0.5,1,2,4,8},
  xticklabels={$1{:}4$,$1{:}2$,$1{:}1$,$2{:}1$,$4{:}1$,$8{:}1$},
  ytick={0.05,0.1,0.25,0.5,1,2,4},
  yticklabels={$0.05$,$0.1$,$0.25$,$0.5$,$1$,$2$,$4$},
  tick label style={font=\footnotesize}, label style={font=\small},
  legend cell align={left},
  legend style={font=\footnotesize, draw=none, fill=none, row sep=0.5pt,
                at={(0.995,0.97)}, anchor=north east},
  axis lines=left, axis line style={draw=black!55},
  ymajorgrids, grid style={black!12},
]
\draw[fill=black!8, draw=none]
  (axis cs:0.22,1.54) rectangle (axis cs:10.0,1.84);
\node[anchor=west, font=\scriptsize, text=black!60]
  at (axis cs:0.232,1.687) {SynthGD band};

\addplot[scatter, only marks, mark=*, mark size=2pt, scatter src=explicit,
  visualization depends on={0.55+sqrt(\thisrow{sh})*0.80 \as \perpointmarksize},
  scatter/@pre marker code/.append style={/tikz/mark size=\perpointmarksize},
  mark options={draw=rCrello!75, fill=rCrello!25, line width=0.35pt},
  scatter/use mapped color={draw=rCrello!75, fill=rCrello!25, line width=0.3pt},
] table[x=ar, y=mpx, meta=sh] {
ar mpx sh
1.0000 1.1664 10.495
0.5625 2.0736 9.715
1.1929 0.7407 6.607
2.7016 0.2681 6.215
1.9108 0.7536 5.028
0.7143 0.1814 4.491
1.7778 2.0736 4.016
0.7071 2.0028 3.939
1.4060 0.1249 3.634
2.0000 0.7200 3.030
2.0000 0.5243 2.524
0.6670 0.8100 2.380
1.7778 3.6864 1.962
3.0000 0.1200 1.941
1.2000 0.0750 1.853
0.7500 2.2395 1.843
3.0000 0.7500 1.827
0.6667 0.4374 1.807
0.5000 0.7200 1.765
1.2000 0.0941 1.760
1.0000 0.2500 1.466
1.5000 0.1244 1.466
0.7075 0.5004 1.451
1.7778 0.1764 1.435
2.8436 3.1650 1.373
0.2667 0.0960 1.363
8.0889 0.0655 1.347
1.7778 0.9216 1.327
1.3333 0.7864 1.239
4.0000 0.6400 1.203
1.4286 0.7000 1.074
1.6972 0.0342 0.981
0.6250 4.0960 0.970
3.9750 0.6360 0.723
1.2941 0.4847 0.697
1.5000 6.0000 0.645
2.6667 0.1244 0.563
2.2375 0.1289 0.516
0.7067 0.5010 0.418
0.7778 1.3064 0.367
0.4615 2.5272 0.346
0.6422 0.2747 0.341
1.0000 2.5600 0.320
5.9058 0.2154 0.320
0.6471 0.2424 0.315
1.4134 0.5004 0.191
1.4108 0.1244 0.191
2.5000 0.5760 0.145
0.4000 1.6000 0.134
1.0000 0.3318 0.129
1.7021 0.0338 0.041
4.0000 0.4096 0.036
1.6711 0.2413 0.031
1.4151 0.5010 0.005
};
\addlegendentry{Crello (real), $54$ canvas sizes}

\addplot[scatter, only marks, mark=*, mark size=2pt, scatter src=explicit,
  visualization depends on={0.55+sqrt(\thisrow{sh})*0.80 \as \perpointmarksize},
  scatter/@pre marker code/.append style={/tikz/mark size=\perpointmarksize},
  mark options={draw=rSC, fill=rSC!45, line width=0.4pt},
  scatter/use mapped color={draw=rSC, fill=rSC!45, line width=0.4pt},
] table[x=ar, y=mpx, meta=sh] {
ar mpx sh
1.7931 1.5442 36.584
1.2958 1.6722 16.173
0.5577 1.5442 13.323
1.0000 1.7636 12.410
0.6667 1.6727 10.169
0.7717 1.6722 8.151
1.5000 1.6727 3.190
};
\addlegendentry{SynthCrello, $7$ canvas sizes}

\addplot[scatter, only marks, mark=square*, mark size=2pt, scatter src=explicit,
  visualization depends on={0.55+sqrt(\thisrow{sh})*0.80 \as \perpointmarksize},
  scatter/@pre marker code/.append style={/tikz/mark size=\perpointmarksize},
  mark options={draw=rSW, fill=rSW!45, line width=0.4pt},
  scatter/use mapped color={draw=rSW, fill=rSW!45, line width=0.4pt},
] table[x=ar, y=mpx, meta=sh] {
ar mpx sh
1.3333 1.7695 33.76
0.5714 1.8350 33.66
0.7500 1.7695 32.58
};
\addlegendentry{SynthWiki, $3$ canvas sizes}
\end{axis}
\end{tikzpicture}
\caption{\textbf{Canvas resolutions of SynthGD and of the real Crello
  reference.} Every distinct canvas size is one marker, placed by its aspect
  ratio and its area, both on logarithmic axes. The marker area is proportional
  to the share of designs that use that canvas, so a large marker is a common
  size. Crello is shown over the $19{,}372$ designs of its training split, the
  same anchors SynthCrello is built from. Real designs are spread over $54$
  canvas sizes from $0.03$ to $6.00$ megapixels and from $1{:}3.7$ to
  $8.1{:}1$, whereas both synthetic datasets are confined to the shaded band
  between $1.54$ and $1.84$ megapixels, which contains only $0.1\%$ of the
  Crello designs. Aspect ratios are also narrower, and $30.4\%$ of the Crello
  designs fall outside the range SynthCrello covers. This is a property of the
  image generators rather than of the reconstruction pipeline, and it is the
  cause of the resolution gap analyzed in
  \cref{sec:supp_downstream_layout}.}
\label{fig:supp_canvas_scatter}
\end{figure*}
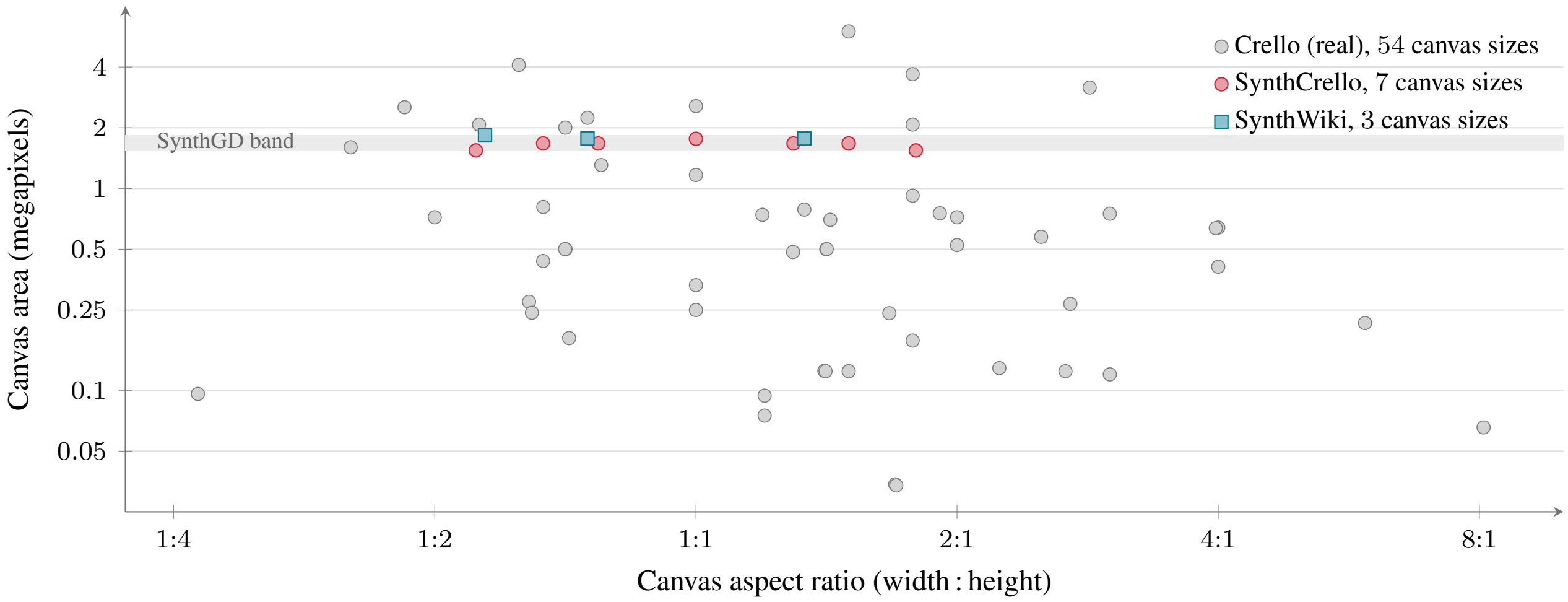

The canvas size of a SynthGD design is determined by the image generator's resolution, as the reconstruction pipeline operates at native resolution and never rescales the canvas. Both generators offer only a small menu of resolutions, so SynthGD inherits a far narrower range of canvases than real design data covers. \cref{fig:supp_canvas_scatter} places every distinct canvas size of Crello, SynthCrello and SynthWiki by its aspect ratio and its area. Qwen-Image-2512 supports seven fixed sizes for SynthCrello, while GPT Image~2 emits three for SynthWiki. The seven SynthCrello sizes are listed individually in \cref{tab:supp_synthgd_canvases}.

The real Crello training split, by contrast, spans $54$ canvas sizes with aspect ratios ranging from $1{:}3.7$ to $8.1{:}1$. Around $30\%$ of Crello designs' aspect ratios fall outside the range covered by SynthCrello. Since every subset inherits the canvas of its anchor only in aspect ratio and not in absolute size, this gap is a property of the generators rather than of our pipeline. Potential ways to mitigate this bias include using various prompting techniques to create specific aspect ratios and subsequently cropping them. We also hope that in the future, image generation models can offer a more diverse set of aspect ratios.

\section{Dataset Diversity}
\label{sec:supp_diversity}

SynthCrello derives its topics from Crello. The claim that SynthGD does not redistribute existing designs, therefore, rests on the generated designs being genuinely new designs about the same subject, rather than approximate copies of their anchors.

\begin{table}[t]
\centering
\caption{\textbf{Similarity of each SynthCrello subset to its Crello anchor.}
  Every generated image is compared with the single Crello design its prompt was
  derived from, using the cosine similarity of CLIP and DINO embeddings averaged
  over all $19{,}372$ anchors. The two italic rows bound the scale. A Crello
  design compared with itself scores $1.000$, and the mean similarity between
  two unrelated real Crello designs is $0.407$ under CLIP and $0.102$ under
  DINO, which is what a pair of distinct real designs looks like. The
  short-description subset is not part of the release and is shown in grey for
  reference.}
\label{tab:supp_anchor_sim}
\setlength{\tabcolsep}{6pt}
\begin{tabular}{@{}lcc@{}}
\toprule
\textbf{Subset} & \textbf{CLIP} & \textbf{DINO} \\
\midrule
\textit{Crello, same design} & \textit{1.000} & \textit{1.000} \\
\midrule
\textcolor{gray}{Short Description} & \textcolor{gray}{0.717} & \textcolor{gray}{0.517} \\
Long Description   & 0.813 & 0.653 \\
Base Prompt        & 0.646 & 0.330 \\
Formatted Prompt   & 0.660 & 0.351 \\
Detailed Prompt    & 0.645 & 0.336 \\
Long Text Prompt   & 0.643 & 0.336 \\
\midrule
\textit{Crello, unrelated pair} & \textit{0.407} & \textit{0.102} \\
\bottomrule
\end{tabular}
\end{table}

\subsection{Embedding Protocol}
\label{sec:supp_embed_protocol}

All measurements in this section are computed on image embeddings of the generated images, before reconstruction, so that they describe what the generator produced rather than what our pipeline recovered. We use \texttt{openai/clip-vit-base-patch32} for CLIP~\cite{radford2021clip} and the pooled representation of \texttt{facebook/dinov2-base} for DINOv2~\cite{oquab2024dinov2}. Every image is encoded independently, its embedding is $L_2$-normalized, and all similarities are dot products of normalized embeddings, so they are cosine similarities in $[-1,1]$. We report three quantities. \textit{Anchor similarity} pairs each SynthCrello image with the single Crello design whose topic the image's prompt was derived from, matching by design identifier. \textit{Within-subset similarity} averages over pairs of two different designs of the same subset and measures how varied that subset is. \textit{Nearest real design} compares a design against all real Crello designs and keeps the largest similarity, which is the quantity a memorization or redistribution concern is about. All three are computed over the Crello training split and its derived subsets.

\subsection{Similarity to the Crello Anchors}

\cref{tab:supp_anchor_sim} reports the anchor similarity of every subset. Two reference rows bound the scale. A Crello design, when compared with itself, scores $1.000$ under both encoders, whereas two unrelated real Crello designs score $0.407$ under CLIP and $0.102$ under DINO, which is what a pair of distinct real designs looks like. The long-description variant is the closest to its anchor, at $0.813$ CLIP and $0.653$ DINO, followed by the short-description variant at $0.717$ and $0.517$, respectively. The four topic-based variants sit at $0.643$ to $0.660$ CLIP and $0.330$ to $0.351$ DINO, close to the unrelated-pair baseline under DINO. The extent to which the source design survives into the generated image is directly controlled by how much of it the prompt describes, which is the intended behavior of the prompt ladder. Second, no variant approaches the self-similarity of a copy, and the topic-based variants retain little beyond the subject.

\subsection{Internal Diversity and Near Duplicates}
\label{sec:supp_dupes}

\begin{table*}[t]
\centering
\caption{\textbf{Dataset diversity.} \textit{Within-subset} describes the mean cosine similarity between two different designs of the same subset, estimated on a random sample of $4{,}000$ designs (all designs where a subset is smaller). A lower value indicates a more varied subset, and the real Crello row serves as the reference for what a varied collection of real designs looks like. \textit{Nearest real design} compares every design against all real Crello designs and reports the mean of the largest DINO similarity found, together with the share of designs whose closest real design exceeds $0.95$ and $0.98$. For the Crello row, the design itself is excluded, so that row measures how close real Crello designs are to each other. Crello contains large template families, which is why almost a quarter of its designs have a real near-duplicate at $0.95$, whereas no synthetic subset exceeds $0.17\%$ and none reaches $0.98$ at all. The short-description subset is not part of the release and is shown in gray for reference.}
\label{tab:supp_diversity}
\setlength{\tabcolsep}{5pt}
\begin{tabular}{llrcccrr}
\toprule
& & & \multicolumn{2}{c}{Within-subset $\downarrow$} & \multicolumn{3}{c}{Nearest real design (DINO)} \\
\cmidrule(lr){4-5}\cmidrule(lr){6-8}
\textbf{Dataset} & \textbf{Subset} & \textbf{Designs} & CLIP & DINO & mean max & $\geq 0.95$ (\%) & $\geq 0.98$ (\%) \\
\midrule
\textit{Crello} & Train Set & \textit{19{,}372} & \textit{0.407} & \textit{0.102} & \textit{0.774} & \textit{22.87} & \textit{9.98} \\
\midrule
\multirow{6}{*}{SynthCrello}
& \textcolor{gray}{Short Description} & \textcolor{gray}{19{,}372} & \textcolor{gray}{0.380} & \textcolor{gray}{0.087} & \textcolor{gray}{0.666} & \textcolor{gray}{0.04} & \textcolor{gray}{0.00} \\
& Long Description  & 19{,}372 & 0.358 & 0.107 & 0.717 & 0.17 & 0.00 \\
& Base Prompt       & 19{,}372 & 0.379 & 0.068 & 0.580 & 0.01 & 0.00 \\
& Formatted Prompt  & 19{,}372 & 0.376 & 0.085 & 0.596 & 0.01 & 0.00 \\
& Detailed Prompt   & 19{,}372 & 0.370 & 0.083 & 0.585 & 0.01 & 0.00 \\
& Long Text Prompt  & 19{,}372 & 0.372 & 0.084 & 0.583 & 0.01 & 0.00 \\
\midrule
\multirow{3}{*}{SynthWiki}
& Initial Prompt    &  5{,}050 & 0.423 & 0.103 & 0.527 & 0.00 & 0.00 \\
& Refined Prompt    &  2{,}010 & 0.405 & 0.129 & 0.500 & 0.00 & 0.00 \\
& Flat Designs      &  2{,}216 & 0.412 & 0.144 & 0.536 & 0.00 & 0.00 \\
\bottomrule
\end{tabular}
\end{table*}

Anchor similarity measures how much of one design survives in its generated counterpart. It does not say whether the released designs are distinct enough, nor whether any of them reproduces a real Crello design closely enough to count as redistributing it. \cref{tab:supp_diversity} addresses both questions.

\paragraph{The subsets are at least as varied as real Crello.} Two different designs drawn from the same SynthCrello subset have a mean CLIP similarity between $0.358$ and $0.380$, below the $0.407$ that two real Crello designs reach, and a mean DINO similarity between $0.068$ and $0.107$, which brackets the $0.102$ of real Crello. SynthWiki is slightly more homogeneous. Its flat-design subset is the most homogeneous of all, as expected, since the prompt asks for a single visual style. No subset collapses onto a small set of looks.

\paragraph{No subset reproduces real designs.}
For each generated design, we take the largest DINO similarity against any of the real Crello designs. The long-description subset, which is the most constrained by its prompt, reaches a mean of $0.717$, and $0.17\%$ of its designs come within $0.95$ of a real design. The topic-based subsets range from $0.580$ to $0.596$, with $0.01\%$ above $0.95$, and SynthWiki ranges from $0.500$ to $0.536$, with no design above $0.95$ at all. Not a single synthetic design in any subset exceeds $0.98$. The right calibration for these numbers is Crello itself. Applying the same measurement to real Crello designs, excluding the design from its own comparison, gives a mean of $0.774$, with $22.87\%$ of real designs within $0.95$ of another real design and $9.98\%$ within $0.98$. Crello is built from templates, so real designs are routinely near-duplicates of each other, and by that standard, no SynthGD subset comes close to reproducing its source data.

\paragraph{The five variants of an anchor are five different designs.}
Since each anchor is generated once per prompt variant, the released SynthCrello designs might be nearly identical. Comparing the five released variants of the same anchor against each other yields DINO similarities ranging from $0.395$ between the long description and the base prompt to $0.609$ between the detailed and long-text prompts, all far below the $1.000$ of a copy and in the same range as the anchor similarities themselves. At most $0.32\%$ of same-anchor pairs exceed $0.95$ under DINO. The four topic-based variants, which differ only in prompt phrasing, range from $0.561$ to $0.609$, so even the most similar pair of prompts still produces visibly different designs.

\paragraph{SynthWiki is a different distribution.}
SynthWiki has no Crello anchor, so we instead compare its designs against random real Crello designs. The mean similarity is $0.344$ to $0.368$ under CLIP and $0.075$ to $0.089$ under DINO, at or below the $0.407$ and $0.102$ reached by two unrelated real Crello designs. SynthWiki, therefore, does not sit atop the Crello distribution, which is what makes it useful as a second, independent source.

\section{Ethical Considerations}
\label{sec:supp_ethics}

This section expands the ethical discussion of the main paper. It covers where the underlying pixels come from, the terms under which we release the data, the safeguards planned for the release, and how the data should and should not be used.

\subsection{Data Provenance and Upstream Training Data}

SynthGD does not crawl or redistribute existing design templates, since every design is generated. This removes the most direct provenance concern, but it does not remove all of them. The generators we use, Qwen-Image-2512 and GPT Image 2, do not fully document their training data, so we cannot certify that no copyrighted design influenced a given output. SynthCrello additionally derives its topics from Crello, and its long-description variant reproduces the anchor's text content verbatim in the prompt. In \cref{sec:supp_diversity}, we quantify how close the resulting designs are to their anchors.

\begin{figure*}[t]
    \centering
    \begin{subfigure}[t]{0.49\linewidth}
        \centering
        \includegraphics[width=\linewidth,height=0.22\textheight,keepaspectratio]{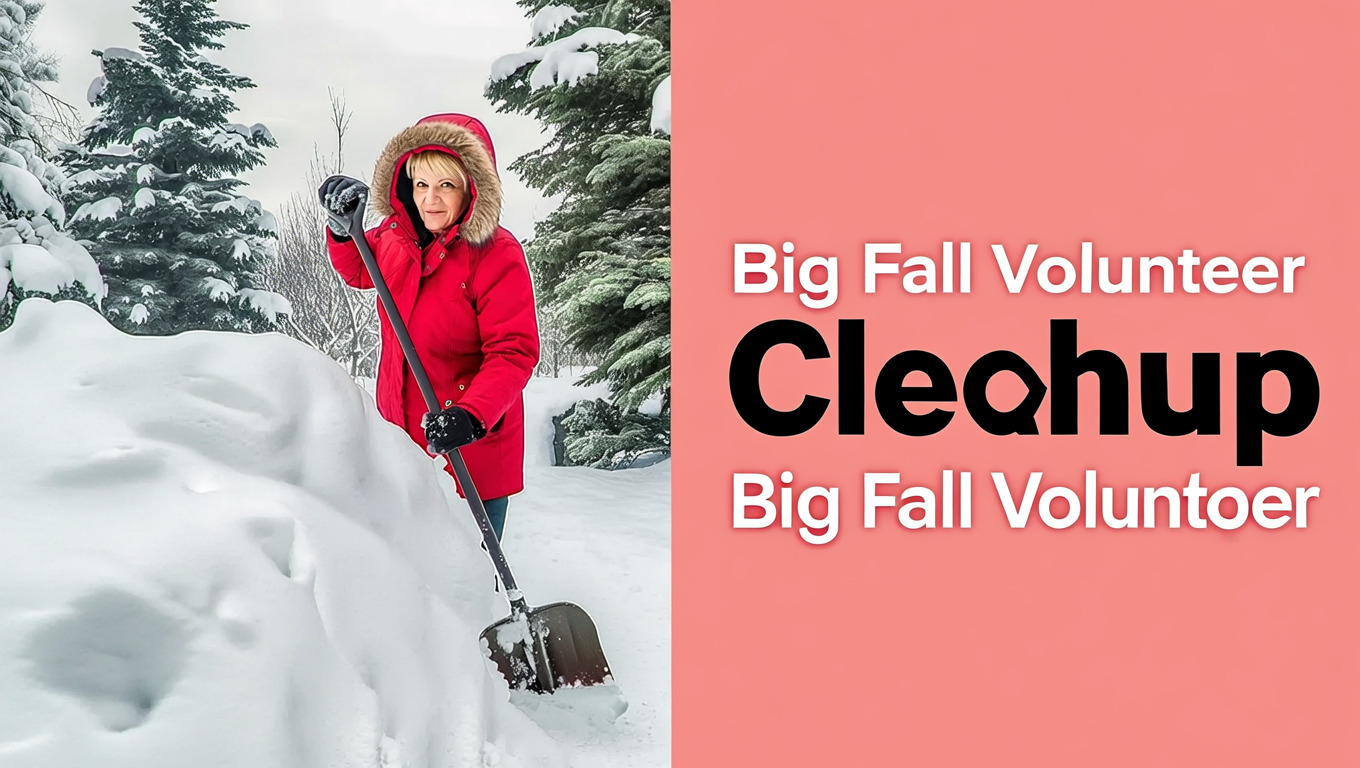}
        \label{fig:supp_fibo_cleanup}
    \end{subfigure}
    \hfill
    \begin{subfigure}[t]{0.49\linewidth}
        \centering
        \includegraphics[width=\linewidth,height=0.22\textheight,keepaspectratio]{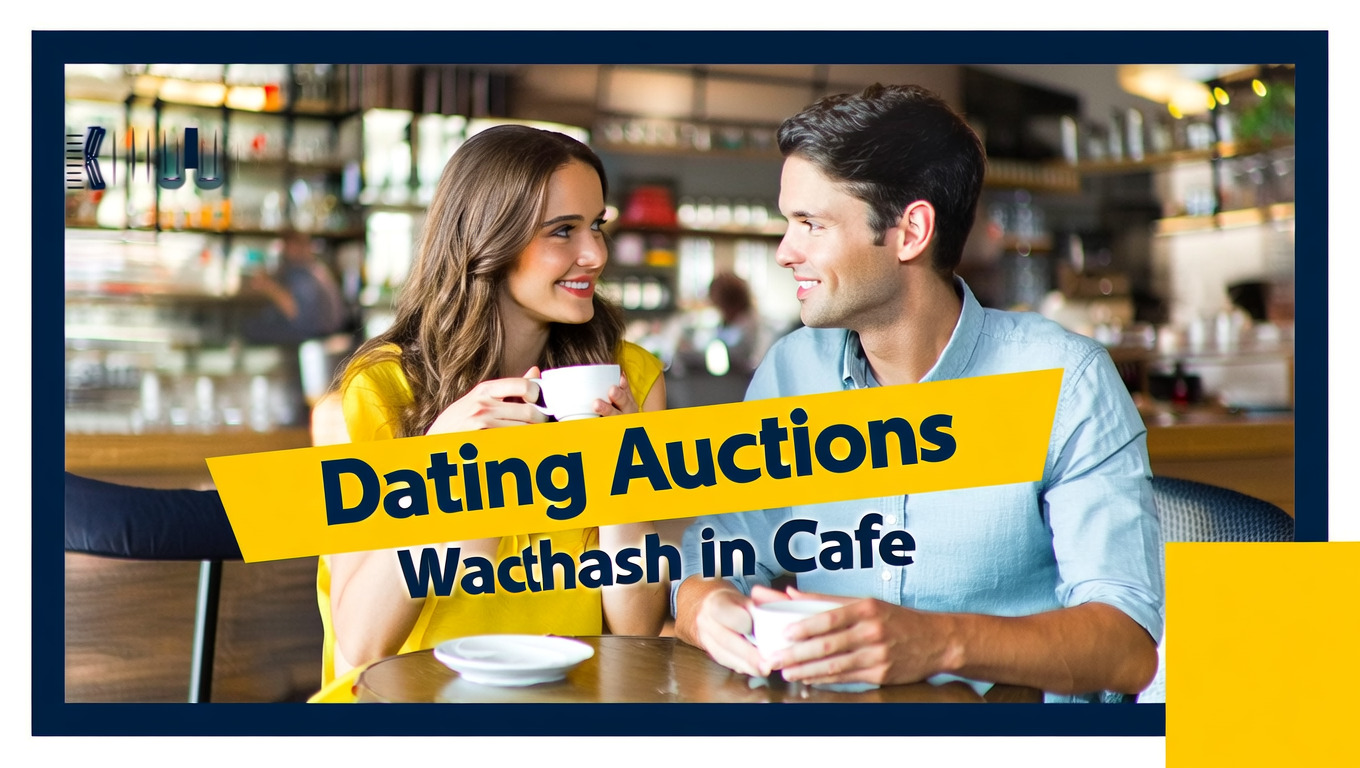}
        \label{fig:supp_fibo_wabash}
    \end{subfigure}

    \medskip
    \begin{subfigure}[t]{0.49\linewidth}
        \centering
        \includegraphics[width=\linewidth,height=0.30\textheight,keepaspectratio]{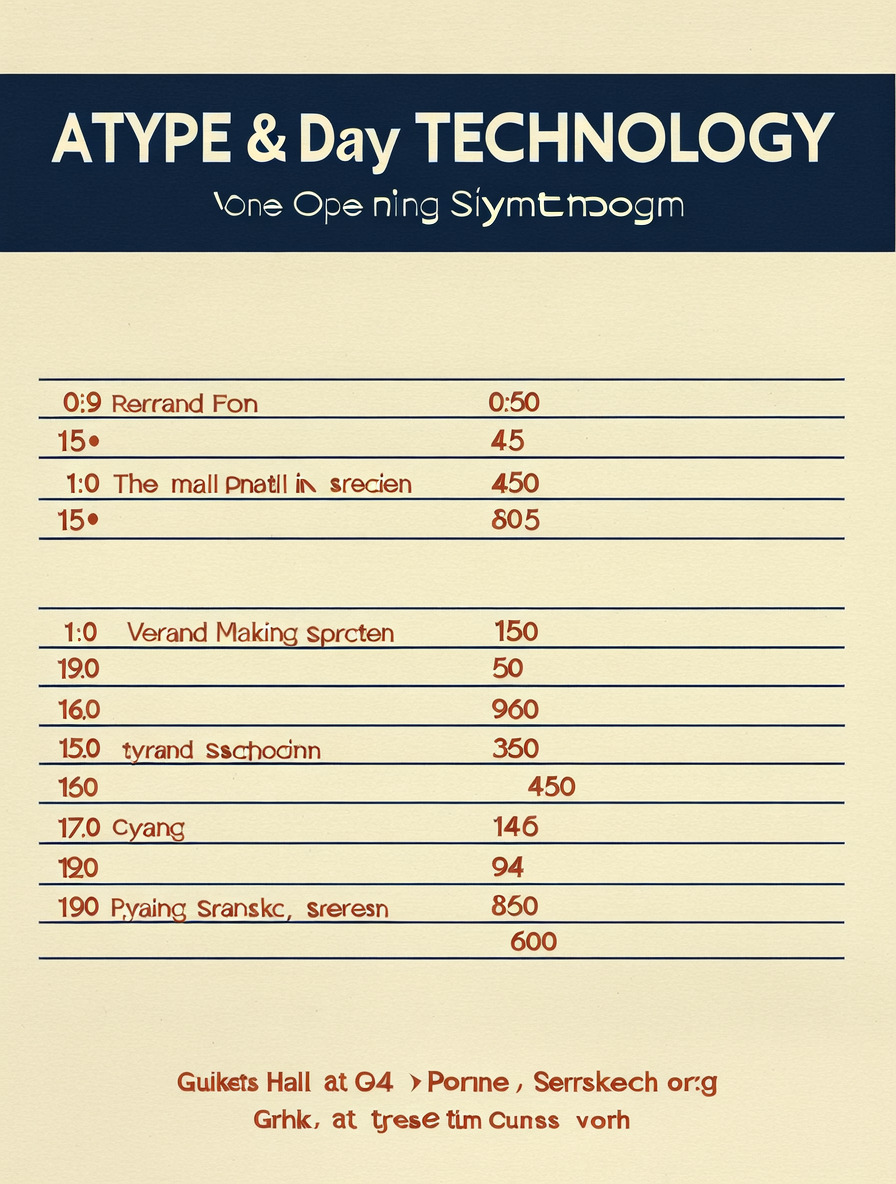}
        \label{fig:supp_fibo_schedule}
    \end{subfigure}
    \hfill
    \begin{subfigure}[t]{0.49\linewidth}
        \centering
        \includegraphics[width=\linewidth,height=0.30\textheight,keepaspectratio]{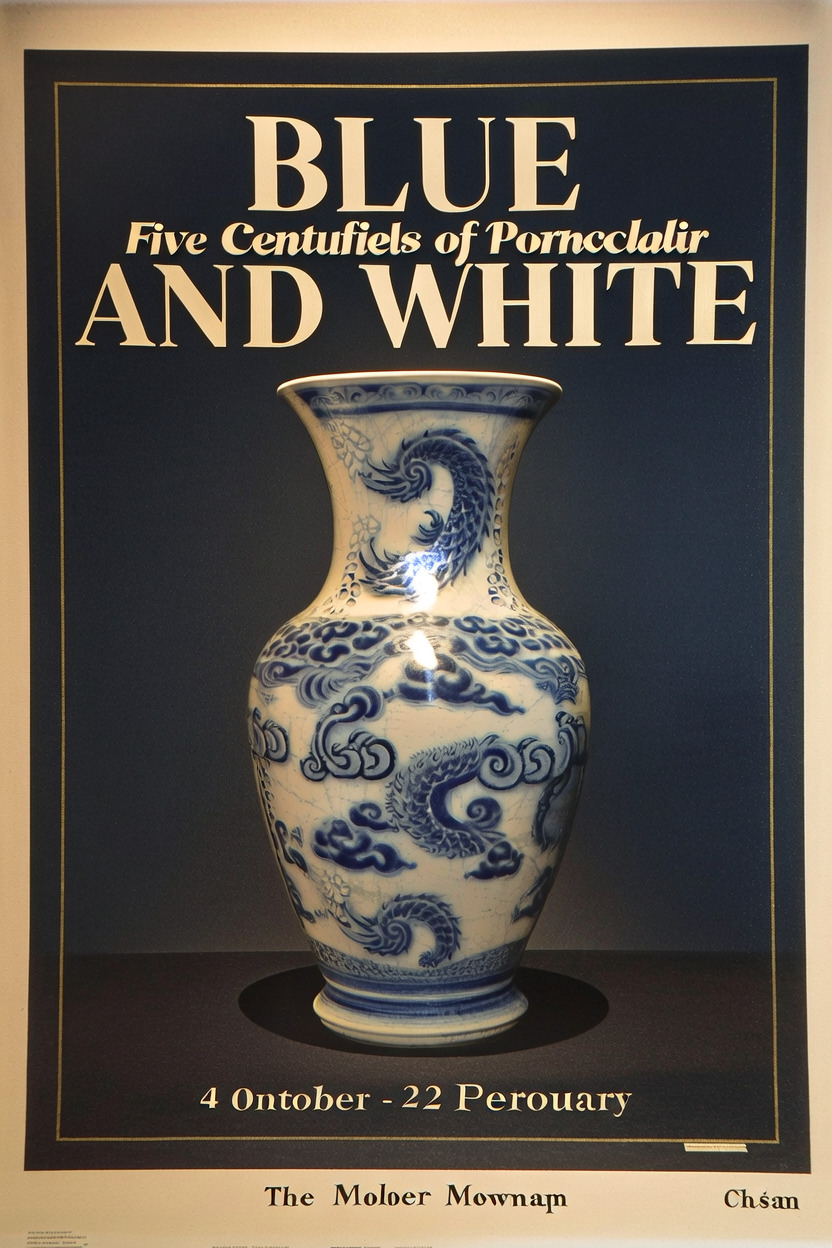}
        \label{fig:supp_fibo_museum}
    \end{subfigure}
    \caption{\textbf{Random examples from our FIBO trial.} The top row uses Crello-derived prompts converted by a prompt-to-JSON rewriter. The bottom row uses captions written directly in FIBO's structured schema, showing that the failures are not caused only by the rewriter. Although the visual composition and non-text content remain convincing, smaller text is frequently misspelled or illegible.}
    \label{fig:supp_fibo_examples}
\end{figure*}

\textbf{Generators trained on licensed data.} Models such as Adobe Firefly~\cite{adobe_firefly_training} and FIBO~\cite{gutflaish2025fibo} provide a promising direction because they report using licensed or public-domain training data. We conducted a preliminary qualitative trial with FIBO to assess whether it could replace the image generator in our pipeline. However, its overall graphic design quality was insufficient for our setting, as shown in \cref{fig:supp_fibo_examples}. The text was frequently illegible or rendered incorrectly, which represents the clearest current limitation. Since the generated raster design represents the upper bound for all subsequent reconstruction stages, we did not use these outputs to construct synthetic data. Future improvements to generators trained on data obtained with permission may make this a viable alternative.

\subsection{Release, Licensing and Redistribution}
\label{sec:supp_licensing}

We plan to use a layered release rather than placing every component of SynthGD under a single unconditional license. The dataset compilation, our annotations, reconstructed layer metadata and documentation will be released under CC BY 4.0. CC BY 4.0 covers applicable copyright and database rights, but cannot grant rights that we do not hold. Creative Commons therefore recommends clearly identifying database contents that are not offered under the dataset license~\cite{creative_commons_data_faq_2026}. We will follow this guidance by providing a machine-readable provenance record for every sample, including the generator, prompt source, generation settings and reconstruction version, together with source-specific notices.

SynthCrello and SynthWiki will be separately identifiable subsets. SynthCrello was generated using Qwen-Image, whose model and code are released under the Apache 2.0 license~\cite {qwen_image_license_2026}. We plan to make the SynthCrello assets available under CC BY 4.0 to the extent we hold the necessary licensable rights. Since its topic anchors and descriptions are derived from Crello, we will retain the applicable CDLA-Permissive and VistaCreate notices~\cite{crello_dataset_card_2026}. We will not redistribute original Crello templates or source assets.

SynthWiki requires a separate consideration because it was generated with GPT Image 2. OpenAI's public terms assign to the user OpenAI's rights, if any, in generated outputs, but also restrict using outputs to develop models that compete with OpenAI~\cite{openai_terms_2026,openai_services_agreement_2026}. A non-commercial license does not resolve this issue, since a non-commercial model could still compete, whereas commercial use need not involve model development. We will therefore finalize the release conditions of SynthWiki separately after institutional review. Until then, we do not describe this subset as unconditionally available for training arbitrary generative models.

\begin{table*}[t]
\centering
\caption{\textbf{Comparable release structures.} Public licenses are commonly accompanied by source- or provider-specific notices.}
\label{tab:supp_license_precedents}
\setlength{\tabcolsep}{5pt}
\begin{tabular}{@{}p{0.25\linewidth}p{0.08\linewidth}p{0.18\linewidth}p{0.42\linewidth}@{}}
\toprule
\textbf{Dataset} & \textbf{Scale} & \textbf{License} & \textbf{Additional notice} \\
\midrule
GPT-IMAGE-EDIT-1.5M~\cite{wang2025gptimageedit}
& $>$1.5M & CC BY-NC 4.0 & Notes OpenAI's competing-model condition separately. \\
SciDraw-6K~\cite{chen2026scidraw6k}
& 6k & CC BY 4.0 & Asks users to verify current provider restrictions. \\
DiffusionDB~\cite{wang2023diffusiondb}
& 14M & CC0 1.0 & Documents generator-service terms separately. \\
Crello~\cite{crello_dataset_card_2026}
& 23k & CDLA-Permissive 2.0 & Also cites VistaCreate terms, disclaims ownership and excludes source files. \\
\bottomrule
\end{tabular}
\end{table*}

The precedents in \cref{tab:supp_license_precedents} demonstrate that generated-image datasets have been released under several standardized licenses, but they do not by themselves establish which rights a different dataset may grant. The closest OpenAI precedent, GPT-IMAGE-EDIT-1.5M, uses CC BY-NC 4.0 and separately notes OpenAI's competing-model condition~\cite{wang2025gptimageedit}. SciDraw-6K uses CC BY 4.0 for Gemini-generated illustrations but asks downstream users to independently verify current provider restrictions~\cite{chen2026scidraw6k}. DiffusionDB uses CC0 1.0 while separately documenting the terms of the service through which its Stable Diffusion images were generated~\cite{wang2023diffusiondb}. Following the same general principle, the SynthGD release will distinguish the license we grant from generator-specific and source-specific notices.

The release will contain synthetic previews, reconstructed elements, renderer-compatible metadata and font-family identifiers, but not third-party font files. Before release, we will apply the safeguards described below.

The SynthWiki prompts explicitly instruct the generator to replace real brand names with fictional equivalents and to avoid controversial content. This reduces the intentional appearance of identifiable brands but does not guarantee that the generated outputs are free of recognizable names, marks or sensitive material. We have not yet completed a dataset-wide content audit. Before release, we will use the text recovered by our pipeline to flag real-world entities for manual review, document the remaining limitations in the dataset card and provide a public contact through which problematic samples can be reported and removed from subsequent versions.

\subsection{Intended Use, Representation and Bias}

\textbf{Intended use.} SynthGD is released for research on structured graphic design, in particular layout generation, design and poster generation, layer decomposition and de-rendering, and typography recovery. It is intended as training and development data, and as a way to study how much structure can be recovered from generated raster designs. It is not a benchmark of human design practice.

\textbf{Representational skew.} SynthGD inherits several biases that users should be aware of. It is English and Latin-script by default. SynthCrello follows the language of its Crello anchors, and the SynthWiki prompt templates explicitly request that most of the design text be in English. \cref{sec:supp_multilingual} shows that the reconstruction pipeline itself operates on other scripts, but the released data is overwhelmingly English. The visual distribution is that of two image-generation models, so their aesthetic priors, their preference for certain layout archetypes, and their failure modes are baked into the dataset rather than sampled from the world. The topic distribution is similarly constructed. It comes from the Crello template catalog in the case of SynthCrello, which is weighted toward social-media and small-business marketing material and from a hand-curated taxonomy of $50$ design domains in the case of SynthWiki, which we deliberately weighted toward small-business marketing, public-service, education, hospitality and creator-economy verticals. Finally, the canvas distribution is narrow. SynthCrello uses seven canvas sizes, and SynthWiki uses three, compared with $50$ canvas sizes in the Crello test set.

\textbf{Depictions of people and brands.}
Designs generated for topics involving people inherit whatever demographic priors the generator holds, and one of the SynthCrello prompt templates explicitly asks for photorealistic people. We neither audit nor balance the resulting depictions, and we do not recommend using SynthGD to study representation in design. The SynthWiki prompt templates instruct the model to replace real brand names with fictional equivalents and to avoid controversial content. We treat this as a preventive measure rather than a verified property of the outputs and therefore document the residual risk and planned release safeguards above.

\section{Image Generation Prompting Strategies}
\label{sec:supp_prompting}

As mentioned in the main paper, we observe a large gap in the prompting requirements of open-weight and closed-source image generation models. The open-weight Qwen-Image-2512~\cite{wu2025qwen_image} is a pure diffusion-based image generation model that expects long, highly descriptive and structured prompts that explicitly enumerate every text element of the design, similar to the prompts it was trained on. On the other hand, the closed-source GPT Image 2~\cite{gpt_image_2} likely consists of multiple components and we believe that it likely pre-processes the user's prompt before passing it to the main image generation model. As a result, GPT Image 2 does not require the same level of prompt detail as Qwen-Image-2512. Instead, it can produce coherent text-rich designs from a short topic sentence. The two models therefore call for substantially different prompt-engineering strategies.

\subsection{SynthCrello Prompting}
For SynthCrello, we base the prompting strategy on the original Crello~\cite{yamaguchi2021canvasvae} designs. In a first step, we extract various levels of description from the Crello designs. Then, we use an LLM to expand the topic description into a Qwen-Image-compatible prompt format. We experiment with four different prompt templates that differ in how much structure they impose on the output. The resulting four sub-datasets share design subjects but differ in structural emphasis, which lets us isolate the effect of prompt structure from the effect of topic distribution.

\paragraph{Prompt Generation.} For every Crello design in the training split, we use Qwen3-VL-30B-A3B-Instruct~\cite{bai2025qwen3_vl} to extract three levels of description from the original raster image:

\begin{itemize}
    \item \textbf{Base Prompt}: a one-sentence \textit{topic} that captures the subject of the design
    \item \textbf{Short Description}: a concise two-to-three-sentence \textit{short description}, and
    \item \textbf{Long Description}: a paragraph-level \textit{long description} that lists every text string verbatim together with stylistic cues.
\end{itemize}

\paragraph{Example description levels.}
For one National Donut Day flyer, the topic prompt is ``\textit{The design promotes a special discount offer for National Donut Day on June 7th.}'' The short description adds the visual style, including ``\textit{a vibrant, four-quadrant design with bold colors and images of donuts \dots},'' whereas the long description enumerates every design element and includes the exact copy ``\textit{Only on / National Donut Day / JUNE 7 / Use promo code / donutsday / \& get / 18\% / DISCOUNT / elrito.us}.'' The base, formatted, detailed and long-text variants are obtained by passing the topic prompt through the four prompt-writer templates below.
    
The exact instructions passed to Qwen3-VL together with the design image are reproduced in \cref{fig:supp_desc_prompts}.

\begin{figure*}[t]
    \centering
    \promptbox{
        Base Prompt}{Please identify the main topic or theme of the design shown in the image. Provide a concise description (1 sentence) that captures the essence of the design's subject matter. Just output the description without any additional commentary.
    }
    \promptbox{
        Short Description Prompt}{Please give a succinct and general description of the design. Focus on the high-level characteristics, in particular the topic of the design and its style. Just output the description without any additional commentary. The expected length is around 2-3 sentences.
    }
    \promptbox{
        Long Description Prompt}{Please provide a detailed description of the image. Provide a detailed description explicitly mentioning individual design elements and how they relate to each other. The description should be comprehensive enough to approximately reconstruct the image. Describe all visual elements present in the image, including objects, text, colors, styles, and layout. Make sure to specifically mention all the text that is shown in the image and put it in quotation marks. Do not omit any text that is present in the image! If you reference any text object, make sure you are providing its exact content. Also include the text color, font style (e.g., bold, italic), size (e.g., large, small). Just output the description without any additional commentary.
    }
    \caption{
        Description-extraction prompts passed to Qwen3-VL alongside each Crello design image, used to obtain the topic, short, and long descriptions that feed the downstream prompt-writer templates.
        }
    \label{fig:supp_desc_prompts}
\end{figure*}

\begin{figure*}[t]
    \centering
    \promptbox{
        \tagbase/\tagfmt/\tagdet/\taglng\ Prompt Template}{\hlbase{You are a professional image prompt writer. Your job is to write effective prompts that are input to an image generation model. Please provide an effective prompt for a professional graphic design.} \{design\_topic\} \hlbase{If the topic is not precise enough, avoid being too general. Instead be specific about locations, product names, etc. Be descriptive and concise. Make sure to include all the text in the output prompt, this includes any supporting text that you reference.} \hllng{Text can be short or long. Don't hesitate to include longer text.} \hldet{Try to include more than two elements. For example, multiple text elements or additional embellishments that serve a design purpose. If the design contains people, make sure that they are photo-realistic.} \hlfmt{Make sure to follow the output format below. Do not use any brackets.}\\[2pt]
        \hlfmt{- Output Format}\\
        \hlfmt{Graphic design featuring [main content elements], [composition / layout structure], [typography description], [color palette], [style / design movement reference], [quality and cleanliness constraints], [optional mood or brand tone].}\\[2pt]
        \hlfmt{- Explanations}\\
        \hlfmt{Main content elements: Key visual objects, icons, photos, illustrations etc.}\\
        \hlfmt{Composition / layout structure: Grid layout, Swiss-style layout, centered composition, asymmetrical balance, left-image right-text, rule-of-thirds, layered cards, etc.}\\
        \hlfmt{Typography description: Font style, size hierarchy, placement, text content. Example: ``large bold sans-serif headline reading `BUILDING TOMORROW', smaller subheading below reading `Help create the future!'\,''.}\\
        \hlfmt{Color palette: Specify 2--4 colors or tone families. Example: ``black, white, and pastel cyan accents''.}\\
        \hlfmt{Style / design reference: Swiss modernist, Bauhaus, minimalism, brutalist, etc.}\\
        \hlfmt{Quality constraints: ``clean margins'', ``sharp edges'', ``high-resolution'', ``no clutter'', ``balanced whitespace'', ``professional print-ready look''.}\\
        \hlfmt{Mood / brand tone: Bold, playful, colorful, youthful, sophisticated, etc.}
    }
    \caption{
        Combined prompt-writer template for SynthCrello. The four variants share the same core instructions (\hlbase{peach}, used by all four). The \tagfmt\ variant adds the slot-filling output format and explanations (\hlfmt{blue}, inherited by \tagdet\ and \taglng), whereas the \tagdet\ variant additionally requests compositional richness and photo-realistic people (\hldet{yellow}). The \taglng\ variant additionally permits paragraph-level body copy (\hllng{green}). The blue \{design\_topic\} token is the Crello-derived topic substituted at run time.
    }
    \label{fig:supp_prompt_templates}
\end{figure*}

\paragraph{Image Prompt Conversion.} While short and long descriptions are fed directly as the input prompt to Qwen-Image-2512, the topic description is wrapped in an LLM, Qwen3-30B-A3B-Instruct~\cite{yang2025qwen3}, prompt-writer instruction that asks the model to expand it into a Qwen-Image-compatible prompt while preserving all text content. We explore four prompt-writer templates that differ in how much structure they impose on the output:
\begin{itemize}
    \item \textbf{Base Prompt Template}: a minimal template that simply asks for a Qwen-Image-compatible prompt.
    \item \textbf{Formatted Prompt Template}: a template that requires a fixed slot-filling structure, with explicit slots for main content elements, composition/layout, typography, color palette, style reference, quality constraints, and optional mood/brand tone.
    \item \textbf{Detailed Prompt Template}: a variant that further demands compositional richness and photo-realistic people, while still following the structured slot-filling format.
    \item \textbf{Long-text Prompt Template}: a variant that explicitly permits paragraph-level body copy in the output prompt, while still following the structured slot-filling format.
\end{itemize}
We provide the full prompt-writer template in \cref{fig:supp_prompt_templates}. All four variants share the same Crello topic, so the resulting datasets share design subjects but differ in structural emphasis. This design choice lets us isolate the effect of prompt structure from the effect of topic distribution.

\subsection{SynthWiki Prompting}

\paragraph{Topic generation.}
For the SynthWiki dataset, we collect a large pool of design topics by querying the Wikimedia API for Wikipedia article and category titles~\cite{wikimedia_api_2026} rather than relying on the Crello topic distribution. We start from a hand-curated taxonomy of 50 graphic-design domains (food and beverage, events, health, technology, retail and e-commerce, weddings and celebrations, etc.), each populated with seven to ten manually selected Wikipedia seed categories (399 seed categories in total). The taxonomy is intentionally weighted toward small-business marketing, public-service, education, hospitality, and creator-economy verticals, which together make up the bulk of real-world graphic-design demand and are underrepresented in Crello.

From each seed category we perform a depth-1 breadth-first traversal of the MediaWiki \texttt{categorymembers} API, keeping at most 25 sub-category nodes per seed and at most 30 article pages per category. A built-in filter discards Wikipedia-meta sub-categories, administrative categories, and high-fanout faceting categories that produce many near-duplicate siblings. Pages that are themselves disambiguation pages, lists, or biographies of individuals are also dropped. We sample at most three seed categories per domain (150 seed categories in total), which produces 36{,}816 candidate article pages. The crawler then balances the pool across the 50 domains and caps it at 10{,}000 candidates, with each candidate emitted as a \texttt{(domain, subdomain, subject)} triple where the subject is the Wikipedia page title.

We deduplicate the 10{,}000-candidate pool against the \texttt{normalized\_subject} field (the Wikipedia page title after lower-casing and whitespace cleanup), leaving \textbf{9{,}318 unique \texttt{(domain, subdomain, subject)} triples} balanced across the 50 domains (roughly 190--200 per domain). These triples are the only input the downstream GPT Image 2 templates receive.

\paragraph{GPT Image 2 prompts.}
In preliminary testing, we found that GPT Image 2 does not require the same level of structural prompting as Qwen-Image-2512. Feeding in just the Wikipedia subject and its subdomain is enough to produce coherent text-rich designs, with the subdomain acting as a soft hint that the model uses to interpret unusually specific subjects more loosely. For each topic triple, we therefore wrap the subject and subdomain in a single GPT Image 2 instruction. We iterated on this instruction across three increasingly constrained variants, each of which we ran on a separate batch of topics. The corresponding generated images make up the three GPT Image 2 subsets used in the SynthWiki experiments. The three template variants are reproduced in \cref{fig:supp_gpt_prompts}, with \texttt{\{subject\}} and \texttt{\{subdomain\}} as the Wikipedia-derived slots and \texttt{\{ratio\}} sampled uniformly from $\{3{:}4, 9{:}16, 4{:}3\}$.

\begin{figure*}[t]
    \centering
    \promptbox{Initial Prompt Template}
        {Using \{subject\} (\{subdomain\}) as creative inspiration, produce a realistic and visually compelling graphic design --- it could be a poster, advertisement, packaging, editorial piece, or any other format that feels natural for the topic. Replace any real brand names with fictional equivalents and avoid controversial content. Aspect ratio \{ratio\}.
        }
    \promptbox{Refined Prompt Template}
        {Using \{subject\} (\{subdomain\}) as creative inspiration, create a specific real-world design artifact --- most likely a typographic poster, photographic advertisement, illustrated flyer, or event announcement. Do not use icon grids, pictographs, or diagrammatic layouts. Favor bold typography, photography, illustration, or abstract visual composition instead. Most of the text in the design should be in English. Choose the most appropriate visual style from the following five options: (1) Swiss International Style (rigid grid, Helvetica, abundant whitespace, objective photography); (2) Art Nouveau (sinuous botanical curves, ornamental flowing typography, muted gold and sage); (3) 1970s Retro Americana (warm earth tones, slab serifs, overlapping arches, woodgrain textures); (4) Memphis / Postmodern (scattered pastel geometry, squiggles and polka dots, anti-minimalist maximalism); (5) Luxury Typographic (restrained palette, elegant high-contrast serif, generous whitespace, understated opulence). Replace any real brand names with fictional equivalents and avoid controversial content. Aspect ratio \{ratio\}.
        }
    \promptbox{Flat Design Prompt Template}
        {Using \{subject\} (\{subdomain\}) as creative inspiration, create a specific real-world design artifact --- most likely a typographic poster, photographic advertisement, illustrated flyer, or event announcement. Do not use icon grids, pictographs, or diagrammatic layouts. Favor bold typography, photography, illustration, or abstract visual composition instead. \textbf{The design should feel text-rich in the way a real printed artifact would be --- include a headline, supporting body copy, and at least one of: a date, location, tagline, contact detail, or descriptive paragraph. Text should be well-composed and hierarchically structured, not cluttered.} Most of the text in the design should be in English. Choose the most appropriate visual style from the following three options: \{styles\}. Replace any real brand names with fictional equivalents and avoid controversial content. Aspect ratio \{ratio\}.
        }

    \caption{
        \textbf{GPT Image 2 prompt templates used for the three SynthWiki subsets.} The templates are increasingly constrained, moving from a free-form brief to an explicit text-content requirement and style sampling in the last version.
        }
    \label{fig:supp_gpt_prompts}
\end{figure*}

In the first version of the prompt template, we noticed that the generated images converged to icon-grid layouts, which are not representative of real-world graphic-design references. We therefore added explicit instructions to avoid icon grids and instead favor typographic posters, photographic advertisements, illustrated flyers, or event announcements. To steer the model away from generic designs, we also added a list of five canonical style descriptors that the model can choose from, which are inspired by real-world design movements and yield more visually interesting designs. In fact, the resulting designs were often too visually complex to be decomposed reliably by our pipeline. As a result, we added explicit text-content requirements in the third version of the prompt template. Since some of the previous designs produced foreign language text, especially when the topic was related to a concept or location outside the English-speaking world, we also added a requirement that most of the text in the design should be in English. In the future, however, this could also be used to create more diverse datasets by explicitly requesting foreign-language text in the prompt.

\begin{figure*}[p]
    \centering
    \begin{subfigure}{\linewidth}
        \centering
        \includegraphics[width=.98\linewidth]{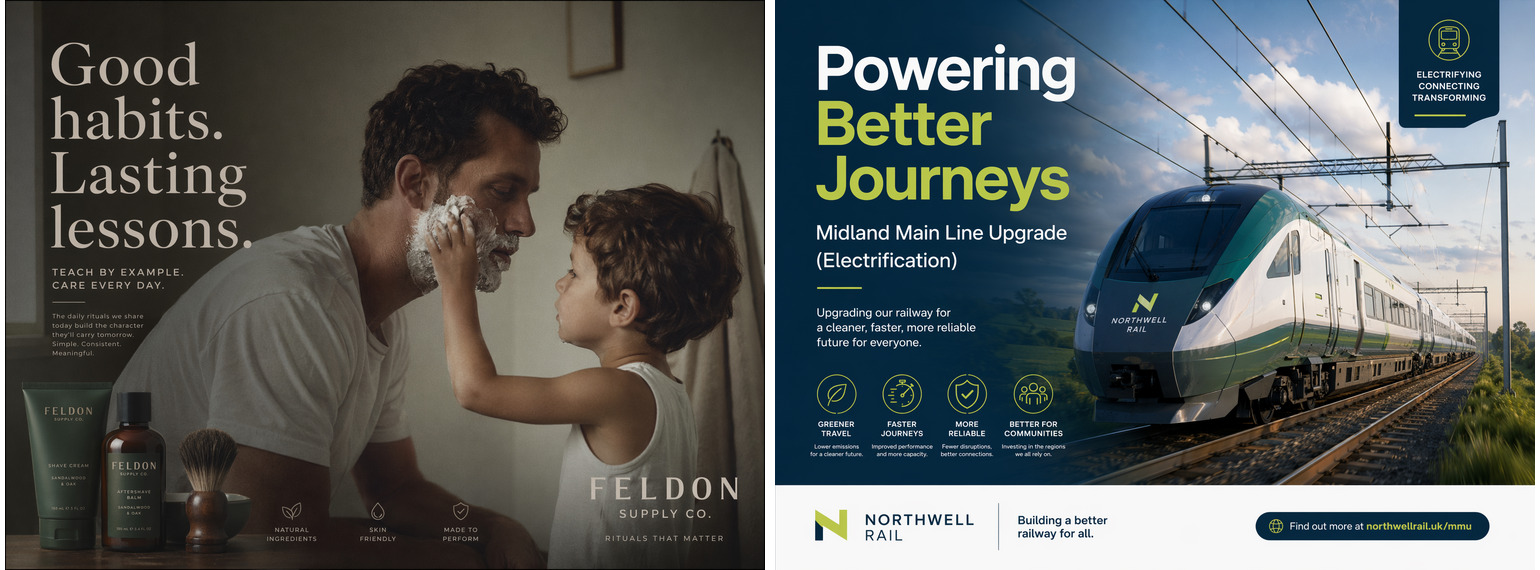}
        \caption{Initial Prompt Template}
        \label{fig:supp_synthwiki_initial}
    \end{subfigure}
    \\
    \begin{subfigure}{\linewidth}
        \centering
        \includegraphics[width=.98\linewidth]{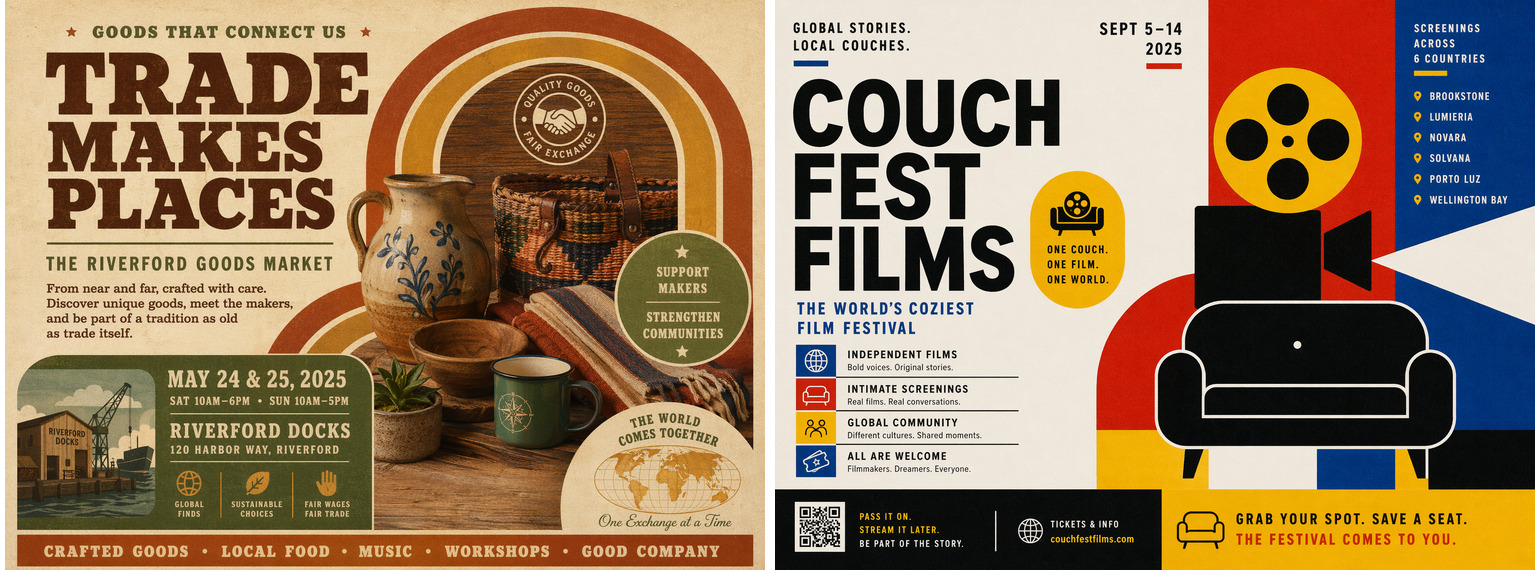}
        \caption{Refined Prompt Template}
        \label{fig:supp_synthwiki_refined}
    \end{subfigure}
    \\
    \begin{subfigure}{\linewidth}
        \centering
        \includegraphics[width=.98\linewidth]{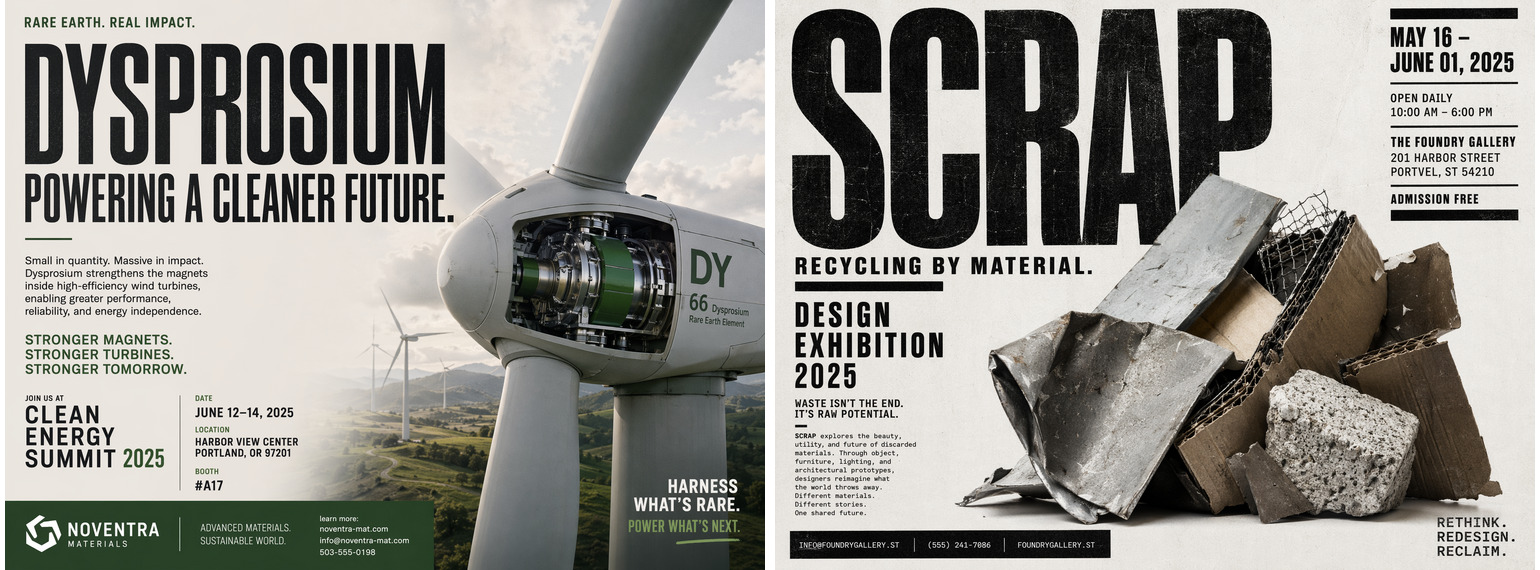}
        \caption{Flat Design Prompt Template}
        \label{fig:supp_synthwiki_flat}
    \end{subfigure}
    \caption{
        \textbf{Representative SynthWiki designs generated by GPT Image 2 for each of the three prompt templates in \cref{fig:supp_gpt_prompts}.} \subref{fig:supp_synthwiki_initial} The free-form \emph{Initial} template yields coherent but often generic, photography-led advertisements. \subref{fig:supp_synthwiki_refined} The \emph{Refined} template, which samples one of five canonical style descriptors, produces visually richer and more stylistically diverse designs. \subref{fig:supp_synthwiki_flat} The \emph{Flat Design} template adds explicit text-content and hierarchy requirements, yielding text-rich, well-structured artifacts that are easier for our pipeline to decompose. 
    }
    \label{fig:supp_synthwiki_examples}
\end{figure*}

\Cref{fig:supp_synthwiki_examples} shows representative GPT Image 2 designs generated by each of the three SynthWiki prompt templates, illustrating how the increasingly constrained prompts affect the resulting designs.

\section{Element Reconstruction Details}
\label{sec:supp_reconstruction}

\subsection{Detecting Design Elements}

The element-detection stage operates on each RGBA layer independently, fuses the per-layer detections, and then classifies each detection as an image, shape or text element.

\begin{algorithm*}[t]
\caption{Layer-wise Non-text Element Detection. The morphology, alpha and texture thresholds ($\tau_\alpha$, $\tau_p$, $\tau_d$, $\tau_t$, $\tau_v$, $\tau_e$, $A_{\min}$, kernel radius $r$) take the default values reported in \cref{sec:supp_implementation}.}
\label{alg:elem_detect}
\begin{algorithmic}[1]
\Require RGBA layer $I$, fitted text elements $T$
\Ensure Non-text elements $E$
\State $M_{\text{text}} \gets \Call{BuildTextMask}{T}$
\State $F \gets \alpha(I) \ge \tau_{\alpha}$
\State $F \gets F \land \neg \Call{Dilate}{M_{\text{text}}}$
\State $F \gets \Call{MorphClose}{F, r}$
\State $C \gets \Call{ConnectedComponents}{F}$
\State $E \gets \emptyset$
\ForAll{$c \in C$}
    \If{$\Call{Area}{c} < A_{\min}$}
        \State \textbf{continue}
    \EndIf
    \State $x \gets \Call{Crop}{I, c}$
    \State $s \gets \Call{MeasureStats}{x, c, M_{\text{text}}}$
    \State $\mathrm{mono} \gets s.\mathrm{purity} \ge \tau_p
        \lor s.\mathrm{colorDelta} \le \tau_d$
    \State $\mathrm{imageLike} \gets
        (\neg \mathrm{mono} \land s.\mathrm{texture} \ge \tau_t)
        \lor s.\mathrm{colorVar} \ge \tau_v
        \lor (\neg \mathrm{mono} \land s.\mathrm{edgeDensity} \ge \tau_e)$
    \If{$\mathrm{imageLike} \land s.\mathrm{colorVar} \ge \tau_v$}
        \State $\mathrm{type} \gets \textsc{Image}$
    \ElsIf{$\mathrm{mono}$}
        \State $\mathrm{type} \gets \textsc{Shape}$
    \ElsIf{$\mathrm{imageLike}$}
        \State $\mathrm{type} \gets \textsc{Image}$
    \Else
        \State $\mathrm{type} \gets \textsc{Unknown}$
    \EndIf
    \If{$\Call{TextNeighborhoodOverlap}{c, M_{\text{text}}}$ is high}
        \State \textbf{continue}
    \EndIf
    \State $E \gets E \cup \{(\mathrm{type}, \Call{BBox}{c}, \Call{Contour}{c}, s)\}$
\EndFor
\State \Return $E$
\end{algorithmic}
\end{algorithm*}

\paragraph{Layer-wise non-text detection.}
For non-text elements, we follow the procedure summarized in Algorithm~\ref{alg:elem_detect}. Each layer is first binarized by thresholding the alpha channel at $\tau_\alpha = 50/255$, after which the text-pixel mask (built from the OCR detections of the next paragraph and dilated by a small kernel) is subtracted to avoid emitting OCR-covered regions as non-text elements. The resulting foreground is morphologically closed and decomposed into connected components, each of which is cropped and analyzed with a set of low-level statistics: the dominant-color purity and Lab-space delta obtained from a $k{=}2$ k-means clustering, the variance of the Laplacian (texture), the mean Canny~\cite{canny} edge density, the spectral slope of the log power spectrum, and the per-channel color variance. A component is labeled as a shape when the dominant-color purity exceeds $0.70$ or the inter-cluster Lab delta is below $10$. Otherwise, an image label is assigned when the texture variance, edge density, or per-channel color variance exceeds heuristic thresholds (we use the defaults $\geq 250$, $\geq 0.05$, and $\geq 1200$, respectively). The remaining components are flagged as unknown and discarded.

This deliberately permissive policy is paired with two safeguards. First, any monochrome blob that covers more than $20\%$ of its parent layer and contains a visually distinct minority color (cluster purity $< 0.99$ and Lab delta $> 40$) is further decomposed into per-color sub-shapes using k-means clustering with $k \in \{2,\dots,5\}$, which avoids treating composite vector graphics as a single shape. Second, a soft shadow detector inspects each non-text component for the typical signature of a designer-placed drop shadow (monotone Gaussian-blurred edge, low chroma in Lab space, near-zero internal edge density) and removes confirmed shadows when the \texttt{--drop\_shadows} flag is set, which is the default for the SynthGD dataset. A shadow score is computed from the gradient and chroma statistics, modulated by darkness, and thresholded at $0.55$.

\paragraph{Text detection and grouping.}
Text elements are detected with PaddleOCR 3.3~\cite{cui2025paddleocr30technicalreport} in standard mode. We run OCR both on the individual layers and on the original composite, and merge the resulting word-level boxes with polygon-IoU non-maximum suppression. Detections with confidence below $0.5$, with bounding boxes smaller than $4\times 8$ pixels, or with extreme aspect ratios are discarded. For each surviving box, we estimate the local text angle from the polygon and re-run OCR on a rotated crop when the angle exceeds $5^{\circ}$, which substantially improves recovery of rotated headlines.

Word-level boxes are then grouped into logical text blocks. We initially explored two heuristic baselines (bounding-box proximity / cap-height bucketing), but found that a single vision-language pass over the composite produces grouping that is substantially more aligned with the original design intent, especially for hierarchical layouts that mix headlines, sub-headlines, and body copy. We use Qwen3-VL-30B-A3B-Instruct~\cite{bai2025qwen3_vl} together with the prompt reproduced in \cref{fig:supp_text_extraction}, which asks the model to return a strict-JSON object whose schema explicitly tracks per-group and per-subgroup typography, hierarchical boolean flags (\texttt{has\_underlay}, \texttt{has\_outline}, \texttt{has\_shadow}, \texttt{is\_scene\_text}, \texttt{is\_logo}), and a list of ignored regions for text that is embedded in photographs or other raster content. In our pipeline, each subgroup is matched to one or more OCR words by a normalized text-similarity score (case- and punctuation-insensitive sequence ratio), keeping only matches above $0.65$, and the union bounding box of the matched OCR words becomes the subgroup's target region.

\begin{figure*}[p]
\centering
\promptbox{Design-text extraction prompt (Qwen3-VL-30B-A3B-Instruct)}{You are an expert design-text analyzer. Extract all intentional typography from the graphic design image.\\[2pt]
Return STRICT JSON only --- no markdown, no prose, no code fences. Your response must begin with \texttt{\{}.\\[2pt]
WHAT TO INCLUDE --- design text: Text a designer intentionally placed as a text layer: headlines, body copy, captions, labels, buttons, taglines, decorative lettering, etc.\\[2pt]
WHAT TO EXCLUDE --- non-design text: Text visible inside embedded photos, product packaging, screenshots, paintings, captured scene signage, or logos that are part of an image asset. Place ambiguous cases in ignored\_regions with reason ``uncertain\_embedded\_text''.\\[2pt]
GROUPING RULES:\\
- A group = one original text box in the design. Collect all words/lines that share the same logical container.\\
- A group may have mixed styles (e.g.\ a headline with one highlighted word in a different color or size). In that case, split it into subgroups --- each covering a contiguous run of uniform style with its own tight bounding box.\\
- If the entire group has a single uniform style, use exactly one subgroup.\\[2pt]
ATTRIBUTE ESTIMATION: For every subgroup estimate the fields below. Set a field to null when it cannot be reliably determined and lower confidence accordingly.\\[2pt]
OUTPUT JSON SCHEMA:\\
\{ ``image\_size'': \{``width'': int, ``height'': int\}, ``text\_groups'': [ \{ ``group\_id'': ``g1'', ``text'': ``full group text in reading order'', ``has\_underlay'': bool, ``has\_outline'': bool, ``has\_shadow'': bool, ``rotation\_deg'': float or null, ``background\_type'': ``image|monochrome|null'', ``confidence'': float, ``subgroups'': [ \{ ``text'': ``text of this style segment'', ``lines'': [``line 1'', ``line 2''], ``attributes'': \{ ``text\_color'': \{``hex'': ``\#RRGGBB'', ``name'': ``descriptive color name or null''\}, ``font\_family\_guess'': ``string or null'', ``font\_style'': ``normal|italic|oblique|null'', ``font\_weight'': ``thin|light|regular|medium|semibold|bold|black|null'', ``font\_size\_px'': float or null, ``letter\_spacing\_px'': float or null, ``line\_spacing\_px'': float or null, ``text\_align'': ``left|center|right|justify|null'', ``case\_style'': ``uppercase|lowercase|titlecase|mixed|null'', ``has\_underline'': bool \} \} ] \} ], ``ignored\_regions'': [ \{ ``detected\_text'': ``string'', ``reason'': ``embedded\_photo\_text|logo\_text|decorative\_non\_design\_text|uncertain\_embedded\_text'' \} ] \}\\[2pt]
FIELD NOTES:\\
- background\_type: ``image'' if the text sits on a photograph, illustration, or visually complex image region; ``monochrome'' if the text sits on a flat/solid-color area; null if genuinely ambiguous.\\
- has\_underline: true if the text carries a visible underline decoration.\\[2pt]
CONSTRAINTS:\\
- List groups in reading order (top-left to bottom-right).\\
- Keep text exactly as seen --- preserve punctuation and casing.\\
- If no design text is found, return \texttt{``text\_groups'': []}.}
\caption{\textbf{Design-text extraction prompt passed to Qwen3-VL-30B-A3B-Instruct on the rasterized composite.} The prompt returns a strict-JSON object containing one entry per logical text group, with stylistic subgroups, hierarchical decoration flags, and an explicit list of ignored regions for text that is part of a photograph or logo asset.}
\label{fig:supp_text_extraction}
\end{figure*}

The VLM also predicts a rough font size and color. These predictions are imprecise (the font family in particular tends to be a generic descriptor such as ``bold sans-serif''), but they constrain the search space of the next stage and are particularly helpful for groups with few visible words or with text colors that are hard to recover from the rasterized mask alone.

\subsection{Matching and Fitting Fonts}
\label{sec:supp_font_fitting}

\paragraph{Font matching.}
For each grouped text element, we render a fixed crop of the original composite around the text and embed it with the open-source font recognition model Lens~\cite{mixfont_lens_2026}. Lens supports 983 font families, which we use as the font vocabulary throughout the experiments. We retrieve the top-$k=5$ candidates per crop and, when a group contains multiple subgroups of the same style, aggregate the per-word retrievals using sum-of-scores voting. When the VLM reports a font family guess in the structured output, the candidate list is reranked so that families whose name is a fuzzy match for the guess (after lowercasing and punctuation removal) move up in the ranking, but never replace a strictly higher-scoring Lens candidate. For evaluation purposes, we additionally report the fraction of text elements whose ground-truth font is contained in the Lens vocabulary (\textit{Match} in \cref{tab:ablation}). The strict accuracy (\textit{Acc.}) is only computed on this matchable subset.

\begin{algorithm*}[t]
\caption{Font Fitting for a Text Element. The font-size, tracking, line-height and alignment grids ($\mathcal{S}, \mathcal{T}, \mathcal{H}, \mathcal{A}$), the jitter radius $\delta$, spill cap $\tau_\sigma$, score floor $\tau_S$, and spill weight $\lambda$ take the default values reported in \cref{sec:supp_implementation}.}
\label{alg:font_fit}
\begin{algorithmic}[1]
\Require Text element $g$ with lines $L$ and bounding box $B$; target crop $x$; VLM-predicted text color $\hat{c}$; top-$k$ Lens font candidates $\mathcal{F}$
\Ensure Fitted parameters $\theta^{*} = (f^{*}, s^{*}, t^{*}, h^{*}, a^{*}, p^{*})$, recovered color $c^{*}$, score $S^{*}$
\State $\mathcal{M} \gets \Call{TargetMasks}{x, \hat{c}}$ \Comment{Otsu on $\alpha$ and color distance; filled fallback}
\State \emph{// Stage A: coarse (font, size) ranking}
\State $\mathcal{C}_A \gets \emptyset$
\ForAll{$f \in \mathcal{F},\ s \in \mathcal{S}$}
    \State $R \gets \Call{Render}{L, f, s}$
    \State $\mathcal{C}_A \gets \mathcal{C}_A \cup \{(f, s,\ \Call{GeomScore}{R, B})\}$
\EndFor
\State $\mathcal{F}^{(6)} \gets \Call{TopK}{\mathcal{C}_A, 6}$ \Comment{promote top-6 (font, size) pairs to Stage B}
\State \emph{// Stage B: pixel-level search with target-mask selection}
\State $S^{*} \gets -\infty;\ M^{*} \gets \emptyset$
\ForAll{$(f, s) \in \mathcal{F}^{(6)},\ t \in \mathcal{T},\ h \in \mathcal{H},\ a \in \mathcal{A}$}
    \State $R \gets \Call{Render}{L, f, s, t, h, a}$
    \ForAll{$M \in \mathcal{M}$}
        \State $p \gets \Call{BestPlacement}{R, M, \delta}$ \Comment{jitter $\pm \delta$ on each axis}
        \State $\sigma \gets \Call{Spill}{R(p), M}$
        \If{$\sigma > \tau_\sigma$}
            \State \textbf{continue}
        \EndIf
        \State $S \gets 0.45\cdot\mathrm{IoU} + 0.30\cdot F_1 + 0.15\cdot\mathrm{IoU}_{\mathrm{bbox}} + 0.10\cdot\rho - \lambda\sigma$
        \If{$S > S^{*}$}
            \State $S^{*} \gets S;\ \theta^{*} \gets (f, s, t, h, a, p);\ M^{*} \gets M$
        \EndIf
    \EndFor
\EndFor
\If{$S^{*} < \tau_S$}
    \State \Return \textsc{NoFit}
\EndIf
\State $\theta^{*} \gets \Call{RefineSize}{\theta^{*}, \pm 2}$ \Comment{$\pm 2$ size sweep at fixed $t, h, a$}
\State $c^{*} \gets \Call{MedianRGB}{x, M^{*}}$
\State \Return $(\theta^{*}, c^{*}, S^{*})$
\end{algorithmic}
\end{algorithm*}

\paragraph{Font fitting.}
Given the top-$k$ retrieved font candidates, font fitting selects the rendering parameters that best reproduce the observed text mask. The procedure is summarized in Algorithm~\ref{alg:font_fit}. We rasterize each candidate with the Skia-backed text renderer~\cite{skia_python_2026} at a grid of \emph{font size} $\mathcal{S}$ (up to 14 candidates evenly spaced between 6 and 260\,pixels), \emph{letter tracking} $\mathcal{T}$ (7 integer candidates in $[-6, 6]$ pixels), \emph{line height} $\mathcal{H}$ (8 multiplicative candidates between $0.85$ and $1.40$ of the font em-size), and \emph{alignment} $\mathcal{A}$ (\{left, center, right\}). For each combination we render the lines exactly as inferred by the VLM/OCR grouping, compute the rasterized mask, and place it on top of the target crop using small jitter offsets (up to $\pm \delta = \pm 8$ pixels on each axis) so that the rendered text aligns with the observed glyphs even when the predicted bounding box is slightly off. We use a two-stage hierarchical search: a coarse geometry-only pass ranks the (font, size) pairs by approximate width/height match and forwards the top-6 candidates to a full pixel-level pass that scores tracking, line height, and alignment combinations.

To handle ambiguity in the underlying text mask we generate multiple \emph{target mask candidates} per element. We segment the crop with Otsu thresholding on the alpha channel and on a color-distance map computed from the VLM-predicted text color, filter spurious components by area and aspect ratio, and additionally produce a fully-region-filled fallback when no clean mask can be obtained. Each candidate is scored by
\begin{equation*}
S = 0.45 \cdot \text{IoU} + 0.30 \cdot F_1 + 0.15 \cdot \text{IoU}_{\text{bbox}} + 0.10 \cdot \rho - \lambda \cdot \sigma,
\end{equation*}
where IoU, $F_1$ and $\text{IoU}_{\text{bbox}}$ are computed between the placed render mask and the target mask, $\rho = \min(A_R, A_T) / \max(A_R, A_T)$ is the symmetric area ratio between the render and target masks, and $\sigma = s \cdot (1 + 5s)$ is a quadratic spill term that discourages renders bleeding outside the annotated region ($s$ is the fraction of rendered pixels outside the region mask). The penalty weight $\lambda$ is $1.25$ for outside-region spill and $0.45$ for the symmetric $L_1$ edge mismatch. Candidates whose spill exceeds $15\%$ are rejected, and we further filter elements whose final score is below $0.12$ to avoid storing low-quality fits.

After the best candidate is selected, a refinement pass tries $\pm 2$ font sizes around the chosen value, with the remaining parameters fixed, to mitigate the coarse quantization of the initial size grid. The final color is estimated as the median RGB of the masked pixels, which is robust to small spill into the surrounding pixels and to anti-aliased borders.
\subsection{Re-rendering the Design}

The reconstructed elements are emitted in a format compatible with the OpenCOLE~\cite{inoue2024opencole} \texttt{cr-renderer}, which is the same renderer used to rasterize Crello designs in our quantitative evaluation. Image and shape elements are stored as cropped RGBA tiles together with their geometry (bounding box, rotation, opacity), while text elements carry the matched font family, the fitted size, tracking, line height, alignment and color, plus the recovered text content split into lines. Elements are layered in the predicted z-order from the layer decomposition stage. We treat the rendered composite as the canonical preview image of the reconstructed design and use it as the basis for the RGB $L_1$ distance reported in the main paper, while the $\alpha$-IoU is computed per layer as defined below.

\paragraph{Reconstruction metrics.}
\label{sec:supp_recon_metrics}
The \textit{RGB $L_1$} distance is the mean absolute difference between the input design image and the rendered composite, computed over all pixels and RGB channels on a $0$--$255$ scale after flattening both images onto the same background. The \textit{$\alpha$-IoU} instead evaluates the structured representation layer by layer, using the soft IoU of LayerD~\cite{suzuki2025layerd}. Let $\mathcal{L}_1, \dots, \mathcal{L}_K$ be the layers from which the elements were extracted, \ie, the output of Qwen-Image-Layered or, in the ground-truth layer settings of \cref{tab:ablation}, the ground-truth Crello layers, each resized to the canvas size, and let $A_k \in [0,1]^{H \times W}$ denote the alpha channel of $\mathcal{L}_k$. Every reconstructed element is assigned to the layer it was extracted from, and $\hat{A}_k$ denotes the alpha channel obtained by rendering only the final elements of layer $k$ with the same renderer, so elements removed by the pipeline do not contribute. If no element of a layer remains, $\hat{A}_k$ is zero everywhere. The per-layer score and the design score are
\begin{equation}
  \mathrm{IoU}_k = \frac{\sum_{p} \min\bigl(\hat{A}_k(p), A_k(p)\bigr)}{\sum_{p} \max\bigl(\hat{A}_k(p), A_k(p)\bigr)},
\end{equation}
\begin{equation}
  \alpha\text{-IoU} = \frac{1}{K} \sum_{k=1}^{K} \mathrm{IoU}_k,
\end{equation}
where $p$ runs over all pixels and $\mathrm{IoU}_k = 0$ if the denominator is zero. We report the mean over all designs of a dataset. Since the reference is the layer an element was extracted from rather than an annotated element mask, the $\alpha$-IoU measures how faithfully the editable elements reproduce the decomposed layers. All $\alpha$-IoU values in the main paper and in this supplementary material follow this definition.

\section{Implementation Details and Compute Cost}
\label{sec:supp_implementation}

\paragraph{Models and inference stack.}
All Qwen models are served through vLLM, with Qwen-Image-2512 used for image generation, Qwen-Image-Layered for layer decomposition, and Qwen3-VL-30B-A3B-Instruct for the description-extraction and text-grouping passes. We use a fixed 50 denoising steps for Qwen-Image-2512, the recommended four-layer setting for Qwen-Image-Layered, and greedy decoding ($T=0$) with structured JSON outputs for the VLM passes. PaddleOCR 3.3 runs in its standard (non-VL) mode on the GPU. Font matching uses the Lens~\cite{mixfont_lens_2026} classifier checkpoint distributed with the official repository. 

\paragraph{Reconstruction hyperparameters.}
The font fitting search uses up to 14 font sizes, 7 tracking values, 8 line-height factors, and 3 alignments per candidate font, with a top-6 promotion in the hierarchical search. We use $k{=}5$ Lens candidates per text element and filter out fits whose score is below $0.12$. OCR keeps boxes with a confidence above $0.5$ and a VLM-OCR text-matching threshold of $0.65$. The shadow detector threshold is $0.55$ with a minimum soft fraction of $0.30$. The dominant-color purity threshold for classifying a component as a shape is $0.70$.

\subsection{Compute Cost}
\label{sec:supp_compute}

\begin{table*}[t]
\centering

\caption{\textbf{Per-stage inference cost of the SynthGD pipeline.} Measured on a single NVIDIA RTX PRO 6000 Blackwell (96\,GB) over ten designs drawn from the SynthCrello long-description prompts. \textit{Load} is the model load time, which is paid once per stage per run and not per design. \textit{Peak} represents the maximum GPU memory observed over the run. The reconstruction stage is OCR and CPU-bound, and runs many workers per card. We also report the per-design inference time measured on a single NVIDIA GH200.}
\label{tab:supp_compute_cost}
\small
\setlength{\tabcolsep}{8pt}
\begin{tabular}{@{}llrrrr@{}}
\toprule
& & \multicolumn{3}{c}{\textbf{RTX PRO 6000}} & \multicolumn{1}{c}{\textbf{GH200}} \\
\cmidrule(lr){3-5}\cmidrule(l){6-6}
\textbf{Stage} & \textbf{Model} & \textbf{Load (s)} & \textbf{Design (s)} & \textbf{Peak (GiB)} & \textbf{Design (s)} \\
\midrule
Image generation    & Qwen-Image      &  35 &  61.7 & 70.5 & 33.7 \\
Layer decomposition & Qwen-Layered    &  47 &  84.7 & 64.0 & 45.1 \\
Text metadata       & Qwen3-VL-30B    & 142 &   3.6 & 79.6 & 4.35 \\
Reconstruction      & PaddleOCR, Lens &  63 &   4.7 &  2.9 & 4.75 \\
\midrule
\textbf{Total}      &                 & \textbf{286} & \textbf{154.7} & & \textbf{87.9} \\
\bottomrule
\end{tabular}

\end{table*}

Owing to varying GPU availability, we used several GPU types. Most image generation and layer decomposition models were run on nodes with $8\times$ NVIDIA B200 GPUs. We primarily used the NVIDIA RTX PRO 6000 Blackwell Max-Q (96\,GB) for pipeline development and reconstruction, while evaluation and most metadata extraction ran on NVIDIA GH200 GPUs. The downstream layout-generation experiments were trained and evaluated on one node with $8\times$ NVIDIA H200 GPUs.

For a consistent per-device comparison, we benchmarked the complete pipeline on a single RTX PRO 6000 and a single GH200 using designs drawn from the SynthCrello long-description prompts. \cref{tab:supp_compute_cost} reports the result. Pure inference takes $154.7$ seconds per design on the RTX PRO 6000, or roughly $23$ designs per hour, plus a fixed $286$ seconds of model loading that is paid once per stage per run. On the GH200, image generation takes $33.7$ seconds, layer decomposition $45.1$ seconds, text metadata extraction $4.35$ seconds, and reconstruction $4.75$ seconds per design. This gives a total of $87.9$ seconds per design, or roughly $41$ designs per hour.

The two diffusion stages account for $146$ of those $155$ seconds, so the pipeline cost is essentially the cost of generating and decomposing the raster image. CPU offloading can reduce the peak GPU memory requirement, at the cost of nearly doubling inference time in our measurements. Element reconstruction is the only stage that parallelizes freely: its per-worker peak memory is flat at $2.9$\,GiB across one, four and eight workers, so roughly $30$ workers fit on a $96$\,GB card, and the wall time for ten designs falls from $112$ to $30$ seconds between one and eight workers. In practice, we ran the reconstruction stage at $6$ to $20$ workers, which processes a complete $19{,}372$-design SynthCrello subset in two to three hours.

SynthWiki is generated through Microsoft Azure's API at about \$$0.044$ per image, so its $9{,}276$ designs cost approximately \$$410$ to generate and a further $240$ GPU-hours to decompose and reconstruct.

\section{Pipeline Validation on Crello}
\label{sec:supp_validation}

To further validate the quality of our pipeline, we run the pipeline on real Crello designs, where the ground-truth elements, layers and font annotations are known.

\subsection{Reconstruction Ablation}
\label{sec:supp_gt_ablation}
\begin{table*}[t]
\centering
\caption{\textbf{Reconstructing the Crello validation dataset with SynthGD.}
  We compare various settings: ground-truth vs. predicted \textit{Layers}/\textit{Fonts} and the use of additional structured \textit{Metadata} obtained by a VLM. Results that use ground truth information are colored in gray. Element detection reports the per-type box IoU averaged over the annotated elements, font accuracy uses the top-ranked font candidate as defined in \cref{sec:supp_gt_ablation}.
}
\label{tab:ablation}
\setlength{\tabcolsep}{4pt}
\newcommand{\gc}[1]{\textcolor{gray}{#1}}
\begin{tabular}{llc ccc cc c cc}
\toprule
& & & \multicolumn{3}{c}{Element Detection (IoU)} & \multicolumn{2}{c}{Font Detection (\%)} & Font Fitting & \multicolumn{2}{c}{Reconstruction} \\
\cmidrule(lr){4-6}\cmidrule(lr){7-8}\cmidrule(lr){9-9}\cmidrule(lr){10-11}
Layers & Fonts & Metadata &
  Text$\uparrow$ & Shape$\uparrow$ & Image$\uparrow$ &
  Match$\uparrow$ & Acc.$\uparrow$ &
  Fit Score$\uparrow$ &
  RGB $L_1$$\downarrow$ & $\alpha$-IoU$\uparrow$ \\
\midrule
\multirow{3}{*}{GT}
  & GT & \cmark
    & \gc{0.444} & \gc{0.517} & \gc{0.867} & \gc{89.1} & \gc{99.8} & \gc{0.652} & \gc{4.59}  & \gc{0.834} \\
  & Pred         & \xmark
    & \gc{0.447} & \gc{0.450} & \gc{0.844} & \gc{65.7} & \gc{46.2} & \gc{0.449} & \gc{7.63}  & \gc{0.725} \\
  & Pred         & \cmark
    & \gc{0.446} & \gc{0.517} & \gc{0.866} & \gc{89.1} & \gc{38.0} & \gc{0.611} & \gc{5.01}  & \gc{0.815} \\
\midrule
\multirow{3}{*}{Pred}
  & GT & \cmark
    & \gc{0.442} & \gc{0.374} & \gc{0.818} & \gc{88.9} & \gc{99.8} & \gc{0.605} & \gc{9.61} & \gc{0.736} \\
  & Pred         & \xmark
    & \textbf{0.442} & 0.343 & 0.801 & 67.1 & \textbf{40.1} & 0.488 & 11.69 & 0.686 \\
  & Pred         & \cmark
    & \textbf{0.442} & \textbf{0.374} & \textbf{0.816} & \textbf{88.9} & 38.1 & \textbf{0.585} & \textbf{9.78} & \textbf{0.733} \\

\bottomrule
\end{tabular}
\end{table*}

We evaluate the full reconstruction pipeline on the Crello validation set, where ground-truth elements, layers, and font annotations are available. This allows us to isolate the contribution of different stages by replacing either the layers or the fonts with ground-truth information. In every such setting, the corresponding prediction stage is not run. The ground-truth layers or fonts are passed directly into the following stages, which are then executed exactly as in the full pipeline, so a ground-truth row does not overwrite a prediction after the fact. The remaining stages still have to detect and group the elements, fit the typography and compose the design, which is why even the setting that uses ground-truth layers, ground-truth fonts and VLM metadata does not reconstruct the design perfectly. In \cref{tab:ablation}, we distinguish between ground-truth layers and layers predicted by Qwen-Image-Layered. Since layer decomposition is inherently ambiguous, evaluating predicted layers against ground-truth elements requires matching recovered elements to the annotated elements, which cannot always be done perfectly.

For predicted fonts, not all Crello fonts are present in the Lens font vocabulary. We therefore report both the fraction of text elements for which a matching font can be retrieved (\textit{Match}) and the strict font accuracy among the evaluated elements (\textit{Acc.}), where a prediction counts as correct if the top-ranked font candidate names the annotated font family. The font-fitting score measures the alignment between the rendered text and the observed text crop after optimizing rendering parameters. Finally, reconstruction quality is evaluated using the RGB $L_1$ distance between the original design and the re-rendered output and the per-layer $\alpha$-IoU defined in \cref{sec:supp_recon_metrics}.

\paragraph{Predicted layers mainly affect non-text elements and the final reconstruction.} Replacing the ground-truth layers with predicted layers leaves the text-related metrics almost unchanged. Shapes and images are affected more strongly, with IoU dropping from $0.517$ to $0.374$ and from $0.866$ to $0.816$, and the reconstruction degrades from an RGB $L_1$ of $5.01$ to $9.78$ and an $\alpha$-IoU of $0.815$ to $0.733$. This can be explained by visual artifacts introduced by the predicted layers, as Qwen-Image-Layered is limited in resolution, and by the ambiguity of the decomposition, which can split or merge annotated elements.

\paragraph{Font accuracy can be partially compensated for by font fitting.}
Although predicted fonts substantially reduce strict font accuracy, the final reconstruction degrades less severely than the drop in accuracy alone would suggest. This indicates that the fitting step can compensate for some font-family errors by adjusting scale, spacing, position, and color. However, the gap to ground-truth fonts persists in the fit score, indicating that font recognition remains a bottleneck for faithful typography.

\paragraph{Structured metadata obtained using a VLM leads to better text reconstruction.}
Adding structured metadata from the VLM improves almost all text-related metrics. With predicted layers and predicted fonts, metadata raises the font match rate from $67.1\%$ to $88.9\%$. Strict font accuracy is the exception, because the higher match rate brings harder, previously unmatched elements into the evaluated subset. Metadata also improves the font fitting score, the RGB $L_1$ distance from, and the $\alpha$-IoU. The gain, therefore, does not come from localizing text more precisely but from grouping it into the intended text elements and from typographic cues that are difficult to recover from OCR and geometry alone.

\subsection{Threshold Sensitivity Analysis}
\label{sec:supp_threshold_sensitivity}

We evaluate the five most consequential discrete decisions in the reconstruction pipeline on a fixed subset of 200 designs sampled without replacement from the $1{,}823$-design Crello validation split. We vary one threshold at a time around its production default: dominant-color purity for shape classification ($0.60/0.70/0.80$), OCR confidence ($0.30/0.50/0.70$), VLM--OCR text similarity ($0.50/0.65/0.80$), shadow score ($0.40/0.55/0.70$), and the minimum font-fit score ($0.06/0.12/0.18$). Predicted layers, cached VLM metadata, font candidates, and all remaining reconstruction and rendering settings are held fixed. Thus, the comparisons are paired on exactly the same designs and isolate threshold sensitivity rather than generation or decomposition variance.

\begin{table*}[t]
\centering
\caption{\textbf{One-factor-at-a-time threshold sensitivity on 200 fixed Crello validation designs.} Each non-default row changes only the listed threshold, while all other thresholds remain fixed. Fit is the percentage of candidate text elements retained by font fitting, and Text, Shape, Image, and Shadow are the mean retained elements per design. RGB $L_1$ compares the final re-rendering with the input, and $\alpha$-IoU compares the recovered elements with their decomposed layers (\cref{sec:supp_recon_metrics}). All 11 configurations complete all 200 designs without failure.}
\label{tab:supp_threshold_sensitivity}

\begin{tabular*}{\textwidth}{@{\extracolsep{\fill}}ll c c c c c c c c@{}}
\toprule
Swept decision & Value & Fit (\%)$\uparrow$ & Text & Fit score$\uparrow$ & Shape & Image & Shadow & RGB $L_1$$\downarrow$ & $\alpha$-IoU$\uparrow$ \\
\midrule
\textbf{All defaults} & -- & 96.6 & 3.835 & 0.599 & 4.480 & 2.970 & 1.400 & 10.726 & 0.7310 \\
\midrule
\multirow{2}{*}{Shape purity} & 0.60 & 96.6 & 3.835 & 0.599 & 5.080 & 2.410 & 1.395 & 10.738 & 0.7309 \\
 & 0.80 & 96.6 & 3.835 & 0.599 & 4.060 & 3.385 & 1.400 & 10.726 & 0.7311 \\
\midrule
\multirow{2}{*}{OCR confidence} & 0.30 & 96.7 & 3.855 & 0.598 & 4.485 & 2.975 & 1.390 & 10.734 & 0.7311 \\
 & 0.70 & 96.8 & 3.810 & 0.598 & 4.520 & 2.965 & 1.400 & 10.680 & 0.7324 \\
\midrule
\multirow{2}{*}{VLM--OCR similarity} & 0.50 & 96.1 & 3.830 & 0.596 & 4.460 & 2.995 & 1.370 & 10.887 & 0.7302 \\
 & 0.80 & 97.7 & 3.775 & 0.598 & 4.525 & 3.000 & 1.415 & 10.594 & 0.7325 \\
\midrule
\multirow{2}{*}{Shadow score} & 0.40 & 96.6 & 3.835 & 0.599 & 4.440 & 2.955 & 1.765 & 10.799 & 0.7286 \\
 & 0.70 & 96.6 & 3.835 & 0.599 & 4.555 & 3.030 & 0.980 & 10.686 & 0.7345 \\
\midrule
\multirow{2}{*}{Font-fit floor} & 0.06 & 98.1 & 3.895 & 0.591 & 4.490 & 2.925 & 1.400 & 10.766 & 0.7305 \\
 & 0.18 & 95.8 & 3.805 & 0.602 & 4.505 & 2.970 & 1.405 & 10.703 & 0.7314 \\
\bottomrule
\end{tabular*}

\end{table*}

\Cref{tab:supp_threshold_sensitivity} shows that the final reconstruction remains stable over the tested ranges. Across all ten perturbations, the largest absolute change from the common baseline is $0.161$ RGB $L_1$ and $0.0035$ $\alpha$-IoU. The intermediate statistics show the expected trade-off between precision and retention. Shape purity substantially changes the label allocation (from 5.080 shapes and 2.410 images per design at $0.60$ to 4.060 and 3.385 at $0.80$), yet changes the final image by at most $0.012$ RGB $L_1$ and $0.0001$ $\alpha$-IoU. A stricter VLM--OCR threshold retains fewer fitted text elements (3.775 per design at $0.80$ versus 3.830 at $0.50$), while excluding weak matches slightly improves the aggregate reconstruction metrics. The shadow threshold has the largest effect on $\alpha$-IoU because it directly controls removal. The mean number of detected shadows changes from 1.765 at $0.40$ to 0.980 at $0.70$, while $\alpha$-IoU changes by less than $0.006$ between these endpoints. Finally, lowering the font-fit floor from $0.12$ to $0.06$ raises fit retention from 96.6\% to 98.1\% but lowers the mean fit score from 0.599 to 0.591. Raising it to $0.18$ retains 95.8\% and raises the mean score to 0.602. The defaults, therefore, provide a middle operating point rather than being selected post hoc to optimize a single reconstruction metric.

\section{MLLM-as-a-Judge Evaluation}
\label{sec:supp_judge}

Because there is no single accepted automatic metric for graphic-design quality, we rely on an MLLM-as-a-judge protocol. A vision-language model is shown a single rendered design and returns rubric scores in strict JSON format, which we average across a dataset. The judge is presented with one design at a time, decodes deterministically ($T=0$) under a fixed JSON schema, and never sees the source prompt, so the score reflects only the rendered design. To ensure our conclusions are not artifacts of a particular rubric or judge model, we evaluate each design across three rubrics of increasing granularity and four judge models, and verify that the resulting ranking of the dataset is stable.

\paragraph{Rubrics.}
We use three rubric prompts, provided in \cref{fig:supp_judge_prompts}. The \textbf{simple} rubric scores five intuitive dimensions (\textit{design \& layout}, \textit{aesthetics}, \textit{typography}, \textit{graphics \& images}, \textit{innovation \& originality}) on a $1$--$10$ scale, summing to a maximum of $50$. The \textbf{OpenCOLE}~\cite{inoue2024opencole} rubric likewise scores five $1$--$10$ fields (\textit{design layout}, \textit{content relevance \& effectiveness}, \textit{typography \& color scheme}, \textit{graphics \& images}, \textit{innovation \& originality}), summing to $50$. We use it for both the open-weight comparison in \cref{tab:supp_judge_ablation} and the GPT-5 evaluation in Table~2 of the main paper. The \textbf{detailed} rubric decomposes design quality into $23$ fields grouped into seven categories (concept, layout, typography, color, imagery, craftsmanship, originality \& impact) with per-field maxima that sum to $100$, which gives a finer-grained and more critical signal.

\paragraph{Judge models.}
We run the rubrics with three open-weight judges, namely Qwen3-VL-30B-A3B-Instruct~\cite{bai2025qwen3_vl}, Qwen3-VL-8B-Thinking~\cite{bai2025qwen3_vl} and gemma-3-4b-it~\cite{team2025gemma}, as well as a stronger independent reference, the closed-source GPT-5. All judges use the same per-design protocol and deterministic decoding.

\paragraph{Results.}
\cref{tab:supp_judge_ablation} reports the open-weight judges on the full $1{,}823$-design Crello validation reference and the six SynthCrello prompt subsets. The absolute scale varies by judge, where gemma-3-4b is consistently lower and flatter, and the detailed rubric compresses the Qwen judges near its ceiling, but the relative ordering of the subsets is remarkably stable. The structured topic prompts (\textit{Base}, \textit{Formatted}, \textit{Detailed}, \textit{Long-Text}) are preferred over the short description and the Crello reference under \emph{every} open-weight rubric and judge.

\cref{tab:supp_gpt_judge} reports the closed-source GPT-5 judge under the detailed rubric on a matched $100$-design subsample, broken down by rubric category. GPT-5 reproduces the open-weight ranking. The synthetic Long-Description subset slightly exceeds the real Crello reference ($78.18$ vs.\ $75.42$ / $100$), and the GPT Image~2 SynthWiki subsets score highest overall.

\begin{table*}[t]
\centering
\caption{\textbf{MLLM-as-a-judge robustness across rubrics and judge models.} Every judge configuration scores the same designs across the Crello validation reference (\textit{Val}) and the six SynthCrello prompt subsets (\textit{Short}/\textit{Long} description, and the \textit{Base}, \textit{Fmt} formatted, \textit{Det}ailed, and \textit{LongT}ext prompt variants), $1{,}823$ designs per subset. Scores are the rubric-sum averaged over the subset; the \textit{Max} column gives the rubric maximum (the \textit{simple} and \textit{OpenCOLE} rubrics sum five $1$--$10$ fields to $50$, the \textit{detailed} rubric sums $23$ fields to $100$). The best subset per row is in \textbf{bold}. The dataset ranking is stable across all rubrics and judge models, even though the absolute scale differs by judge.
}
\label{tab:supp_judge_ablation}
\setlength{\tabcolsep}{5pt}
\small
\begin{tabular}{llcccccccc}
\toprule
Rubric & Judge model & Max & Val & Short & Long & Base & Fmt & Det & LongT \\
\midrule
Simple   & Qwen3-VL-8B-Think  & 50  & 38.55 & 34.94 & 39.74 & \textbf{41.35} & 40.43 & 40.53 & 40.56 \\
Simple   & gemma-3-4b         & 50  & 33.11 & 32.96 & 33.98 & \textbf{35.47} & 35.00 & 35.34 & 35.35 \\
\midrule
OpenCOLE & Qwen3-VL-30B      & 50  & 38.44 & 38.20 & 39.67 & \textbf{41.60} & 41.13 & 41.14 & 41.23 \\
OpenCOLE & Qwen3-VL-8B-Think  & 50  & 38.81 & 36.77 & 41.27 & \textbf{42.49} & 41.97 & 41.89 & 41.84 \\
\midrule
Detailed & Qwen3-VL-30B       & 100 & 91.69 & 92.71 & 95.93 & 97.75 & 97.57 & 97.73 & \textbf{97.90} \\
Detailed & gemma-3-4b         & 100 & 71.98 & 71.92 & 72.63 & \textbf{73.90} & 73.63 & 73.75 & 73.72 \\
\bottomrule
\end{tabular}
\end{table*}

\begin{table*}[t]
\centering
\caption{\textbf{Closed-source GPT-5 judge under the detailed rubric.} As a stronger, independent cross-check of the open-weight judges, we run the detailed $100$-point rubric with GPT-5 ($T=0$, strict JSON) on a matched $n{=}100$ subsample of two SynthCrello sources and the two GPT Image~2 SynthWiki subsets. We report the per-group sums (group maxima in parentheses) and the total. The synthetic Long-Description subset slightly exceeds the real Crello reference, and the GPT Image~2 (SynthWiki) subsets score highest overall, mirroring the open-weight judges.
}
\label{tab:supp_gpt_judge}
\setlength{\tabcolsep}{5pt}
\small
\begin{tabular}{lccccccc c}
\toprule
 & Concept & Layout & Typog. & Color & Imagery & Craft & Impact & Total \\
Subset & (15) & (20) & (20) & (12) & (13) & (10) & (10) & (100) \\
\midrule
\multicolumn{9}{l}{\textit{SynthCrello}} \\
Long Description    & 12.05 & 15.02 & 15.22 & 10.91 & 11.12 & 8.10 & 5.76 & 78.18 \\
Crello (reference)  & 11.87 & 14.50 & 13.86 & 10.43 & 11.05 & 8.08 & 5.63 & 75.42 \\
\midrule
\multicolumn{9}{l}{\textit{SynthWiki} (GPT Image~2)} \\
Simple prompt       & 14.90 & 18.97 & 18.89 & 11.82 & 12.50 & 9.51 & 7.95 & \textbf{94.54} \\
Type prompt         & 14.76 & 18.45 & 18.41 & 11.73 & 12.50 & 9.27 & 8.66 & 93.78 \\
\bottomrule
\end{tabular}
\end{table*}

\begin{figure*}[p]
    \centering
    \promptbox{Simple Rubric (5 fields, $1$--$10$, max $50$)}{You are a professional graphic design judge. Your job is to judge the quality of graphic designs given the rubric below.\\[2pt]
    Score each rubric dimension objectively on a 1-10 scale. Scoring anchors: 10: exceptional, professional, no meaningful issues; 7: acceptable/average with noticeable limitations; 4: clear quality problems; 1-2: very poor. Return only rubric scores for the exact fields below. Do not include explanations, comments, or additional fields.\\[2pt]
    Rubric fields:\\
    - design\_layout: Is the layout consistent? Does it consider the hierarchy of the element? Is spacing used well and do elements align?\\
    - aesthetics: Is the design aesthetically pleasing? Does it feel AI-generated (i.e.\ overly flat and generic)?\\
    - typography: Is the text legible? Does the typography match the design and its intention?\\
    - graphics\_images: Is the visual message clear? Do the images add to the message? Are the images appropriate?\\
    - innovation\_originality: Is the design overly simple or perhaps too cluttered/complex? Does it seem too generic/boring?
    }
    \promptbox{OpenCOLE Rubric (5 fields, $1$--$10$, max $50$)}{You are evaluating one graphic design image.\\[2pt]
    Score each rubric dimension objectively on a 1-10 scale. Scoring anchors: 10: exceptional, professional, no meaningful issues; 7: acceptable/average with noticeable limitations; 4: clear quality problems; 1-2: very poor. Return only rubric scores for the exact fields below. Do not include explanations, comments, or additional fields.\\[2pt]
    Rubric fields:\\
    - design\_layout: layout quality, hierarchy, spacing, alignment, and eye flow\\
    - content\_relevance\_effectiveness: message clarity, audience fit, and communication effectiveness\\
    - typography\_color\_scheme: type readability, font use, and color harmony/contrast\\
    - graphics\_images: quality/relevance/integration of imagery and graphic elements\\
    - innovation\_originality: creativity, uniqueness, and distinct visual concept
    }
    \promptbox{Detailed Rubric (23 fields, max $100$)}{You are a critical senior graphic design reviewer scoring a single design image. Use the detailed professional rubric below. Assign integer points to every field, where each field has its own maximum. The rubric maximum is 100 points in total across all fields.\\[2pt]
    Scoring discipline: Use the full scale of each field when justified. Give near-maximum only for professional, publication-quality execution. Deduct points for concrete issues (hierarchy confusion, weak contrast, typographic errors, poor integration, generic concept, technical artifacts). Keep scoring objective and evidence-based. If a visual approach is intentionally minimal, score it on execution quality, not style preference. Return only a single JSON object with exactly the fields listed below; integer values within each field range.\\[2pt]
    \textbf{Concept \& Strategy (15)}: concept\_brief\_alignment (0-5), concept\_audience\_fit (0-5), concept\_message\_clarity (0-5).\\
    \textbf{Layout \& Composition (20)}: layout\_hierarchy\_emphasis (0-6), layout\_alignment\_grid (0-5), layout\_spacing\_whitespace (0-5), layout\_balance\_proportion (0-4).\\
    \textbf{Typography (20)}: typography\_legibility (0-6), typography\_hierarchy\_scale (0-5), typography\_pairing\_style\_fit (0-5), typography\_microtypography (0-4).\\
    \textbf{Color \& Tone (12)}: color\_palette\_harmony (0-4), color\_contrast\_accessibility (0-4), color\_semantic\_fit (0-4).\\
    \textbf{Imagery \& Graphics (13)}: imagery\_asset\_quality (0-4), imagery\_asset\_relevance (0-4), imagery\_integration\_compositing (0-3), imagery\_style\_consistency (0-2).\\
    \textbf{Craftsmanship \& Production (10)}: craft\_consistency\_polish (0-4), craft\_technical\_execution (0-3), craft\_output\_readiness (0-3).\\
    \textbf{Originality \& Impact (10)}: impact\_originality (0-5), impact\_memorability (0-5).
    }
    \caption{
        \textbf{The three judge rubrics used in the MLLM-as-a-judge evaluation
        (\cref{tab:supp_judge_ablation,tab:supp_gpt_judge}).} Each rubric is
        passed to the judge together with a single rendered design, which
        responds with a strict-JSON object containing exactly the listed score
        fields. The simple and OpenCOLE rubrics sum five $1$--$10$ fields to a
        maximum of $50$, whereas the detailed rubric sums $23$ category fields to
        a maximum of $100$.
        }
    \label{fig:supp_judge_prompts}
\end{figure*}

\section{User Studies}
\label{sec:supp_user_study}
To validate our results against real human design preferences, we conduct two complementary studies. A comparative study asks whether the reconstructed designs, rendered as raster images, are visually competitive with real designs. The decomposition study instead looks at whether the individual recovered elements are valid and reusable. Both were deployed as browser-based tasks and recruited through Prolific~\cite{palan2018prolific}. Participants were compensated at a rate of \pounds 10 per hour, or around $\$13.5$.

\subsection{Data Selection}
We randomly select 20 designs from each of the three datasets: the original Crello, the Long description subset of reconstructed SynthCrello and the flat design subset of the reconstructed SynthWiki. While we select the designs randomly, we sample from the filtered subset as described in \cref{sec:supp_dataset}. We use the same 60 designs for both studies.

\subsection{Comparative Study}
\label{sec:supp_user_comparison}

\paragraph{Protocol.}
Each participant completes 60 pairwise trials, comprising 20 trials for each condition pair. The prompt asks, ``Which one looks more like a professionally made graphic design?'', and instructs participants to judge the design as a whole, including layout, typography and how finished it looks. Participants can select either design or ``no preference'' and can enlarge both images before answering.

\begin{figure*}[t]
    \centering
    \begin{subfigure}[t]{0.31\textwidth}
        \centering
        \includegraphics[width=\linewidth]{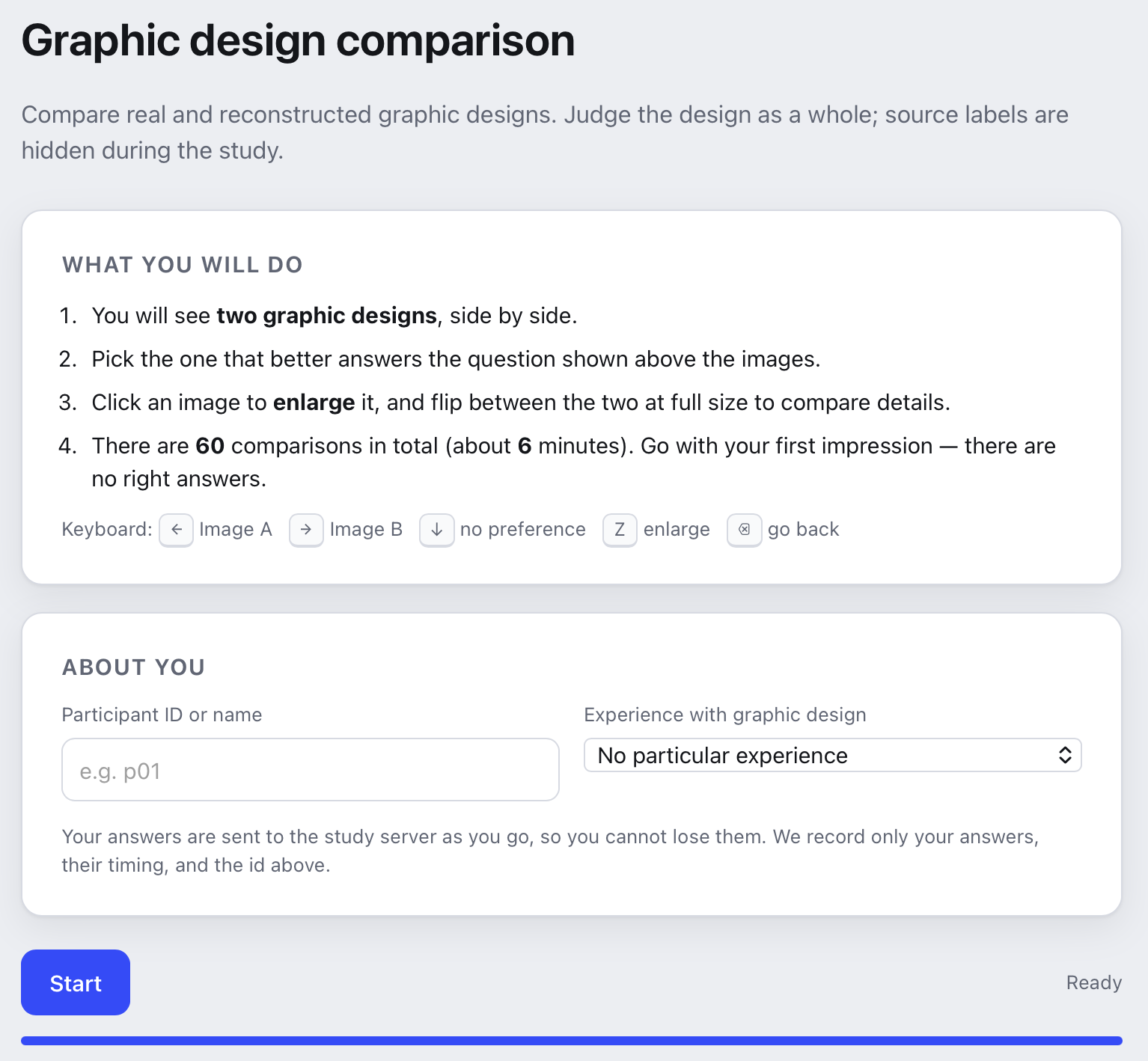}
        \caption{Instructions and experience question.}
    \end{subfigure}\hfill
    \begin{subfigure}[t]{0.67\textwidth}
        \centering
        \includegraphics[width=\linewidth]{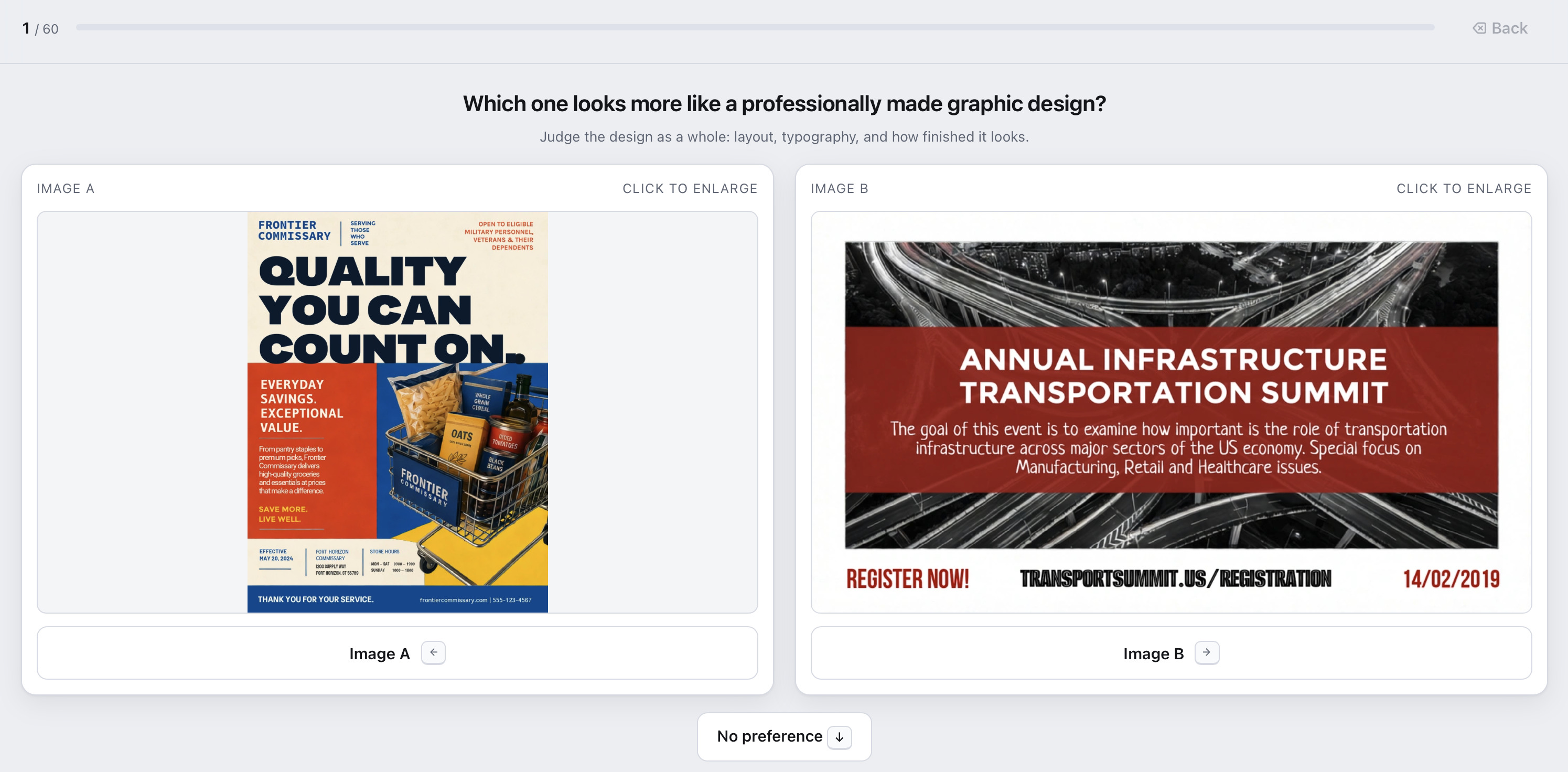}
        \caption{Pairwise preference trial.}
    \end{subfigure}
    \caption{\textbf{Comparative user-study interface.} Participants first report their design experience and then complete 60 randomized pairwise trials. Source labels are hidden, both images can be enlarged and participants can select ``no preference.''}
    \label{fig:supp_user_comparison_interface}
\end{figure*}

We use five counterbalanced pairing schedules. Within each condition pair, left/right placement is exactly balanced at 10/10, and a participant-specific seed randomizes the trial order. Every participant sees all 60 designs, but the opponent assigned to an image varies across schedules. Original Crello documents are rendered from their structured records rather than using the native 512-pixel preview. All study images are stored losslessly with a 1024-pixel long edge and displayed in identical, unlabeled panels. The instructions and pairwise comparison interface are shown in \cref{fig:supp_user_comparison_interface}.

\paragraph{Participants and quality checks.}
Twenty-five participants completed the study, producing 1,500 judgments. Seven report no design experience, 13 report some hobby or occasional experience and five report professional experience or design education. Their median age is 30 (range 19--67). In addition, 15 identify as male and 10 as female, and they reside across 13 countries. The median completion time is 11.0 minutes. Every participant has a coherent, complete 60-trial pass with no two response sequences being identical, and no participant has a median response time below 1.5 seconds.

\paragraph{Statistical analysis.}
We report a single inferential quantity throughout both studies, namely a nonparametric bootstrap confidence interval~\cite{efron1993bootstrap} computed over the unit that was actually randomized. We prefer interval estimates to hypothesis tests here because our claim concerns similarity, and a non-significant test would only indicate a failure to detect a difference rather than evidence that none exists. An interval that is narrow and centered near the point of indifference is the appropriate evidence for such a claim. The primary preference share excludes ``no preference'' responses. Since each participant completes repeated trials, the participant is the statistical unit, and we resample complete participants along with all their trials, drawing 50,000 bootstrap samples. As shown in \cref{tab:supp_user_comparison_statistics}, all three comparisons are close to an even split, and every interval contains 50\%. The tightest of them, Crello versus SynthCrello at 51.6\% with a 95\% interval of $[47.2, 56.7]$, is consistent with at most a seven-point advantage for Crello and at most a three-point advantage for SynthCrello. Left and right choices are also balanced in aggregate (699 versus 704), as intended by the exactly balanced 10/10 placement within each condition pair.

\begin{table*}[t]
\centering

\caption{\textbf{Complete comparative user-study results.} Counts aggregate the 20 judgments per comparison from each of the 25 participants. Preference shares refer to the first-named condition after excluding ties. Confidence intervals are 50,000-sample nonparametric bootstrap intervals obtained by resampling complete participants, which preserves the repeated-measures structure. All three intervals contain $50\%$.}
\label{tab:supp_user_comparison_statistics}
\setlength{\tabcolsep}{7pt}
\begin{tabular}{@{}l r r r c c@{}}
\toprule
\textbf{Comparison} & \textbf{First wins} & \textbf{Second wins} & \textbf{Ties} &
\textbf{First share} & \textbf{Clustered 95\% CI} \\
\midrule
Crello vs. SynthCrello & 241 & 226 & 33 & 51.6\% & [47.2, 56.7] \\
Crello vs. SynthWiki & 231 & 237 & 32 & 49.4\% & [40.3, 58.6] \\
SynthCrello vs. SynthWiki & 226 & 242 & 32 & 48.3\% & [40.1, 56.5] \\
\bottomrule
\end{tabular}

\end{table*}

The experience-stratified results are reported in \cref{tab:supp_user_comparison_experience}. Although the point estimates vary, the subgroup intervals are wide and overlap with one another across all comparisons, so the study does not establish that design experience moderates preference.

\begin{table*}[t]
\centering

\caption{\textbf{Comparative results by self-reported design experience.}
Entries give the first-named condition's preference share and a
participant-clustered 95\% bootstrap confidence interval, with ties excluded.
The subgroup analysis is exploratory because the groups are small.}
\label{tab:supp_user_comparison_experience}
\setlength{\tabcolsep}{7pt}
\begin{tabular}{@{}l c c c@{}}
\toprule
\textbf{Experience} & \textbf{Crello vs. SynthCrello} &
\textbf{Crello vs. SynthWiki} & \textbf{SynthCrello vs. SynthWiki} \\
\midrule
None ($n{=}7$) & 55.1\% [45.5, 66.9] & 53.3\% [34.6, 72.3] & 54.0\% [41.9, 66.7] \\
Some ($n{=}13$) & 47.3\% [43.4, 51.5] & 47.5\% [37.0, 58.2] & 45.1\% [33.6, 56.0] \\
Professional/studied ($n{=}5$) & 57.8\% [48.8, 70.7] & 48.4\% [25.8, 74.0] & 47.9\% [26.9, 72.0] \\
\bottomrule
\end{tabular}

\end{table*}

\subsection{Decomposition Study}
\label{sec:supp_user_decomposition}

\begin{figure*}[p]
    \centering
    \begin{subfigure}[t]{0.32\textwidth}
        \centering
        \includegraphics[width=\linewidth]{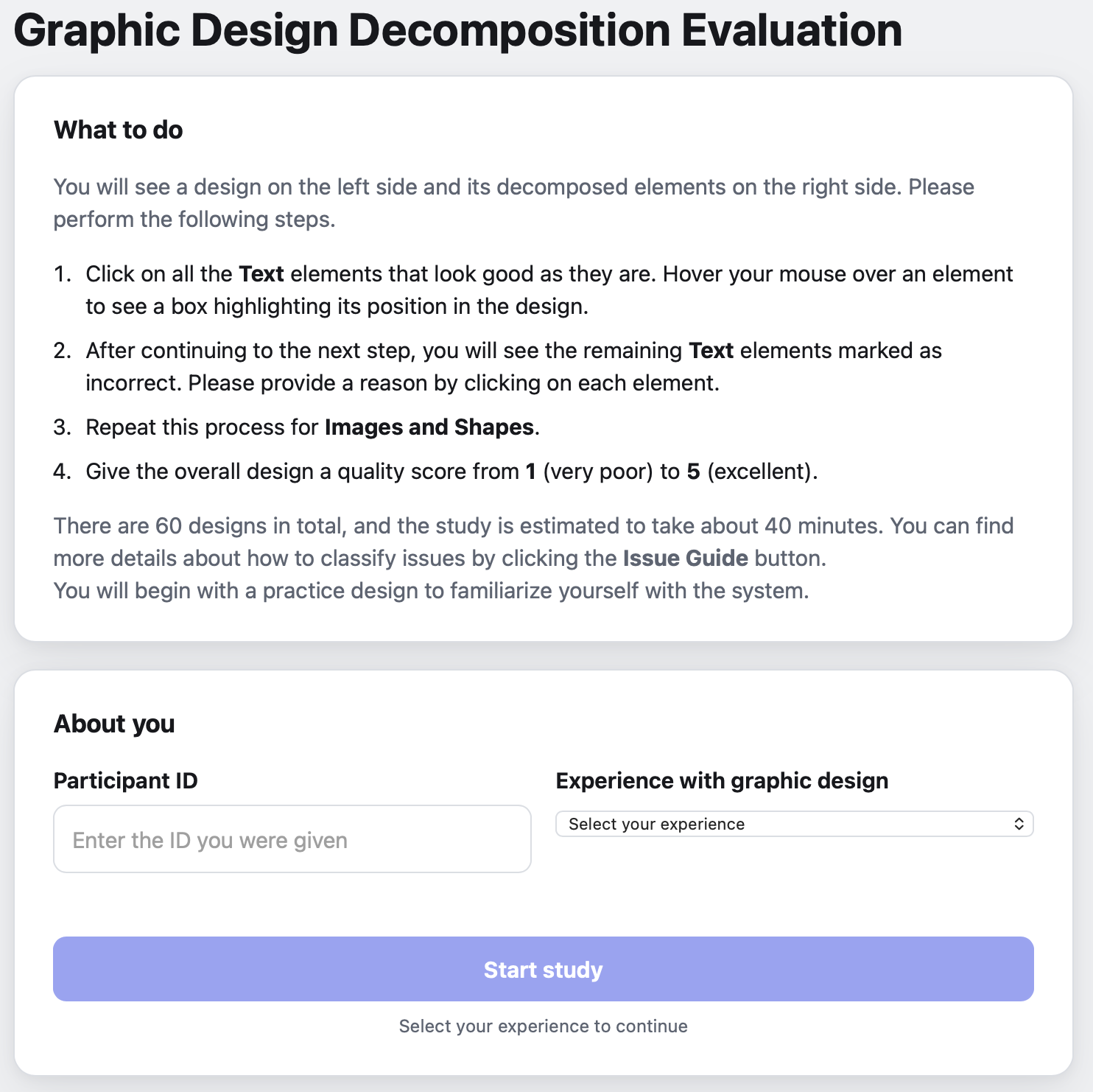}
        \caption{Study instructions.}
    \end{subfigure}\hfill
    \begin{subfigure}[t]{0.66\textwidth}
        \centering
        \includegraphics[width=\linewidth]{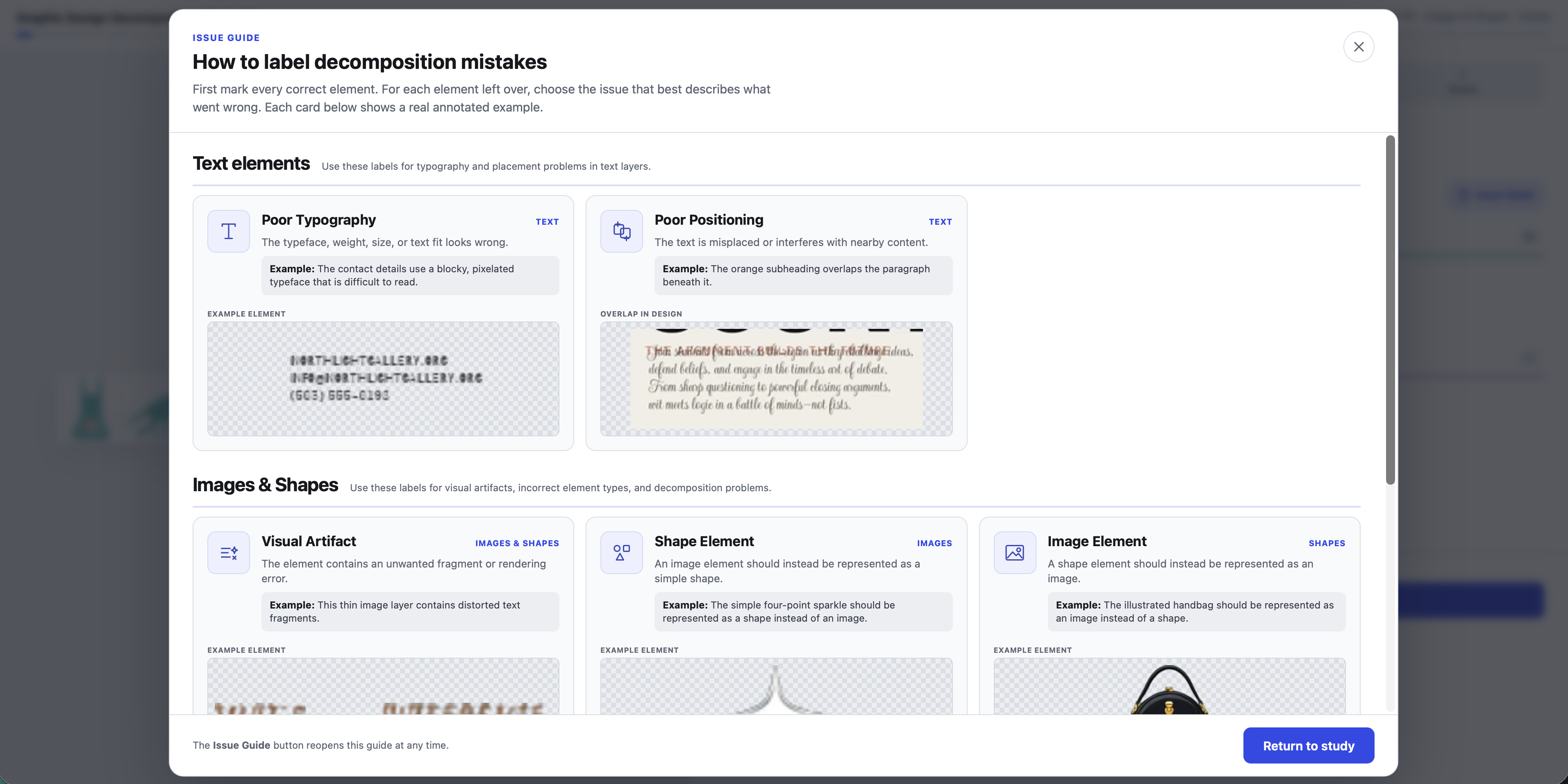}
        \caption{Issue Guide (Part 1)}
    \end{subfigure}

    \vspace{4pt}
    \begin{subfigure}[t]{0.78\textwidth}
        \centering
        \includegraphics[width=\linewidth]{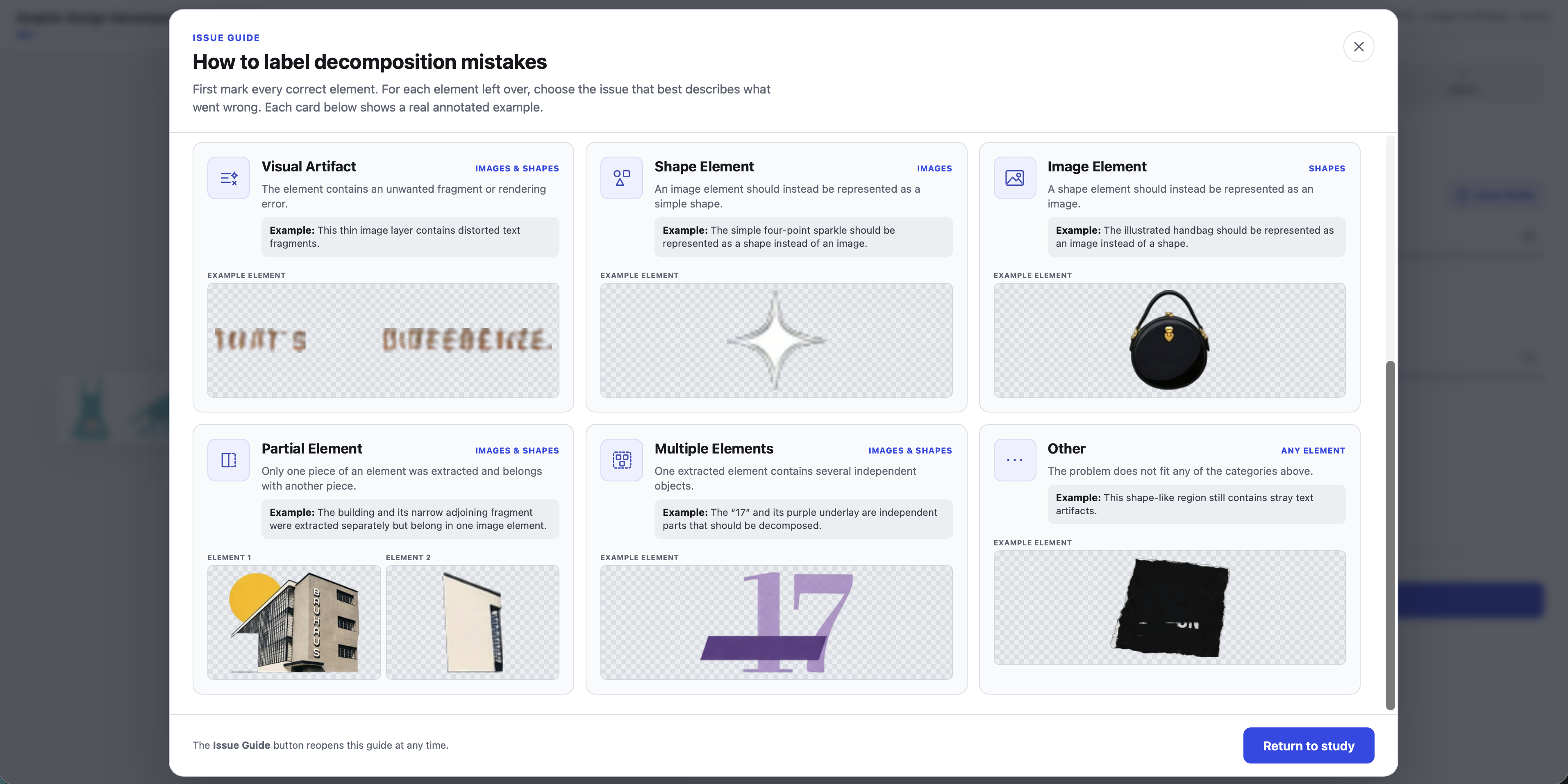}
        \caption{Issue Guide (Part 2)}
    \end{subfigure}
    \caption{\textbf{Instructions and issue guide for the decomposition study.} Before beginning, participants receive an overview of the five annotation stages and concrete examples for every issue label. The guide remains accessible throughout the study.}
    \label{fig:supp_user_decomposition_instructions}
\end{figure*}

\begin{figure*}[p]
    \centering
    \begin{subfigure}[t]{0.485\textwidth}
        \centering
        \includegraphics[width=\linewidth]{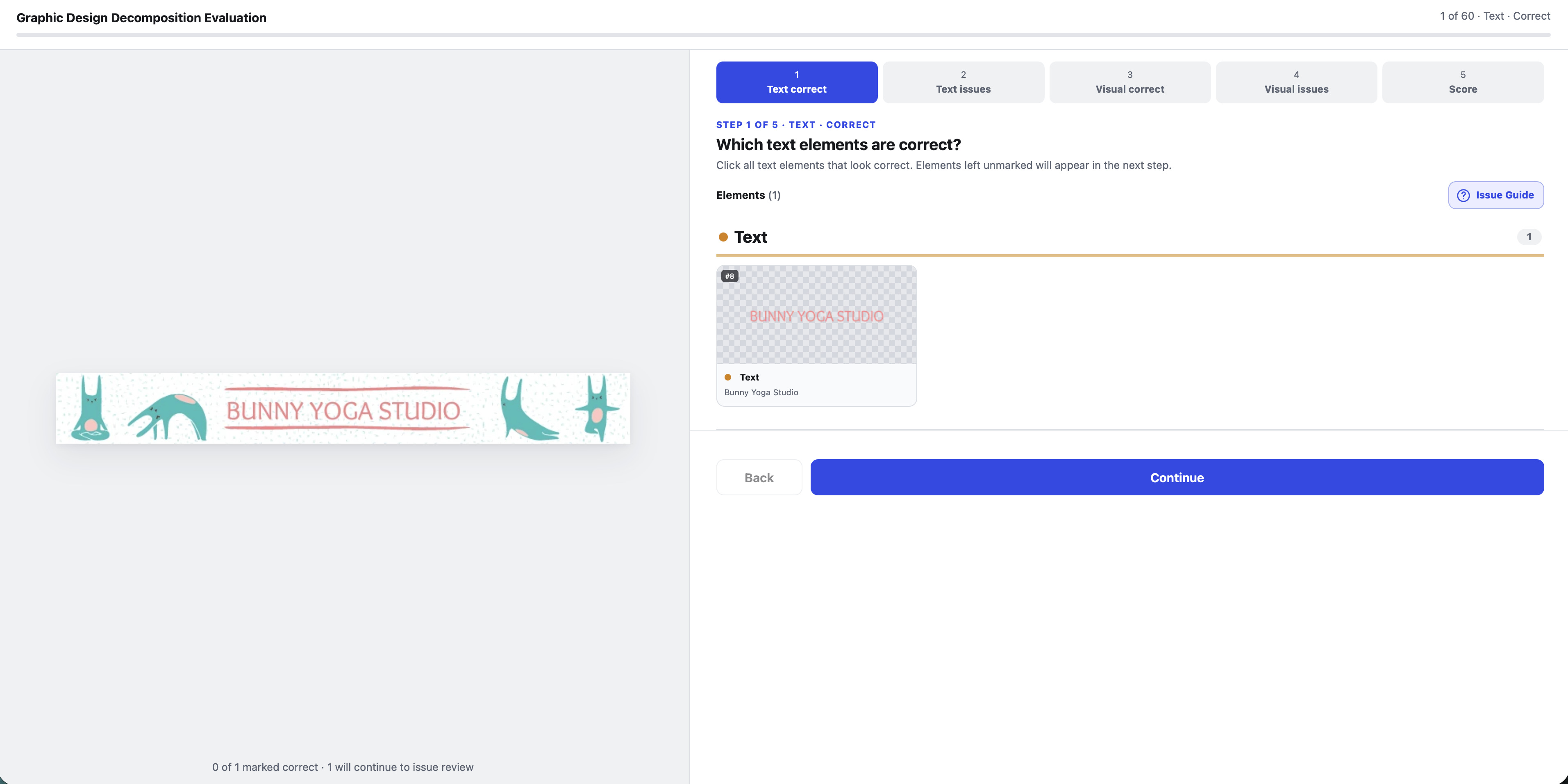}
        \caption{Marking acceptable text elements.}
    \end{subfigure}\hfill
    \begin{subfigure}[t]{0.485\textwidth}
        \centering
        \includegraphics[width=\linewidth]{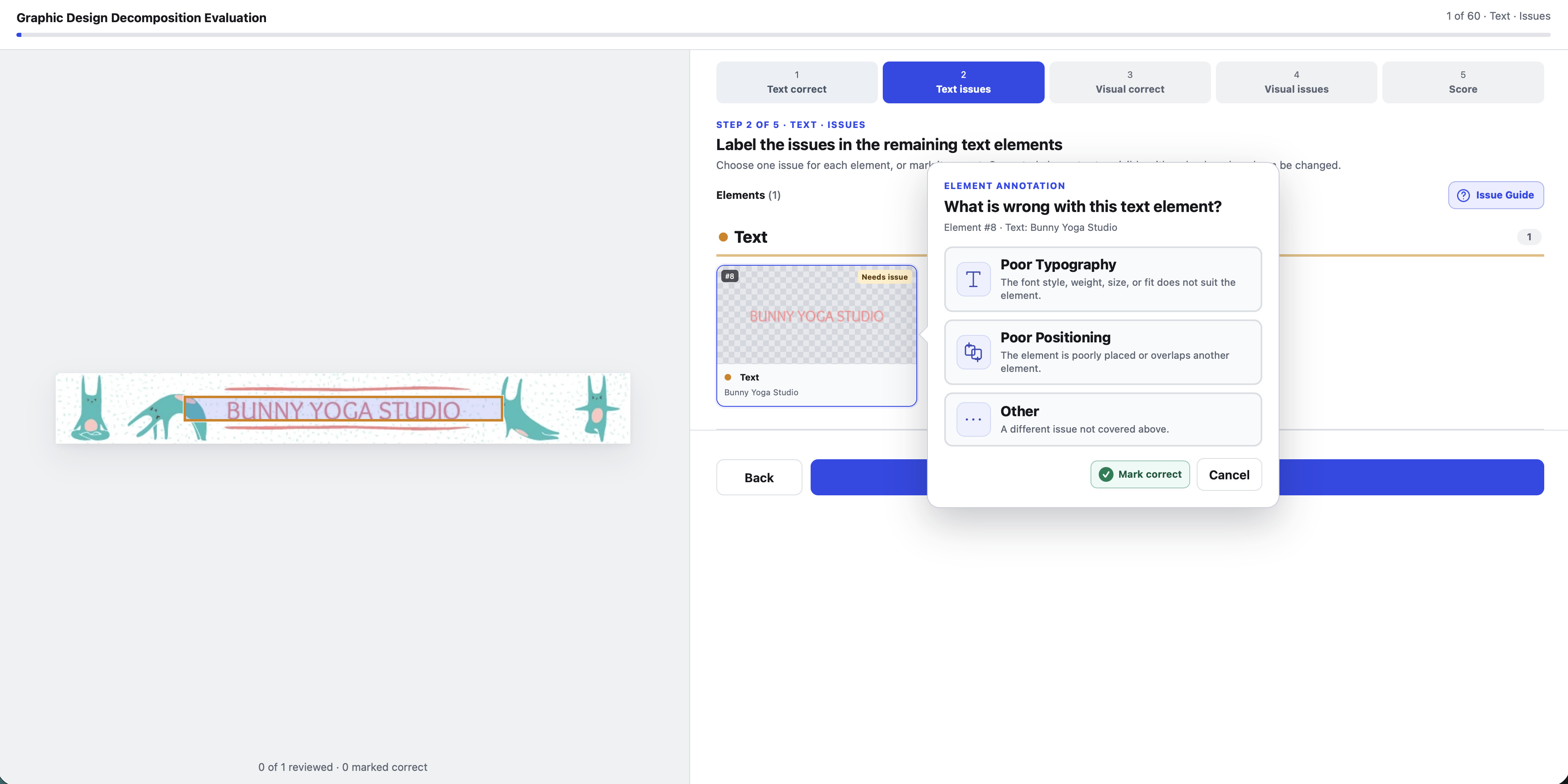}
        \caption{Labeling issues in the remaining text elements.}
    \end{subfigure}

    \vspace{4pt}
    \begin{subfigure}[t]{0.485\textwidth}
        \centering
        \includegraphics[width=\linewidth]{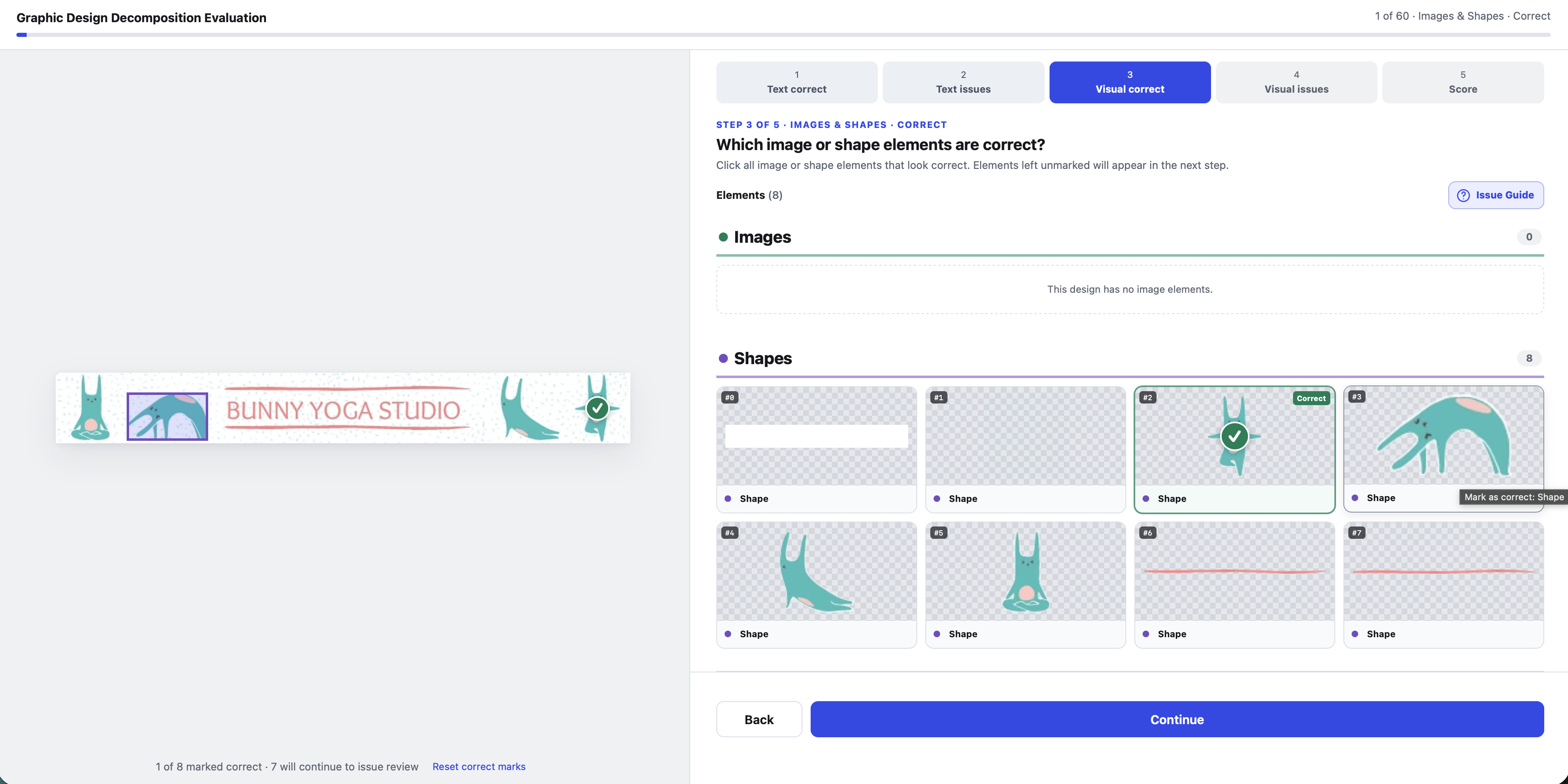}
        \caption{Marking acceptable image and shape elements.}
    \end{subfigure}\hfill
    \begin{subfigure}[t]{0.485\textwidth}
        \centering
        \includegraphics[width=\linewidth]{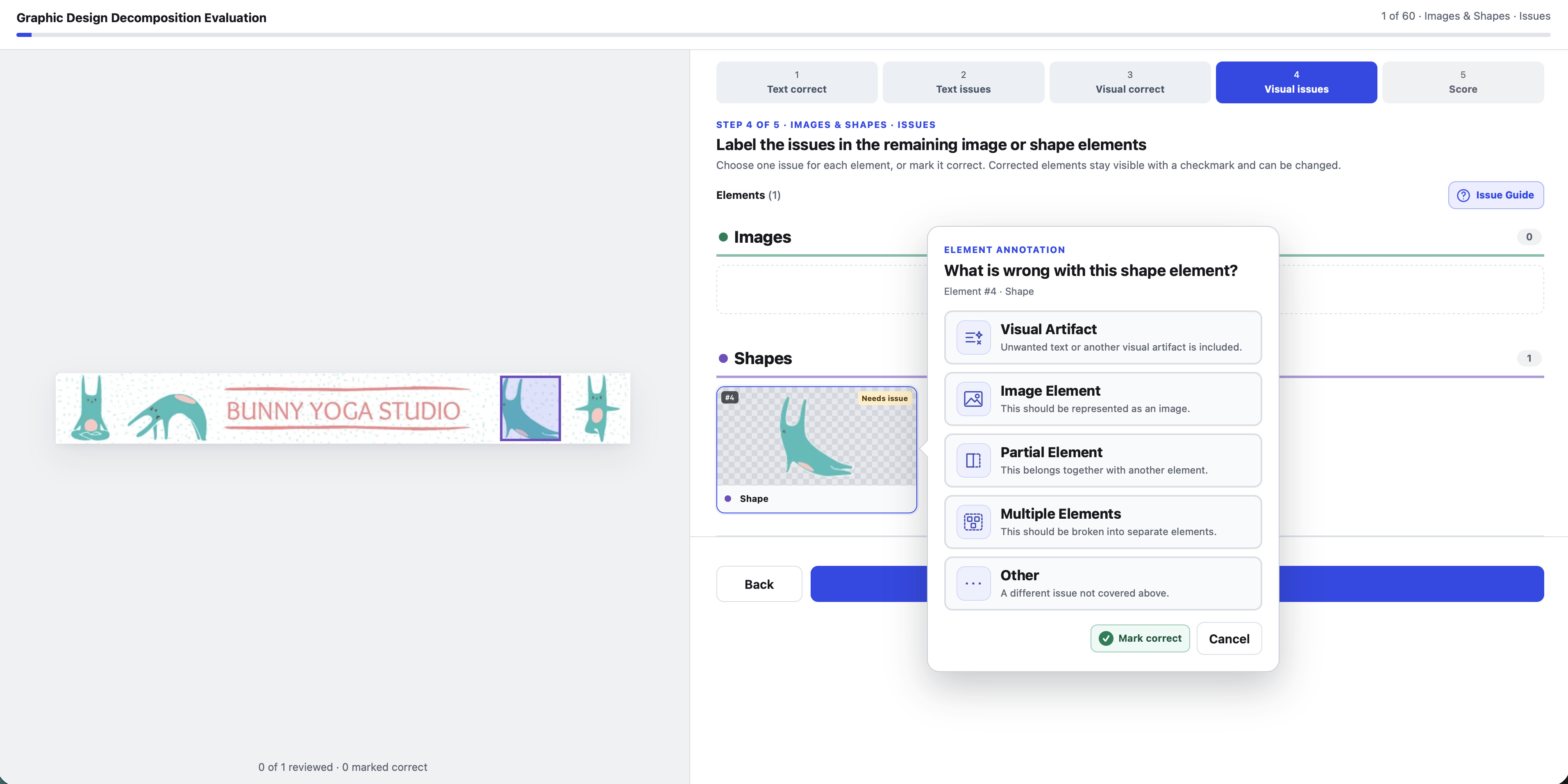}
        \caption{Labeling issues in the remaining visual elements.}
    \end{subfigure}

    \vspace{4pt}
    \begin{subfigure}[t]{0.72\textwidth}
        \centering
        \includegraphics[width=\linewidth]{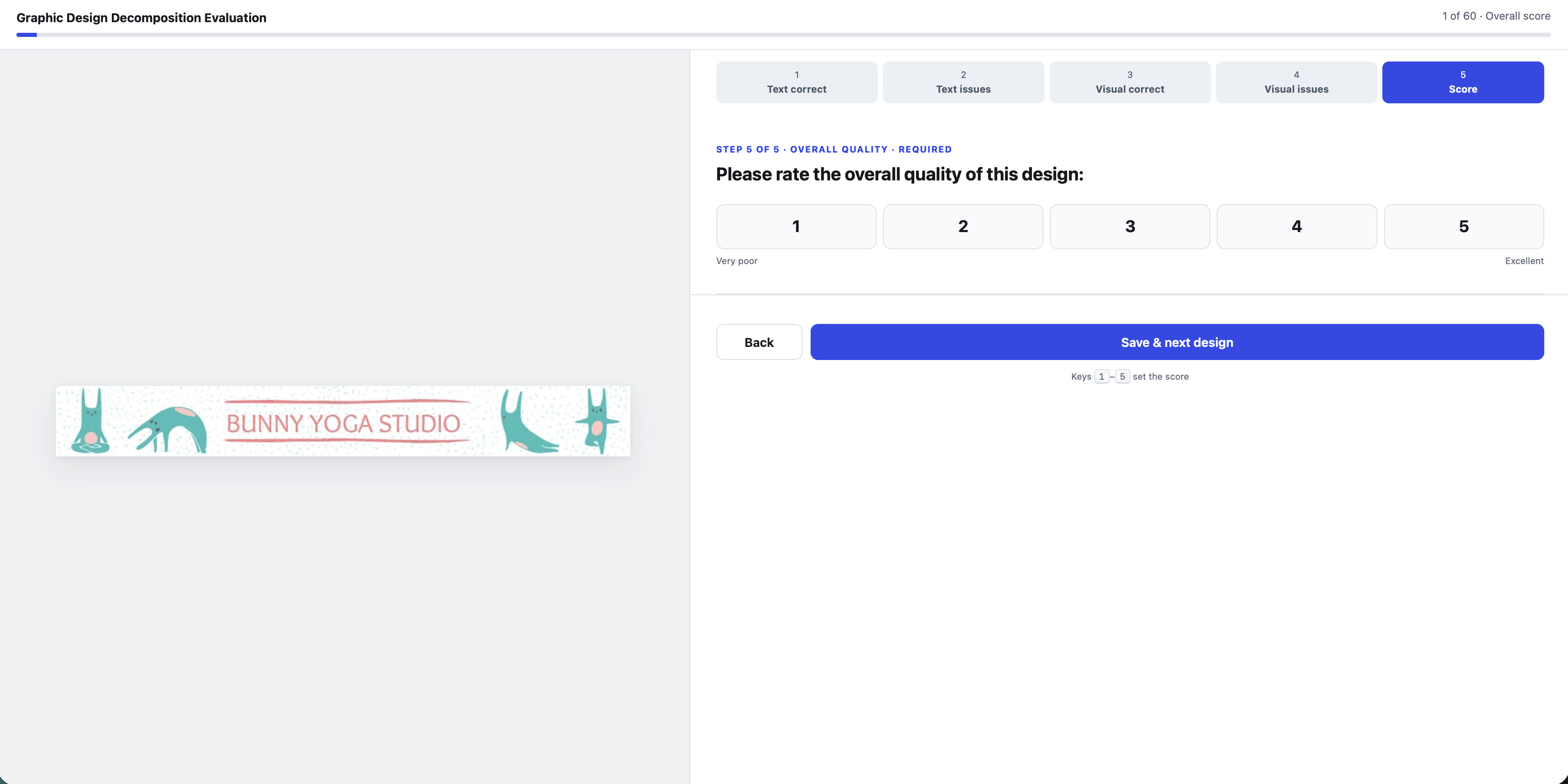}
        \caption{Assigning the overall decomposition score.}
    \end{subfigure}
    \caption{\textbf{Five-stage decomposition-study interface.} The complete design remains visible on the left. Participants first identify acceptable text elements and label the remainder, repeat these steps for image and shape elements and finally assign an overall score from 1 to 5. Hovering over an element highlights its position in the design.}
    \label{fig:supp_user_decomposition_interface}
\end{figure*}

\paragraph{Protocol.}
After a practice example, participants inspect the rendered design alongside its recovered elements and can access an issue guide with examples. For every design, they first mark acceptable text elements and then assign one issue to each remaining text element. They repeat the procedure for image and shape elements. The study was designed so that each element has to be actively marked by the reviewer as correct or incorrect. The available issue labels and their definitions are summarized in \cref{tab:supp_user_decomposition_labels}. Hovering over an element highlights its position in the complete design. Finally, the participants are asked to rate the complete decomposition from 1 (very poor) to 5 (excellent). The trial order is deterministically shuffled based on the participant identifier. \Cref{fig:supp_user_decomposition_instructions} shows the instructions and issue guide provided before the study, while \cref{fig:supp_user_decomposition_interface} shows the five-stage annotation workflow.

\begin{table*}[t]
\centering
\caption{\textbf{Issue labels shown in the decomposition study.} Participants first mark acceptable elements and assign exactly one applicable label to every rejected element.}
\label{tab:supp_user_decomposition_labels}
\setlength{\tabcolsep}{8pt}
\renewcommand{\arraystretch}{1.12}
\begin{tabular}{@{}p{0.16\textwidth} p{0.16\textwidth} p{0.60\textwidth}@{}}
\toprule
\textbf{Label} & \textbf{Element type} & \textbf{Definition shown to participants} \\
\midrule
Poor Typography & Text & The font style, weight, size, or fit does not suit the element. \\
Poor Positioning & Text & The element is poorly placed or overlaps another element. \\
Visual Artifact & Image or shape & Unwanted text or another visual artifact is included. \\
Partial Element & Image or shape & The extracted component belongs together with another element and should be merged. \\
Multiple Elements & Image or shape & The extracted component contains independent objects and should be further decomposed. \\
Shape & Image & The element should be represented as a shape. \\
Image Element & Shape & The element should be represented as an image. \\
Other & Text, Image or Shape & The issue is not covered by the labels above. \\
\bottomrule
\end{tabular}
\end{table*}

We use Prolific's filtering tool to target only participants with graphic design experience. Eight participants completed all 60 trials with a median active completion time of 51.4 minutes. Each participant reviewed the same 939 unique elements, resulting in 480 design scores and 7,512 element judgments. 

\paragraph{Results.}
We use the design as the statistical unit, averaging the eight ratings of each design before comparing sources, and apply the same bootstrap procedure as above. \Cref{tab:supp_user_decomposition_statistics} reports 50,000-sample intervals obtained by resampling complete designs, which keep all element judgments and rater scores for a design together. Crello and SynthCrello are nearly indistinguishable in both outcomes. Their mean design scores are $4.39$ and $4.38$ with almost coincident intervals of $[4.23, 4.54]$ and $[4.24, 4.51]$, and their element acceptance intervals, $[94.3, 97.7]$ and $[93.0, 97.0]$, overlap across nearly their whole range. SynthWiki contains substantially more elements per design and scores lower on both outcomes. Its design-score interval, $[3.62, 4.14]$, lies entirely below those of Crello and SynthCrello, and its element-acceptance interval, $[85.0, 92.6]$, likewise falls below both, although it approaches the SynthCrello interval closely at the boundary. Separated intervals of this kind indicate a difference unlikely to be explained by sampling variation across the 20 designs per source.

\begin{table*}[t]
\centering

\caption{\textbf{Complete decomposition user-study results.} Every source contains 20 designs and was reviewed by all eight raters. Intervals are 50,000-sample, design-level bootstrap intervals over the 20 fixed designs per source.}
\label{tab:supp_user_decomposition_statistics}
\setlength{\tabcolsep}{6pt}
\begin{tabular}{@{}l r c c c c c c@{}}
\toprule
& & \multicolumn{2}{c}{\textbf{Design score}} & \multicolumn{4}{c}{\textbf{Element acceptance (\%)}} \\
\cmidrule(lr){3-4}\cmidrule(lr){5-8}
\textbf{Source} & \textbf{Unique elements} & \textbf{Mean} & \textbf{95\% CI} &
\textbf{Overall} & \textbf{Text} & \textbf{Image} & \textbf{Shape} \\
\midrule
Crello & 222 & 4.39 & [4.23, 4.54] & 96.1 [94.3, 97.7] & 93.0 & 92.0 & 98.7 \\
SynthCrello & 188 & 4.38 & [4.24, 4.51] & 95.3 [93.0, 97.0] & 93.2 & 95.8 & 97.9 \\
SynthWiki & 529 & 3.89 & [3.62, 4.14] & 89.1 [85.0, 92.6] & 89.8 & 84.6 & 89.5 \\
\bottomrule
\end{tabular}

\end{table*}

\begin{figure*}[t]
\centering
\begin{tikzpicture}
\begin{axis}[
    width=0.98\textwidth,
    height=5.1cm,
    ybar,
    bar width=5pt,
    ymin=0,
    ymax=12,
    ylabel={Share of element judgments (\%)},
    symbolic x coords={Rejected,Typography,Position,Artifact,Type,Structure,Other},
    xtick=data,
    xticklabel style={font=\small},
    yticklabel style={font=\small},
    label style={font=\small},
    legend style={at={(0.5,1.02)},anchor=south,legend columns=3,font=\small,draw=none},
    enlarge x limits=0.08,
    grid=major,
    major grid style={draw=gray!20},
]
\addplot+[fill=blue!25, draw=blue!70!black] coordinates {
    (Rejected,3.94) (Typography,0.96) (Position,1.75) (Artifact,0.28)
    (Type,0.11) (Structure,0.23) (Other,0.62)};
\addplot+[fill=orange!40, draw=orange!80!black] coordinates {
    (Rejected,4.72) (Typography,1.93) (Position,1.06) (Artifact,0.07)
    (Type,0.40) (Structure,0.33) (Other,0.93)};
\addplot+[fill=green!35, draw=green!55!black] coordinates {
    (Rejected,10.92) (Typography,4.23) (Position,2.06) (Artifact,1.84)
    (Type,0.66) (Structure,0.95) (Other,1.18)};
\legend{Crello,SynthCrello,SynthWiki}
\end{axis}
\end{tikzpicture}
\caption{\textbf{Issue rates in the decomposition study.} Rates use all element judgments as the denominator (1,776 for Crello, 1,504 for SynthCrello and 4,232 for SynthWiki). ``Rejected'' is the sum of the six mutually exclusive issue groups. ``Type'' combines an image labeled as a shape and a shape labeled as an image, while ``structure'' combines elements that should be merged or further decomposed.}
\label{fig:supp_user_decomposition_issues}
\end{figure*}
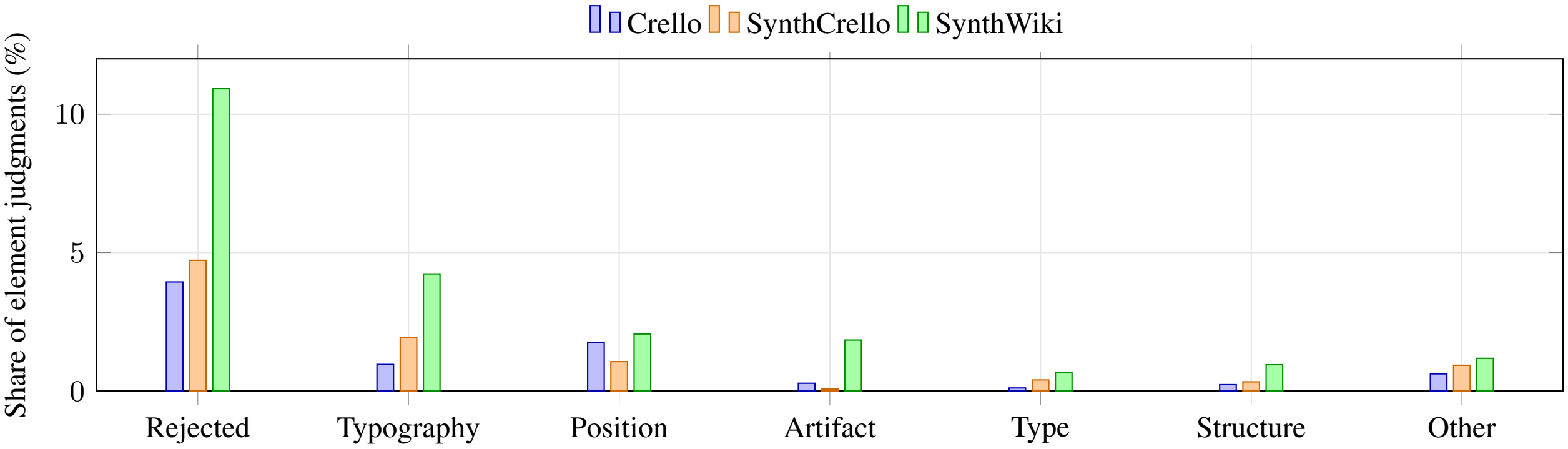

\Cref{fig:supp_user_decomposition_issues} provides the issue breakdown, normalized by the number of element judgments for each source. Typography is the most frequent problem for both synthetic sources and is especially prominent for SynthWiki. This is consistent with its denser layouts. The 20 SynthWiki designs contain 529 unique elements, compared with 222 for Crello and 188 for SynthCrello. Across all conditions, 67.3\% of elements receive unanimous accept/reject decisions from all eight raters. Pairwise design scores match exactly in 42.8\% of cases and differ by at most 1 point in 84.3\% of cases. The mean pairwise score correlation is 0.308, reflecting the subjective nature of decomposition quality, while design score and element rejection rate are strongly negatively correlated ($r{=}{-}0.700$).

As a consensus check, we consider an element faulty only if at least two raters flag it. Under this rule, 13/222 Crello elements and 10/188 SynthCrello elements are faulty, corresponding to 5.9\% and 5.3\% and affecting 8/20 designs in both conditions. For SynthWiki, 105/529 elements, or 19.8\%, are flagged by at least two raters and 18/20 designs are affected. This analysis reinforces the main result that SynthCrello decompositions closely match the real reference while identifying dense typography as the primary remaining challenge for SynthWiki.

\clearpage
\section{Layout Generation Experiments}
\label{sec:supp_downstream_layout}

Having established the quality of SynthGD-generated data, we now test SynthGD's usefulness for training on a downstream task. We use LaDeCo~\cite{lin2025elements}, which composes a given set of multimodal design elements in five semantic stages: background, underlay, logo/image, text, and embellishment. At every stage, LaDeCo predicts the attributes of the current elements while conditioning on a render of the preceding layers. We keep the model architecture, input elements, test split, renderer, and inference procedure fixed and vary only the training-data recipe.

\subsection{Training and Inference Settings}
\label{sec:supp_ladeco_settings}
\paragraph{Dataset.}
We compare five final checkpoints. Converting a dataset to the LaDeCo training format mirrors Crello's official train, validation and test split, so each synthetic subset contributes only those designs whose Crello anchor falls in the corresponding split. Following the same convention, we drop designs with more than $25$ elements or with any Cyrillic text from the training and validation splits and leave the test split unfiltered. After conversion, we keep only the synthetic designs that pass the quality gates of \cref{sec:supp_yield}. The mixture contains all five SynthCrello subsets and the flat-design SynthWiki subset, and \cref{tab:supp_ladeco_mixture} lists its exact composition. In total, SynthGD adds $70{,}477$ training samples to the $18{,}157$ Crello training samples, so synthetic designs make up $79.5\%$ of the combined training set. We do not train on PrismLayers~\cite{chen2025prismlayers}. It represents every element, including text, as an image layer and has no text content or typography attributes, which LaDeCo needs for its text elements. Its designs also contain little text, and most of that text is stylized. Since LaDeCo requires an annotation for each element that assigns it to one of the five semantic stages, we use a simple heuristic approach rather than an additional LLM for assignments. 

\textbf{Crello only} is trained solely on the real Crello training split and serves as the baseline, while \textbf{SynthGD only} isolates what can be learned from our synthetic data without access to Crello. \textbf{Combined} jointly trains on Crello and SynthGD. \textbf{Combined, then finetune} starts from combined training and subsequently finetunes on Crello. Finally, the \textbf{combined curriculum} uses a staged curriculum based on the quality scores of the synthetic samples rather than uniformly mixing them throughout training. This comparison separates the effect of adding synthetic data from the choice of optimization schedule.

\paragraph{Training budget.} Every checkpoint fine-tunes the same LaDeCo model, LLaVA-1.5 with a Llama-3.1-8B language model and a CLIP ViT-L/14-336 vision encoder, using LoRA with rank $32$ and $\alpha=64$ on the language model and a trainable two-layer MLP projector. We train on $8$ GPUs with an effective batch size of $128$, a cosine learning-rate schedule with $3\%$ warmup, no weight decay and bf16 precision. \Cref{tab:supp_ladeco_budget} lists the data, epochs, learning rate and optimizer steps of each setting. The three single-stage settings are matched in compute rather than in epochs. Each runs for about $7{,}000$ optimizer steps, or about $0.9$M training samples, so the Crello-only baseline sees each of its designs $50$ times while the combined run sees each design $10$ times. The combined curriculum uses a comparable $7{,}012$ steps across its six stages. The combined-then-finetune setting adds $1{,}410$ Crello steps to the combined checkpoint, for $8{,}330$ in total. For every setting, validation loss is monitored only on the $1{,}808$ samples of the Crello validation split.

\begin{table}[t]
\centering

\caption{\textbf{Training mixture of the LaDeCo experiments.} Converted counts follow Crello's official split and drop designs with more than $25$ elements or Cyrillic text. Kept counts additionally apply the quality gates of \cref{sec:supp_yield}, which are not applied to Crello.}
\label{tab:supp_ladeco_mixture}
\small\setlength{\tabcolsep}{3pt}
\begin{tabular}{@{}llrrr@{}}
\toprule
\textbf{Source} & \textbf{Subset} & \textbf{Converted} & \textbf{Kept} & \textbf{Share} \\
\midrule
Crello & Train Set & 18{,}157 & 18{,}157 & 20.5\% \\
\midrule
\multirow{5}{*}{SynthCrello}
& Long Description & 15{,}420 & 14{,}219 & 16.0\% \\
& Base Prompt      & 15{,}685 & 13{,}943 & 15.7\% \\
& Formatted Prompt & 15{,}680 & 14{,}067 & 15.9\% \\
& Detailed Prompt  & 15{,}693 & 13{,}848 & 15.6\% \\
& Long Text Prompt & 15{,}675 & 13{,}730 & 15.5\% \\
\midrule
SynthWiki & Flat Designs & 974 & 670 & 0.8\% \\
\midrule
\multicolumn{2}{@{}l}{SynthGD total}  & 79{,}127 & 70{,}477 & 79.5\% \\
\multicolumn{2}{@{}l}{\textbf{Combined total}} & 97{,}284 & \textbf{88{,}634} & 100\% \\
\bottomrule
\end{tabular}

\end{table}

\begin{table}[t]
\centering

\caption{\textbf{Training budget of each LaDeCo checkpoint.} All runs use an effective batch size of $128$. Steps are optimizer steps, and the final checkpoint of each run is evaluated. The fine-tuning stage and every curriculum stage start from the preceding checkpoint with a new cosine schedule. Curriculum stage~1 is the first-epoch checkpoint of the combined run. Each later stage keeps all Crello samples and only the synthetic samples whose reconstruction score is at least $\tau$. This score is computed from the released per-design scores for text recall, RGB error, font fit and element structure.}
\label{tab:supp_ladeco_budget}
\small\setlength{\tabcolsep}{2.5pt}
\begin{tabular}{@{}lrrrr@{}}
\toprule
\textbf{Setting} & \textbf{Samples} & \textbf{Epochs} & \textbf{LR} & \textbf{Steps} \\
\midrule
Crello only   & 18{,}157 & 50 & $2\!\times\!10^{-4}$ & 7{,}050 \\
SynthGD only  & 70{,}477 & 13 & $2\!\times\!10^{-4}$ & 7{,}150 \\
Combined      & 88{,}634 & 10 & $2\!\times\!10^{-4}$ & 6{,}920 \\
\midrule
Combined, then finetune & & & & \\
\quad Combined    & 88{,}634 & 10 & $2\!\times\!10^{-4}$ & 6{,}920 \\
\quad Crello      & 18{,}157 & 10 & $5\!\times\!10^{-5}$ & 1{,}410 \\
\quad Total       & & & & 8{,}330 \\
\midrule
Combined curriculum & & & & \\
\quad Stage 1 (all kept)    & 88{,}634 & 1 & $2\!\times\!10^{-4}$   & 692 \\
\quad Stage 2 ($\tau=0.80$) & 65{,}369 & 2 & $1.4\!\times\!10^{-4}$ & 1{,}020 \\
\quad Stage 3 ($\tau=0.85$) & 51{,}914 & 3 & $1\!\times\!10^{-4}$   & 1{,}215 \\
\quad Stage 4 ($\tau=0.90$) & 36{,}315 & 5 & $7\!\times\!10^{-5}$   & 1{,}415 \\
\quad Stage 5 ($\tau=0.95$) & 24{,}886 & 7 & $5\!\times\!10^{-5}$   & 1{,}358 \\
\quad Stage 6 ($\tau=0.98$) & 21{,}011 & 8 & $3.5\!\times\!10^{-5}$ & 1{,}312 \\
\quad Total                 & & & & 7{,}012 \\
\bottomrule
\end{tabular}

\end{table}

\paragraph{Inference.} For every checkpoint, inference uses the same five-step generate--render--feedback procedure as LaDeCo. We use temperature $0.7$, top-$p=0.95$, a fixed seed, and a strict JSON grammar for the predicted element attributes. Each method is evaluated on the complete $2{,}375$-design Crello test set. A prediction is rendered after every layer, but all reported image-level and rendered-text measurements use the final five-layer composite.

\subsection{Evaluation Metrics}

\paragraph{LLM-as-a-Judge}
The visual evaluation follows the OpenCOLE rubric described in \cref{sec:supp_judge}, which is also used for LaDeCo. \Cref{tab:supp_downstream_judge} reports the complete score breakdown for all five training settings using GPT-5. To make our numbers directly comparable to those published by LaDeCo~\cite{lin2025elements}, we additionally repeat the evaluation with the judge used in that work, LLaVA-OneVision-Qwen2-7B, under the same five-aspect prompt. \Cref{tab:supp_llava_judge} reports the result. The weaker judge compresses the differences between checkpoints, but the ranking is preserved: combined training is the strongest generated setting on both test sets.

\begin{table*}[t]
\centering
\caption{\textbf{Detailed GPT-5 evaluation for downstream layout generation.} Each criterion is scored from 1 to 10, and \textit{Total} represents the sum of the five criterion scores. Reference denotes the ground-truth composite. Bold marks the best generated result in each column.}
\label{tab:supp_downstream_judge}
\setlength{\tabcolsep}{4.2pt}
\footnotesize
\begin{tabular}{@{}clcccccc@{}}
\toprule
\textbf{Test data} & \textbf{Training data / strategy} & \textbf{Layout} & \textbf{Content} & \textbf{Typo./color} & \textbf{Graphics} & \textbf{Innovation} & \textbf{Total} \\
\midrule
\multirow{6}{*}{Crello}
  & \textit{Reference} & \textit{7.50} & \textit{7.42} & \textit{7.27} & \textit{7.28} & \textit{5.80} & \textit{35.27} \\
\cmidrule(lr){2-8}
  & Crello only & 5.95 & 5.91 & 5.74 & 6.16 & 5.24 & 29.00 \\
  & SynthGD only & 4.66 & 4.91 & 4.74 & 5.01 & 4.55 & 23.88 \\
  & Crello + SynthGD & \textbf{6.24} & \textbf{6.22} & \textbf{6.04} & \textbf{6.43} & 5.34 & \textbf{30.26} \\
  & Crello + SynthGD, then Crello & 6.12 & 6.07 & 5.92 & 6.29 & 5.32 & 29.73 \\
  & Crello + SynthGD, curriculum & 6.12 & 6.09 & 5.93 & 6.33 & \textbf{5.35} & 29.82 \\
\midrule
\multirow{6}{*}{LICA}
  & \textit{Reference} & \textit{7.84} & \textit{7.10} & \textit{7.70} & \textit{7.50} & \textit{6.00} & \textit{36.13} \\
\cmidrule(lr){2-8}
  & Crello only & 6.09 & 5.57 & 6.00 & 6.26 & 5.68 & 29.62 \\
  & SynthGD only & 5.17 & 4.97 & 5.18 & 5.47 & 5.22 & 26.01 \\
  & Crello + SynthGD & \textbf{6.44} & \textbf{5.91} & \textbf{6.34} & \textbf{6.50} & \textbf{5.79} & \textbf{30.99} \\
  & Crello + SynthGD, then Crello & 6.19 & 5.65 & 6.07 & 6.29 & 5.63 & 29.83 \\
  & Crello + SynthGD, curriculum & 6.28 & 5.76 & 6.19 & 6.44 & 5.72 & 30.40 \\
\bottomrule
\end{tabular}
\end{table*}

\begin{table*}[t]
\centering
\caption{\textbf{LLaVA-OneVision evaluation for downstream layout generation.} Scores from \mbox{LLaVA-OneVision-Qwen2-7B}, the judge used with LaDeCo~\cite{lin2025elements}, under the same five-aspect prompt. Bold marks the best generated result in each column.}
\label{tab:supp_llava_judge}
\setlength{\tabcolsep}{4.2pt}
\footnotesize
\begin{tabular}{@{}clcccccc@{}}
\toprule
\textbf{Test data} & \textbf{Training data / strategy} & \textbf{Layout} & \textbf{Content} & \textbf{Typo./color} & \textbf{Graphics} & \textbf{Innovation} & \textbf{Total} \\
\midrule
\multirow{6}{*}{Crello}
  & \textit{Reference} & \textit{8.181} & \textit{8.213} & \textit{8.083} & \textit{8.123} & \textit{6.537} & \textit{39.137} \\
\cmidrule(lr){2-8}
  & Crello only & 7.986 & 7.843 & \textbf{8.111} & 7.902 & 6.321 & 38.163 \\
  & SynthGD only & 7.587 & 7.357 & 7.768 & 7.330 & 5.788 & 35.830 \\
  & Crello + SynthGD & \textbf{8.039} & \textbf{7.955} & 8.105 & \textbf{7.967} & \textbf{6.374} & \textbf{38.440} \\
  & Crello + SynthGD, then Crello & 8.034 & 7.926 & 8.108 & 7.946 & 6.368 & 38.382 \\
  & Crello + SynthGD, curriculum & 8.015 & 7.915 & 8.095 & 7.929 & 6.342 & 38.296 \\
\midrule
\multirow{6}{*}{LICA}
  & \textit{Reference} & \textit{8.090} & \textit{7.540} & \textit{8.600} & \textit{8.020} & \textit{6.610} & \textit{38.860} \\
\cmidrule(lr){2-8}
  & Crello only & 7.820 & 7.320 & 8.260 & 7.740 & 6.200 & 37.340 \\
  & SynthGD only & 7.628 & 6.968 & 8.183 & 7.470 & 5.963 & 36.212 \\
  & Crello + SynthGD & \textbf{8.050} & \textbf{7.610} & 8.440 & \textbf{8.010} & \textbf{6.520} & \textbf{38.630} \\
  & Crello + SynthGD, then Crello & 7.800 & 7.290 & 8.230 & 7.670 & 6.300 & 37.290 \\
  & Crello + SynthGD, curriculum & 7.970 & 7.400 & \textbf{8.470} & 7.910 & 6.370 & 38.120 \\
\bottomrule
\end{tabular}
\end{table*}

\paragraph{Layout Metrics}
We report the five geometry metrics used by LaDeCo~\cite{lin2025elements}. \textbf{Validity} measures whether the generated element geometry is valid. \textbf{Overlap} measures unintended overlap among non-underlay element boxes, while \textbf{alignment} measures deviation from shared element axes. The two underlay metrics measure whether an underlay appropriately supports another element. The loose variant ($\mathrm{Und}_l$) rewards substantial intersection, whereas the strict variant ($\mathrm{Und}_s$) requires full containment. \Cref{tab:supp_downstream_layout_metrics} provides the complete LaDeCo metric results, including SynthGD-only training and the two additional optimization schedules. These box-level scores are complementary to the visual judge. In particular, high validity or underlay coverage does not by itself imply that the result is visually convincing.

\begin{table*}[t]
\centering
\caption{\textbf{LaDeCo layout metrics for all downstream settings.} We report the five bounding-box metrics used by LaDeCo~\cite{lin2025elements}. Reference denotes the ground-truth layouts. Bold marks the best generated result in the indicated direction.}
\label{tab:supp_downstream_layout_metrics}
\setlength{\tabcolsep}{7pt}
\footnotesize
\begin{tabular}{@{}clccccc@{}}
\toprule
\textbf{Test data} & \textbf{Training data / strategy} & Val.$\uparrow$ & Ove.$\downarrow$ & Ali.$\downarrow$ & Und.$_l\uparrow$ & Und.$_s\uparrow$ \\
\midrule
\multirow{6}{*}{Crello}
  & \textit{Reference} & \textit{0.9265} & \textit{0.0768} & \textit{0.0015} & \textit{0.6848} & \textit{0.6732} \\
\cmidrule(lr){2-7}
  & Crello only & 0.9326 & \textbf{0.0809} & 0.0012 & 0.7018 & 0.6670 \\
  & SynthGD only & \textbf{0.9714} & 0.1622 & 0.0011 & \textbf{0.7338} & 0.6932 \\
  & Crello + SynthGD & 0.9365 & 0.0907 & \textbf{0.0010} & 0.7258 & \textbf{0.7087} \\
  & Crello + SynthGD, then Crello & 0.9319 & 0.0870 & 0.0016 & 0.7014 & 0.6736 \\
  & Crello + SynthGD, curriculum & 0.9350 & 0.0837 & 0.0010 & 0.6963 & 0.6682 \\
\midrule
\multirow{6}{*}{LICA}
  & \textit{Reference} & \textit{0.9445} & \textit{0.0169} & \textit{0.0001} & \textit{0.9264} & \textit{0.8668} \\
\cmidrule(lr){2-7}
  & Crello only & 0.9311 & 0.0580 & 0.0004 & 0.7759 & 0.7202 \\
  & SynthGD only & \textbf{0.9785} & 0.1296 & 0.0004 & \textbf{0.8908} & \textbf{0.8291} \\
  & Crello + SynthGD & 0.9274 & 0.0668 & \textbf{0.0004} & 0.8156 & 0.7685 \\
  & Crello + SynthGD, then Crello & 0.9290 & 0.0647 & 0.0005 & 0.7780 & 0.7330 \\
  & Crello + SynthGD, curriculum & 0.9278 & \textbf{0.0571} & 0.0005 & 0.7999 & 0.7440 \\
\bottomrule
\end{tabular}
\end{table*}

\paragraph{Rendered-Text Geometry Metrics}
Bounding-box metrics do not reveal whether the rendered glyphs themselves collide or leave their assigned regions. We therefore introduce five metrics computed from native full-resolution alpha masks. \textit{Ink} looks at how many rendered pixels in a canvas end up overlapping each other, while \textit{T-Ov.} instead calculates the fraction of text elements that collide with at least one other text element. \textit{Box.} measures any overflowing text from the assigned text bounding box, while \textit{Cnv.} provides the ratio of text content that ends up outside of the design canvas. \textit{Vis.} measures the text alpha that remains after higher embellishment layers are composited. The ratios are accumulated across all alpha pixels or elements before division. The reference rows are recomputed from the full ground-truth records using the same mask renderer as for the predictions.

\begin{table*}[t]
\centering
\caption{\textbf{New rendered-text geometry metrics for all downstream settings.} Unlike the LaDeCo metrics in \cref{tab:supp_downstream_layout_metrics}, these measures operate on rendered glyph alpha rather than element boxes. Reference denotes the ground-truth layouts. Bold marks the best generated result per metric, determined from unrounded values.}
\label{tab:supp_glyph_metrics}
\setlength{\tabcolsep}{7pt}
\footnotesize
\begin{tabular}{@{}clccccc@{}}
\toprule
\textbf{Test data} & \textbf{Training data / strategy} & Ink$\downarrow$ & T-Ov.$\downarrow$ & Box.$\downarrow$ & Cnv.$\downarrow$ & Vis.$\uparrow$ \\
\midrule
\multirow{6}{*}{Crello}
  & \textit{Reference} & \textit{0.0292} & \textit{0.1043} & \textit{0.1122} & \textit{0.0076} & \textit{0.9251} \\
\cmidrule(lr){2-7}
  & Crello only & 0.0456 & 0.2618 & 0.1528 & 0.0444 & 0.9531 \\
  & SynthGD only & \textbf{0.0150} & 0.3542 & 0.1275 & 0.1191 & 0.9421 \\
  & Crello + SynthGD & 0.0403 & 0.2386 & \textbf{0.1086} & \textbf{0.0087} & \textbf{0.9588} \\
  & Crello + SynthGD, then Crello & 0.0359 & 0.2499 & 0.1492 & 0.0428 & 0.9571 \\
  & Crello + SynthGD, curriculum & 0.0337 & \textbf{0.2376} & 0.1605 & 0.0573 & 0.9555 \\
\midrule
\multirow{6}{*}{LICA}
  & \textit{Reference} & \textit{0.0010} & \textit{0.0239} & \textit{0.0110} & \textit{0.0053} & \textit{0.9997} \\
\cmidrule(lr){2-7}
  & Crello only & 0.0219 & 0.2105 & 0.1644 & 0.1019 & \textbf{0.9875} \\
  & SynthGD only & \textbf{0.0072} & 0.2157 & 0.1269 & 0.0923 & 0.9686 \\
  & Crello + SynthGD & 0.0138 & \textbf{0.1845} & \textbf{0.0656} & \textbf{0.0246} & 0.9854 \\
  & Crello + SynthGD, then Crello & 0.0128 & 0.1881 & 0.1108 & 0.0617 & 0.9875 \\
  & Crello + SynthGD, curriculum & 0.0155 & 0.1870 & 0.1178 & 0.0653 & 0.9820 \\
\bottomrule
\end{tabular}
\end{table*}

\subsection{Additional Analysis}

Combined training provides the strongest overall result. Relative to the Crello-only checkpoint, it increases the GPT-5 total from $29.00$ to $30.26$ and improves validity, alignment, and both underlay metrics. It also improves all five glyph-level measures: duplicate ink falls from $0.0456$ to $0.0403$, the colliding-element fraction from $0.2618$ to $0.2386$, box overflow from $0.1528$ to $0.1086$, and canvas overflow from $0.0444$ to $0.0087$, while visibility rises from $0.9531$ to $0.9588$ (\cref{tab:supp_glyph_metrics}). The curriculum produces the lowest duplicate-ink and colliding-element rates, but its box and canvas overflow are worse, indicating a failure mode that would be hidden by bounding-box overlap alone. These complementary evaluations support the conclusion that SynthGD improves downstream layout generation, while also showing that the precise training schedule changes which aspects benefit most.

\begin{figure*}[t]
  \centering
  \setlength{\tabcolsep}{2pt}
  \begin{tabular}{@{}cccc@{}}
    \textbf{Reference} & \textbf{Crello only} & \textbf{SynthGD only} & \textbf{Crello + SynthGD} \\
    \includegraphics[width=0.235\textwidth,height=0.19\textheight,keepaspectratio]{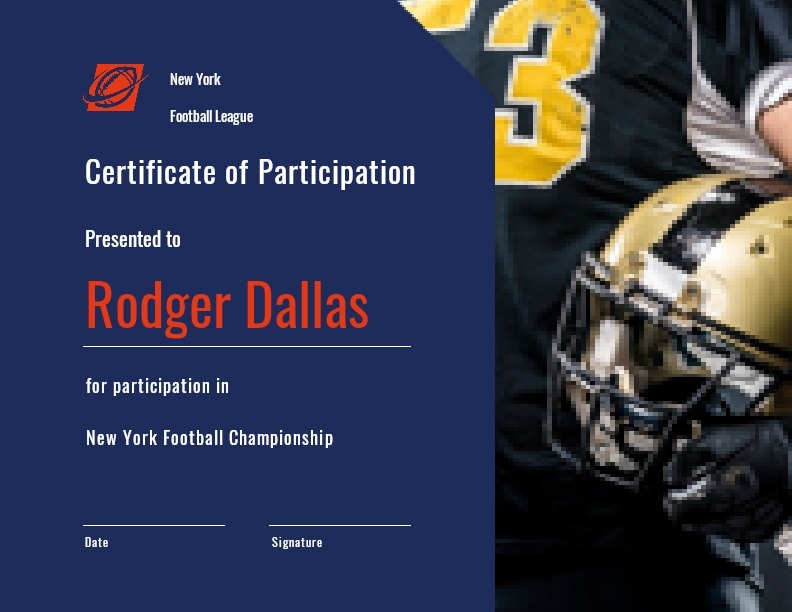} &
    \includegraphics[width=0.235\textwidth,height=0.19\textheight,keepaspectratio]{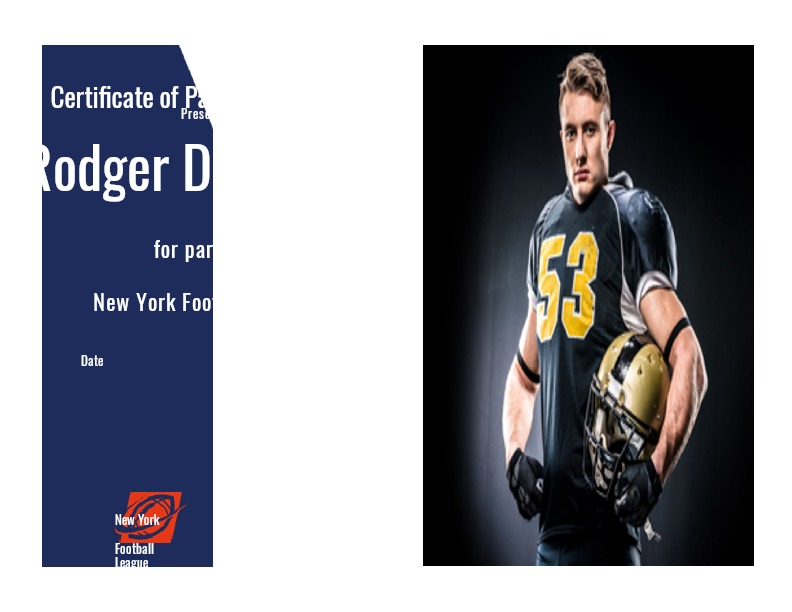} &
    \includegraphics[width=0.235\textwidth,height=0.19\textheight,keepaspectratio]{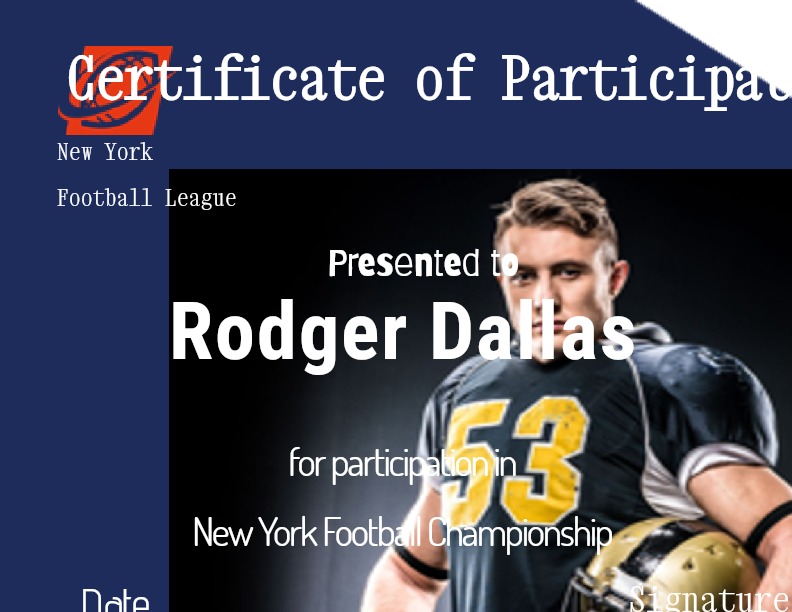} &
    \includegraphics[width=0.235\textwidth,height=0.19\textheight,keepaspectratio]{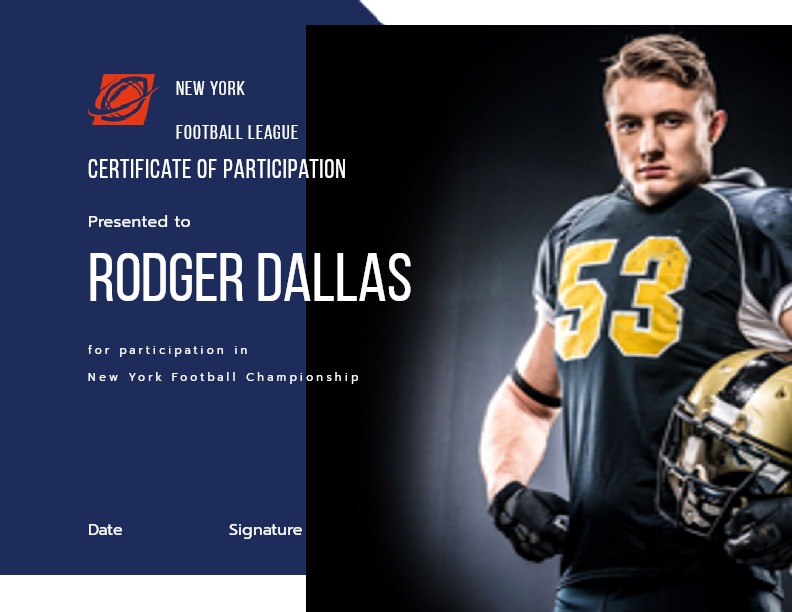} \\[2pt]
    \includegraphics[width=0.235\textwidth,height=0.19\textheight,keepaspectratio]{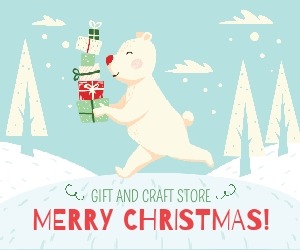} &
    \includegraphics[width=0.235\textwidth,height=0.19\textheight,keepaspectratio]{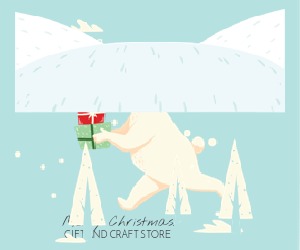} &
    \includegraphics[width=0.235\textwidth,height=0.19\textheight,keepaspectratio]{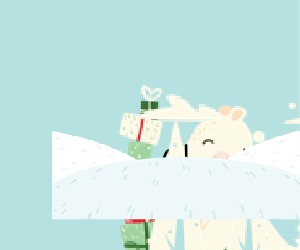} &
    \includegraphics[width=0.235\textwidth,height=0.19\textheight,keepaspectratio]{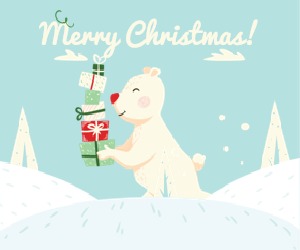} \\[2pt]
    \includegraphics[width=0.235\textwidth,height=0.19\textheight,keepaspectratio]{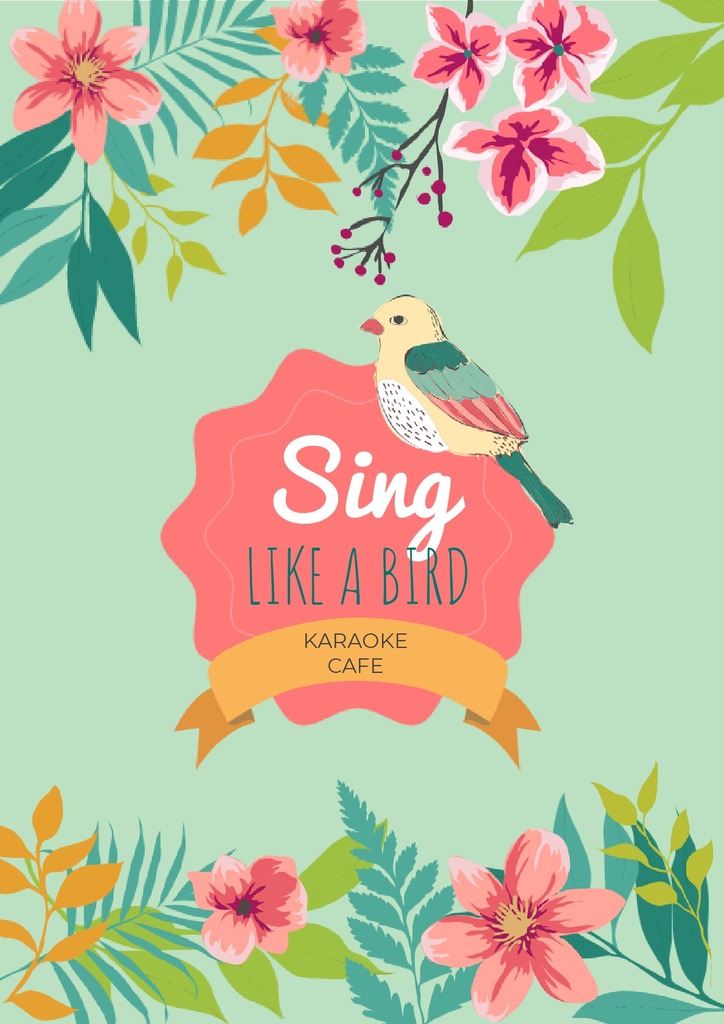} &
    \includegraphics[width=0.235\textwidth,height=0.19\textheight,keepaspectratio]{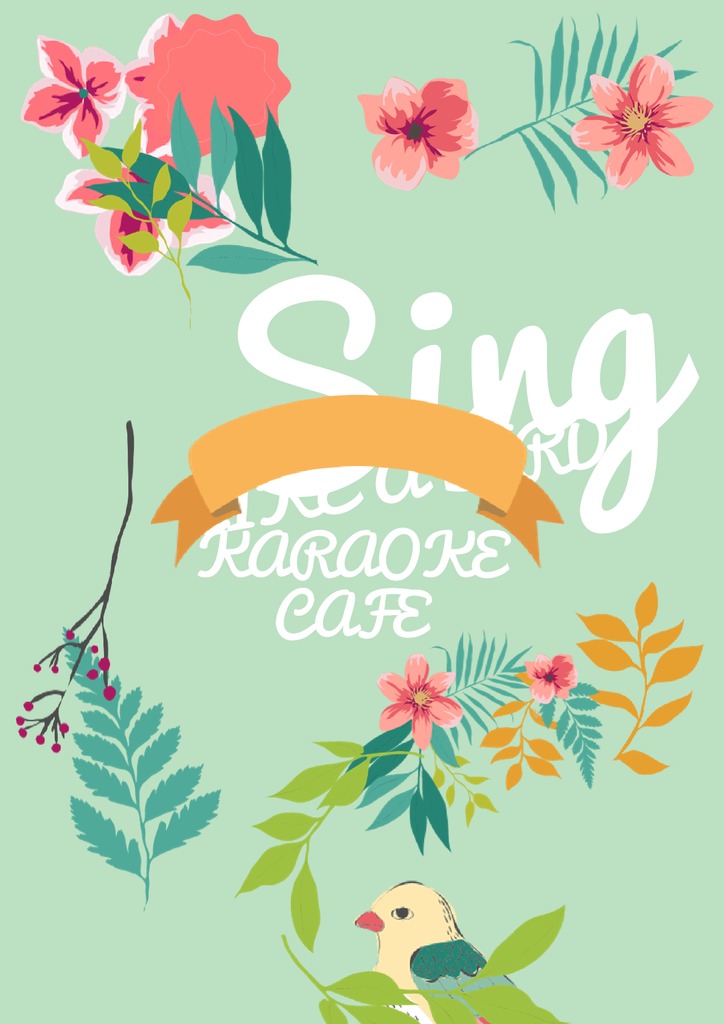} &
    \includegraphics[width=0.235\textwidth,height=0.19\textheight,keepaspectratio]{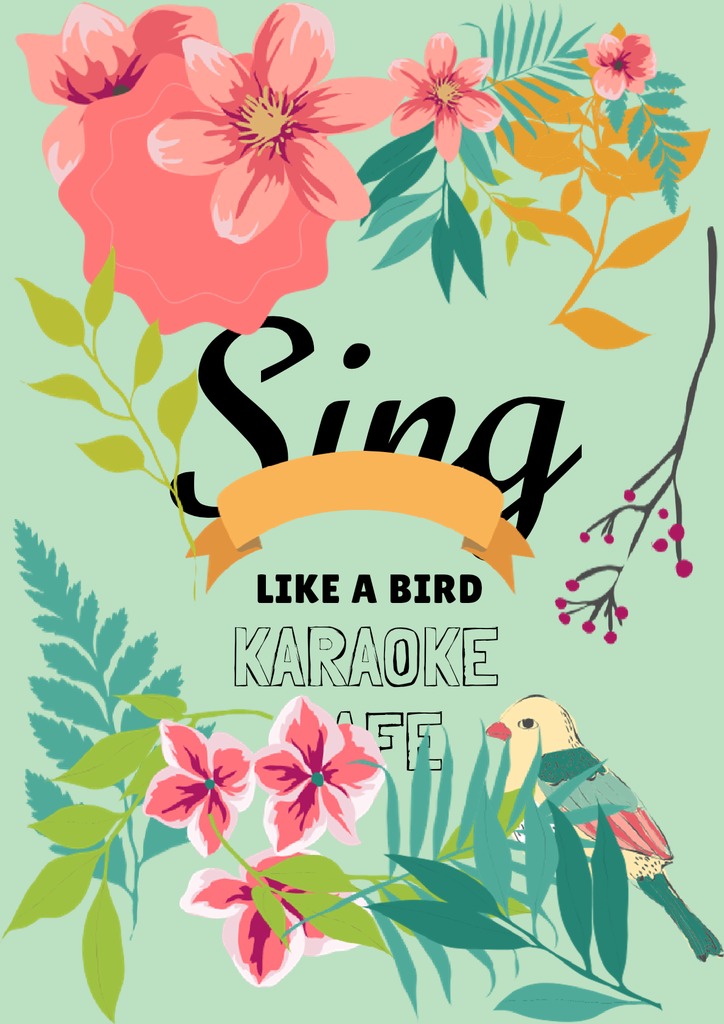} &
    \includegraphics[width=0.235\textwidth,height=0.19\textheight,keepaspectratio]{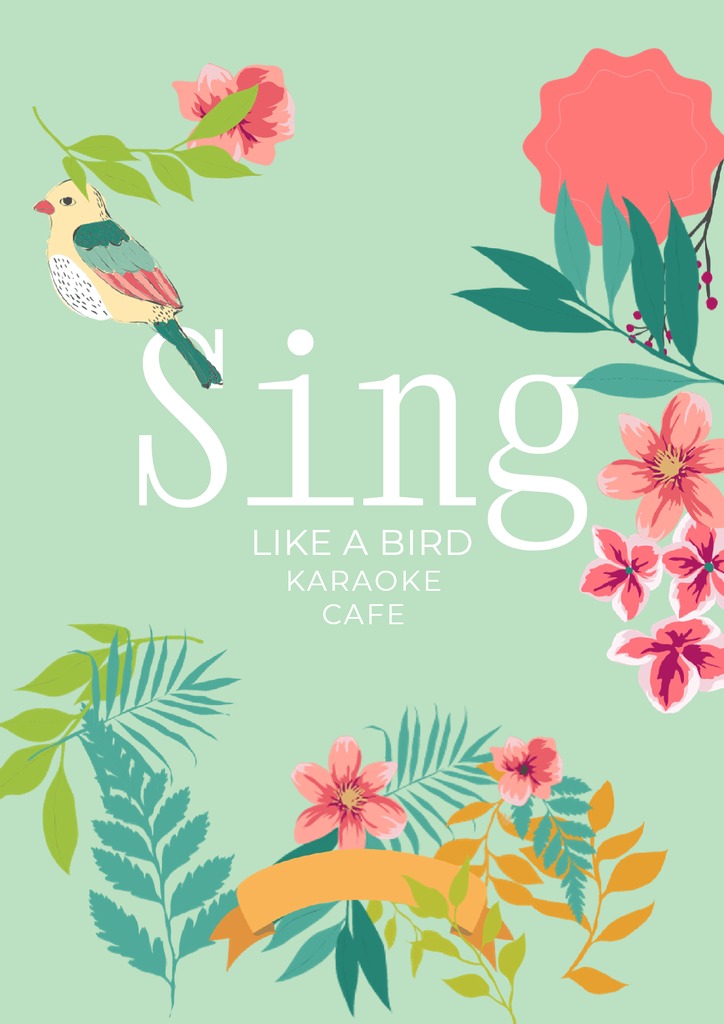}
  \end{tabular}
  \caption{\textbf{Qualitative downstream layout-generation results on Crello.} The same input elements are rendered using the ground-truth layout and predictions from three training settings. SynthGD-only training captures plausible structure but can misplace or enlarge elements because it does not observe the target distribution. Joint training more consistently preserves hierarchy, text placement and the balance between visual and textual elements.}
  \label{fig:supp_downstream_qualitative}
\end{figure*}

SynthGD-only training provides a useful counterpoint. It reaches high validity and underlay scores, but its GPT-5 total is substantially lower, and its text-element collision rate is higher. Thus, the conventional box metrics can reward geometrically valid outputs even when their hierarchy and visual balance remain weak. The detailed judge and rendered-text metrics make this distinction visible. \Cref{fig:supp_downstream_qualitative} shows the same effect qualitatively, comparing the ground-truth layout with the predictions of three training settings on identical input elements.

\subsection{Out-of-Distribution Evaluation on LICA}
\label{sec:supp_lica}

The Crello test set shares its data distribution with the majority of the training data, so it cannot show whether the gains from SynthGD transfer beyond Crello-like designs. We therefore repeat the evaluation on LICA, which is independently sourced and annotated and is never seen during training.

\paragraph{Source and selection.}
We use the LICA data as published in the public release\footnote{\url{https://github.com/purvanshi/lica-dataset}}, containing $1{,}148$ layouts across $459$ templates and $19$ design categories. We do not use the full release as is, because a substantial portion of it cannot be evaluated under our protocol. \Cref{tab:supp_lica_selection} reports the selection. The largest exclusion is layouts whose element count falls outside the $5$--$20$ range used for the Crello test set, followed by video templates, for which no still composite can be rendered. We additionally drop layouts with fewer than two text elements, layouts containing component types our renderer does not support, and layouts with degenerate element boxes. The resulting manifest of $627$ layout identifiers will be released with the pipeline code, so the split can be reproduced exactly. We use the same heuristic approach to assign each element in LICA to one of the five semantic categories required by LaDeCo.

\begin{table}[t]
\centering

\caption{\textbf{Construction of the LICA out-of-distribution test set.} Starting
  from the public LICA release, we discard layouts that our renderer cannot
  produce a still composite for, that fall outside the element-count range, or
  that carry too little text to exercise a layout model. Filters are applied in
  the order shown and each layout is counted against the first criterion it
  fails, so the rejection counts sum to the difference between the two totals.}
\label{tab:supp_lica_selection}
\setlength{\tabcolsep}{5pt}
\begin{tabular}{@{}lr@{}}
\toprule
\textbf{Stage} & \textbf{Layouts} \\
\midrule
Public LICA release & 1{,}148 \\
\midrule
\quad No still render (video template)       & $-137$ \\
\quad Unsupported component type             & $-15$  \\
\quad Element count outside $5$--$20$        & $-296$ \\
\quad Fewer than two text elements           & $-60$  \\
\quad Degenerate element box                 & $-13$  \\
\midrule
\textbf{Retained test set}                   & \textbf{627} \\
\quad \textit{distinct templates}            & \textit{232} \\
\quad \textit{design categories}             & \textit{17}  \\
\bottomrule
\end{tabular}

\end{table}

\subsection{Training on SynthGD Alone}
\label{sec:supp_synth_only}

The main paper reports the combination of Crello and SynthGD. For completeness, we also train the same architecture on SynthGD alone. It reaches an MLLM Judge score of $23.88$ on the Crello test set and $26.01$ on LICA, below both the Crello-only baseline ($29.00$ and $29.62$) and the combination ($30.26$ and $30.99$). In its current form, synthetic data alone is therefore not a substitute for real data, whereas adding it to real data can improve the results.

A large part of that gap is a canvas-resolution effect. The image generator used for SynthCrello emits only seven canvas sizes, all between $1.54$ and $1.76$ megapixels, whereas the Crello test set spans $50$ canvas sizes from $0.03$ to $6.00$ megapixels. A model trained only on SynthGD sees essentially one canvas scale during training, and \cref{tab:supp_resolution_ood} quantifies the resulting cost. Splitting the Crello test set into quartiles by canvas area, the SynthGD-only deficit relative to the Crello-only baseline grows monotonically as the canvas shrinks away from the synthetic band: $-2.66$ $[-3.22, -2.12]$ on the largest canvases, then $-3.65$, $-5.33$, and $-8.89$ $[-9.46, -8.31]$ on the smallest. The Crello-only baseline scores $28.86$--$29.15$ across the same four quartiles, so the gradient is not due to small canvases being harder to lay out but is specific to the checkpoint trained without resolution diversity. The rank correlation between canvas area and the deficit is $+0.325$ over $2{,}372$ designs. Grouping by aspect ratio rather than area leads to the same conclusion. Designs whose ratio is within $5\%$ of one of the seven synthetic ratios lose $-3.80$ $[-4.21, -3.38]$, against $-6.21$ $[-6.60, -5.79]$ for ratios SynthGD never produces.

\begin{table}[t]
\centering

\caption{\textbf{Canvas resolutions available in SynthGD.} Qwen-Image-2512 emits
  a small fixed set of resolutions, so every SynthCrello design inherits one of
  seven canvas sizes, all between $1.54$ and $1.76$ megapixels. Shares are over
  the $19{,}372$ designs of a released subset and are identical for all five,
  because the canvas is inherited from the aspect ratio of the topic anchor.
  For comparison, the Crello test set spans $50$ distinct canvas sizes and the
  LICA test set $20$, over a far wider absolute range.
  \cref{fig:supp_canvas_scatter} places all of these sizes side by side.}
\label{tab:supp_synthgd_canvases}
\setlength{\tabcolsep}{6pt}
\begin{tabular}{@{}lrrr@{}}
\toprule
\textbf{Canvas} & \textbf{Aspect} & \textbf{Mpx} & \textbf{Share} \\
\midrule
$1664\times928$   & 1.79 & 1.54 & 36.6\% \\
$1472\times1136$  & 1.30 & 1.67 & 16.2\% \\
$928\times1664$   & 0.56 & 1.54 & 13.3\% \\
$1328\times1328$  & 1.00 & 1.76 & 12.4\% \\
$1056\times1584$  & 0.67 & 1.67 & 10.2\% \\
$1136\times1472$  & 0.77 & 1.67 &  8.2\% \\
$1584\times1056$  & 1.50 & 1.67 &  3.2\% \\
\bottomrule
\end{tabular}

\end{table}

\begin{table*}[t]
\centering

\caption{\textbf{The SynthGD-only gap grows as the canvas moves away from the
  synthetic generation resolutions.} Test designs are split into quartiles by
  canvas area. $\Delta$ is the per-design MLLM Judge difference between the
  SynthGD-only checkpoint and the Crello-only baseline, with a design-level
  bootstrap 95\% confidence interval. On Crello, whose $50$ canvas sizes span two
  orders of magnitude, the deficit grows monotonically from $-2.66$ on the
  largest canvases to $-8.89$ on the smallest, while the Crello-only baseline is
  flat across the same quartiles ($28.86$--$29.15$): small canvases are not
  intrinsically harder, they are harder \textit{for this checkpoint}. SynthGD's
  own designs all lie in a narrow $1.54$--$1.76$ megapixel band
  (\cref{tab:supp_synthgd_canvases}), which falls entirely inside Q3. LICA cannot
  resolve the effect because its canvas areas are concentrated: its two middle
  quartiles are both a single size, $1080\times1080$.}
\label{tab:supp_resolution_ood}
\setlength{\tabcolsep}{4pt}
\footnotesize
\begin{tabular}{@{}ll r ccc c@{}}
\toprule
& & & \multicolumn{3}{c}{\textbf{MLLM Judge}$\uparrow$} & \\
\cmidrule(lr){4-6}
\textbf{Test set} & \textbf{Canvas area} & \textbf{n}
& Crello & +SynthGD & SynthGD only & \textbf{$\Delta$ \scriptsize[95\% CI]} \\
\midrule
\multirow{4}{*}{\textit{Crello} \scriptsize\textcolor{gray}{(in-dist.)}}
  & Q1 \; 0.03--0.27\,Mpx & 593 & 28.88 & \textbf{29.62} & 19.99 & $-8.89$ \scriptsize[$-9.46$, $-8.31$] \\
  & Q2 \; 0.27--0.75\,Mpx & 593 & 28.86 & \textbf{30.33} & 23.53 & $-5.33$ \scriptsize[$-5.89$, $-4.77$] \\
  & Q3 \; 0.75--2.00\,Mpx & 593 & 29.15 & \textbf{30.28} & 25.50 & $-3.65$ \scriptsize[$-4.18$, $-3.12$] \\
  & Q4 \; 2.00--6.00\,Mpx & 593 & 29.13 & \textbf{30.83} & 26.47 & $-2.66$ \scriptsize[$-3.22$, $-2.12$] \\
\midrule
\multirow{4}{*}{\textit{LICA} \scriptsize\textcolor{gray}{(OOD)}}
  & Q1 \; 0.06--1.17\,Mpx & 156 & 28.62 & \textbf{28.84} & 24.08 & $-4.53$ \scriptsize[$-5.56$, $-3.54$] \\
  & Q2 \; 1.17\,Mpx \scriptsize(one size) & 156 & 30.33 & \textbf{31.69} & 27.14 & $-3.19$ \scriptsize[$-4.13$, $-2.25$] \\
  & Q3 \; 1.17--2.07\,Mpx & 156 & 29.47 & \textbf{31.30} & 26.59 & $-2.88$ \scriptsize[$-4.06$, $-1.74$] \\
  & Q4 \; 2.07--15.93\,Mpx & 159 & 30.04 & \textbf{32.10} & 26.21 & $-3.83$ \scriptsize[$-4.78$, $-2.87$] \\
\midrule
\multicolumn{3}{@{}l}{\textit{Crello, grouped by aspect ratio}} & & & & \\
  & within 5\% of a SynthGD ratio & 1{,}061 & & & & $-3.80$ \scriptsize[$-4.21$, $-3.38$] \\
  & ratio unseen in SynthGD       & 1{,}311 & & & & $-6.21$ \scriptsize[$-6.60$, $-5.79$] \\
\bottomrule
\end{tabular}

\end{table*}

Interestingly, the degradation is not primarily geometric. In the smallest Crello quartile, the SynthGD-only checkpoint still keeps text within its predicted boxes about as well as the baseline (box overflow: $0.1253$ versus $0.1580$). What degrades instead is the judged design quality ($19.99$ versus $28.88$). The model continues to emit valid boxes at unfamiliar canvas scales while producing markedly worse designs.

This has a direct implication for the dataset. The narrow resolution support listed among our limitations (\cref{sec:supp_limitations}) is not merely a cosmetic restriction, as it measurably limits what a model trained solely on SynthGD can generalize to. Mixing in real data with diverse canvas sizes largely removes the penalty, as the Crello${+}$SynthGD checkpoint scores $29.62$--$30.83$ across all four quartiles. This is a further argument for using SynthGD as an augmentation rather than as a standalone corpus. Generating at more aspect ratios and scales is the most direct way to improve this, and we consider it the most valuable extension of the pipeline.

\section{Failure Cases}
\label{sec:supp_failures}
We identify multiple recurring failure modes. Some of these occur due to limitations in the current models we are using, such as the layer-decomposition model or the font detection model. Others are due to difficulties in catching outlier scenarios in our heuristic post-processing steps. We summarize the most common failure modes below. We note that we can filter out failure cases using the per-design metadata (font-fitting score and $\alpha$-IoU) to construct task-specific training splits, but we do not do so in the current SynthGD release, as imperfect data might still prove valuable for training.

\begin{figure*}[p]
  \centering
  \setlength{\tabcolsep}{4pt}
  \renewcommand{\arraystretch}{1.15}
  \begin{tabular}{@{}cc@{}}
    \textbf{Generated design} &
    \textbf{Reconstructed design} \\
    \multicolumn{2}{c}{} \\
    \includegraphics[width=.475\textwidth,height=.17\textheight,keepaspectratio]{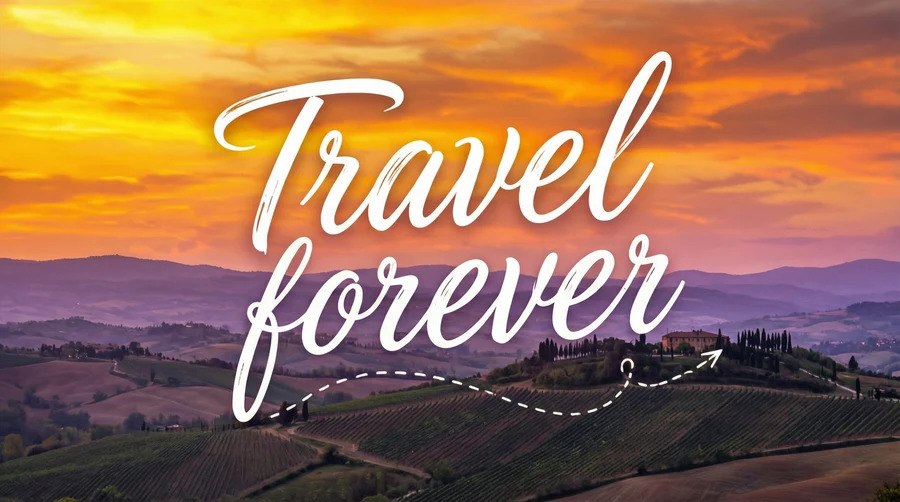} &
    \includegraphics[width=.475\textwidth,height=.17\textheight,keepaspectratio]{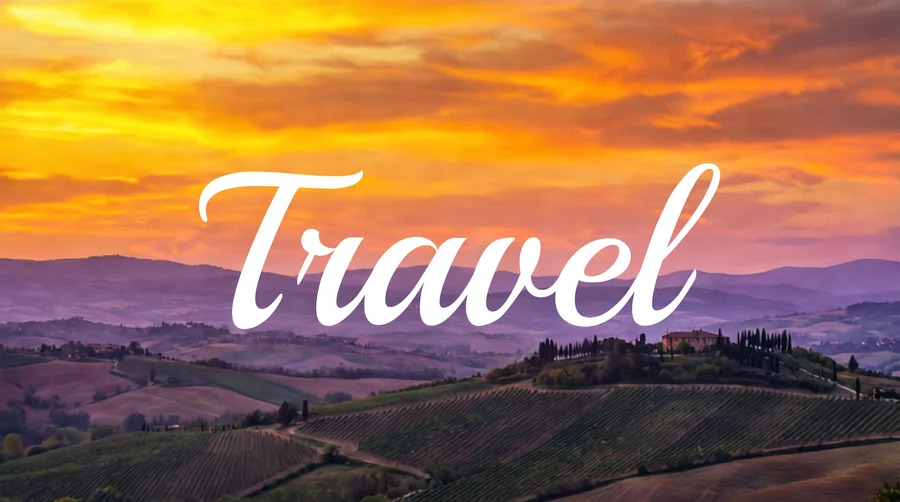} \\[2pt]
    \multicolumn{2}{c}{} \\
    \includegraphics[width=.475\textwidth,height=.17\textheight,keepaspectratio]{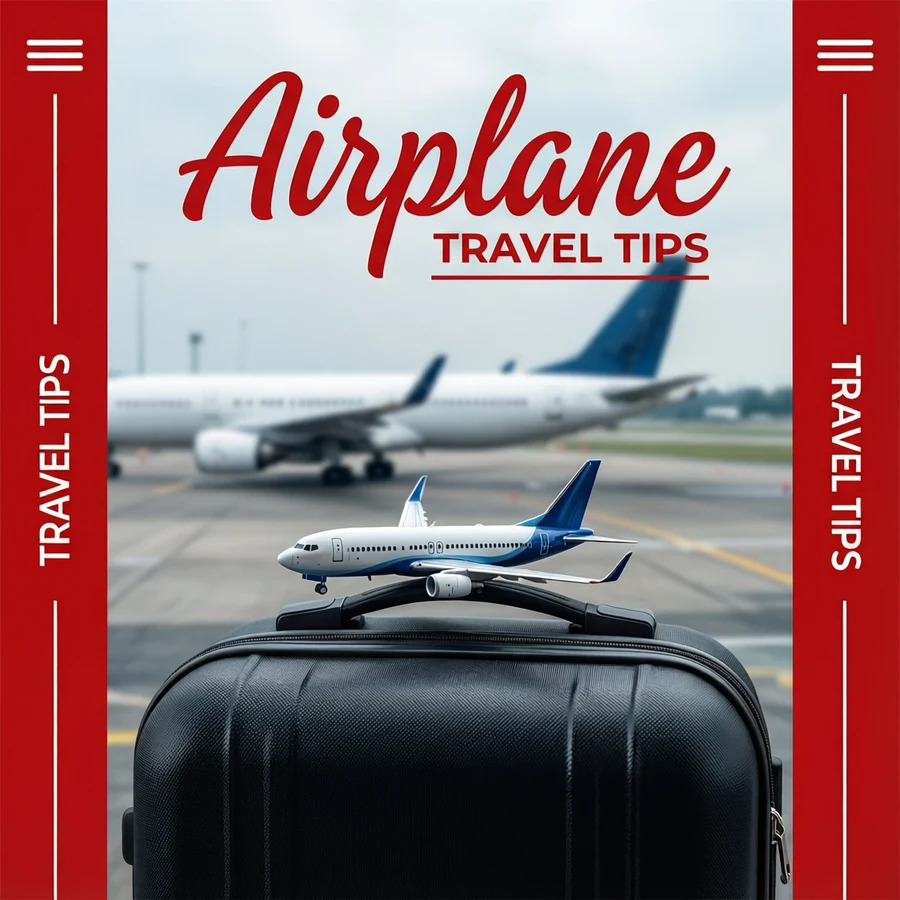} &
    \includegraphics[width=.475\textwidth,height=.17\textheight,keepaspectratio]{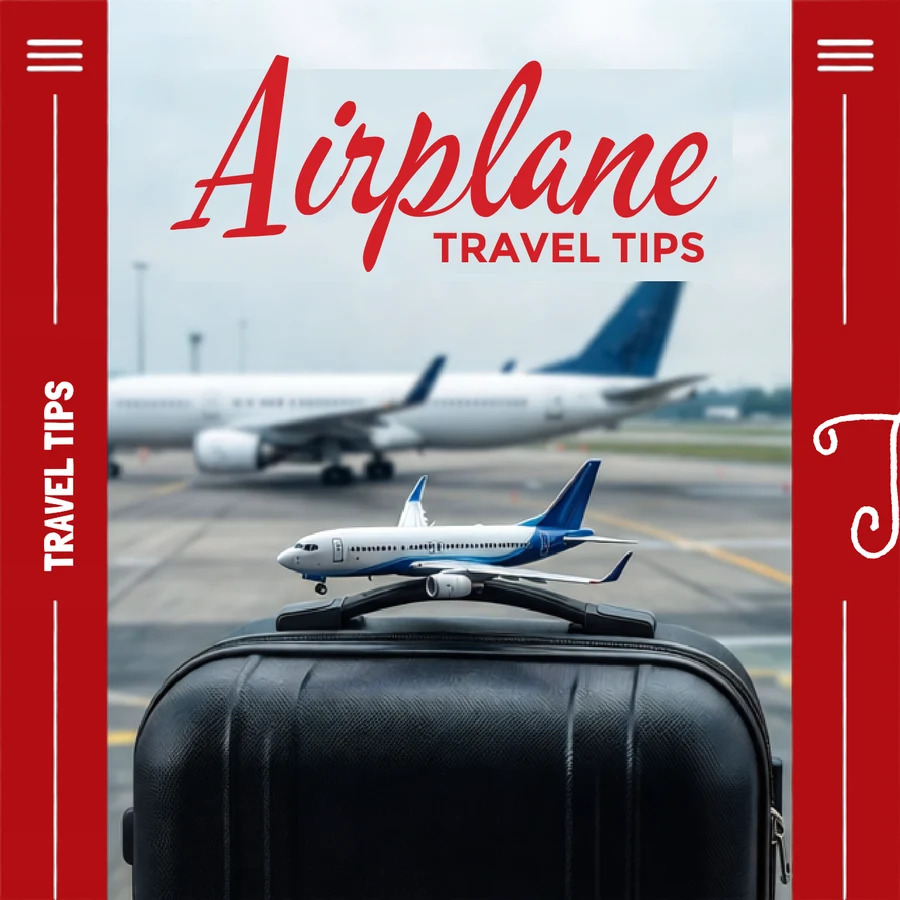} \\[2pt]
    \multicolumn{2}{c}{} \\
    \includegraphics[width=.475\textwidth,height=.17\textheight,keepaspectratio]{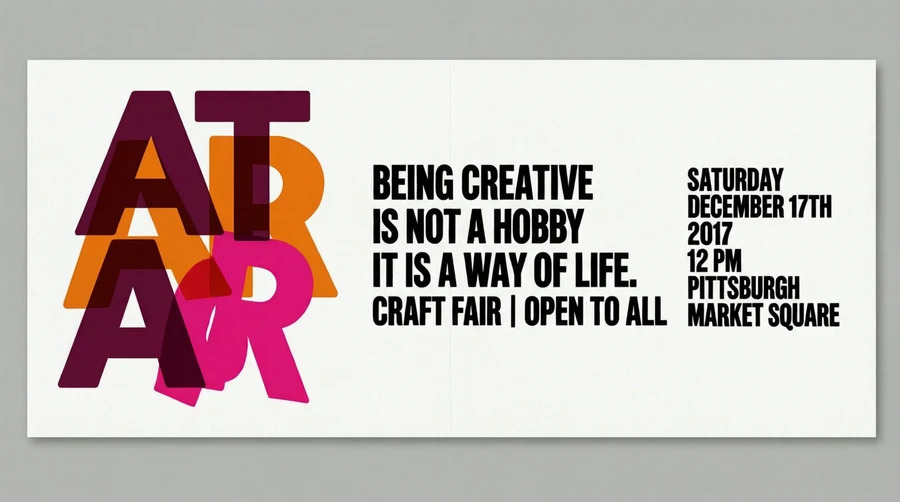} &
    \includegraphics[width=.475\textwidth,height=.17\textheight,keepaspectratio]{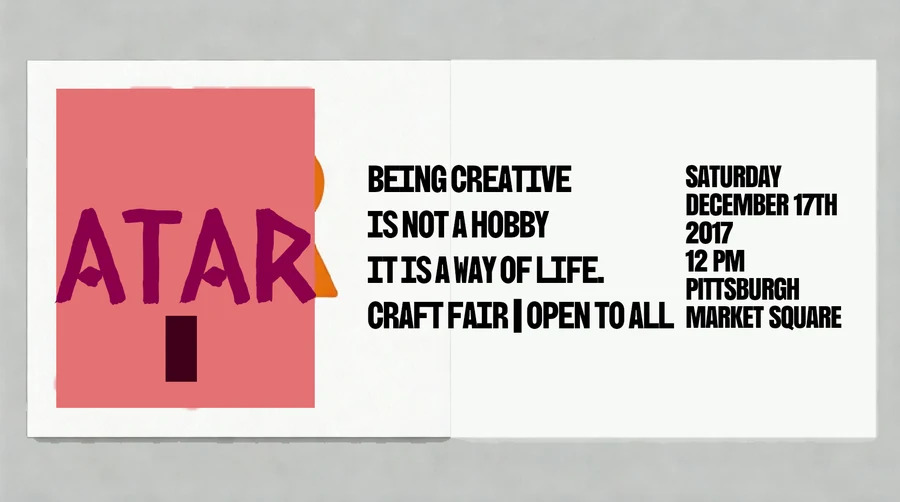} \\[2pt]
    \multicolumn{2}{c}{} \\
    \includegraphics[width=.475\textwidth,height=.17\textheight,keepaspectratio]{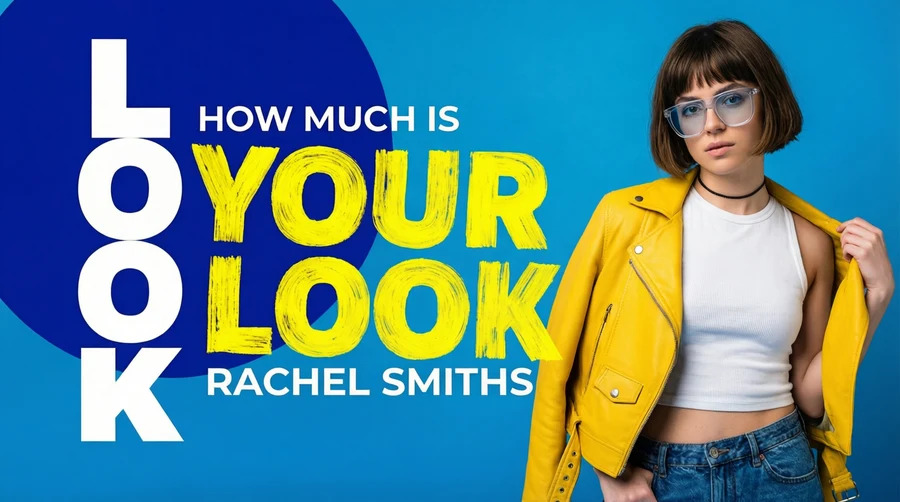} &
    \includegraphics[width=.475\textwidth,height=.17\textheight,keepaspectratio]{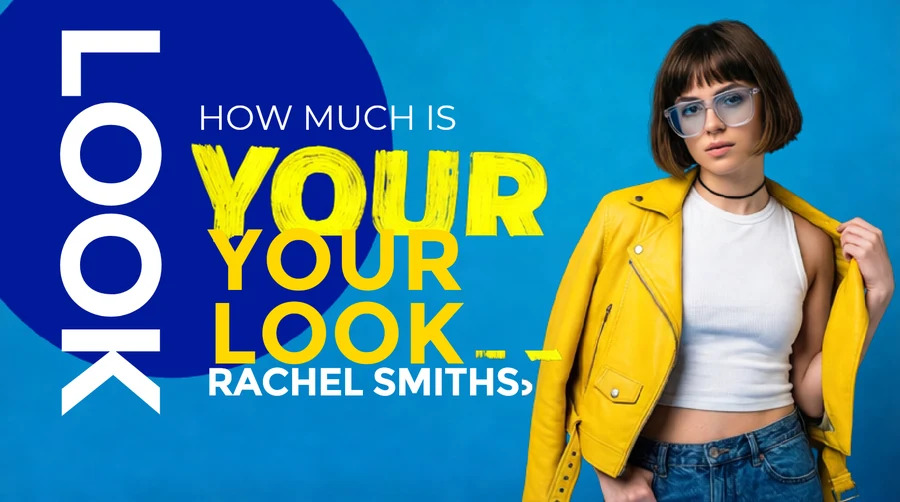}
  \end{tabular}
  \caption{\textbf{Failure cases for large stylized headings.} While the first example is able to find a font that slightly resembles the reference font, without the decorative processing, SynthGD fails to identify "forever". The second example shows another instance where the stylized headline could be reconstructed somewhat on the "pl" but ends up very different on the "A". The third and fourth images show examples with strong stylization that could not be recovered at all.}
  \label{fig:supp_stylized_headline_failures}
\end{figure*}

\begin{itemize}
  \item \textbf{Imperfect Layer-Decomposition.} The layer-decomposition stage occasionally fails to correctly separate elements, leading to artifacts in the reconstructed design. In particular, when text elements are not fully separated from the background, our current pipeline uses a simple heuristic to render an underlay for the text, which can disrupt the design's visual appearance. In addition, Qwen-Image-Layered occasionally produces layers in which a single element is split across two layers, or in which a thin element (e.g., a 1\,px frame) is absorbed into the background. The first case is handled by the connected-component merging described in \cref{sec:supp_reconstruction} and by the post-hoc shape-merging step that combines fragmented shape components of the same dominant color. The second case is harder to recover from. Very thin or low-contrast elements are sometimes silently dropped. These are limitations of the current layer-decomposition model, and we expect that future improvements in this area will reduce the frequency of this failure mode. Alternatively, a more sophisticated post-processing step could be added to detect and correct these cases.
  \item \textbf{Incorrect font reconstruction.} While the font detection stage tends to provide satisfactory results, it is not perfect. Occasionally, the pipeline selects a very different font from what is expected. This is especially noticeable for highly stylized fonts or custom typefaces that are not present in the font library. With improved font detection and a larger font library, we expect this failure mode to be reduced in future pipeline iterations.
  \item \textbf{Font Alignment Issues.} In particular, for SynthWiki, where more dense text layouts are common, we observe that the font fitting stage occasionally misaligns the text baseline or the vertical alignment of subgroups. This can lead to a visually jarring appearance, especially when multiple text elements are stacked vertically. A more sophisticated font fitting model that takes into account the overall layout and alignment of text elements could help mitigate this issue.
  \item \textbf{Font Inconsistency.} In some cases, the same font is used in multiple text elements, but the pipeline reconstructs them with different fonts. This can happen when the font detection stage fails to recognize that the same font is used across different elements. A more robust font detection model or a post-processing step that enforces font consistency could help mitigate this issue.
  \item \textbf{Parsing Errors.} The VLM used for the text grouping stage occasionally misclassifies text elements, leading to incorrect grouping of words or lines. This can result in text elements being split or merged incorrectly, affecting the overall layout and readability of the reconstructed design. We found that using GPT-5 for this task, instead of Qwen3-VL-30B-A3B-Instruct, improves grouping accuracy to near-perfect levels, but at a higher cost.
  \item \textbf{Image Misclassification.} In some rare cases, images that have a very low texture or are monochromatic can be misclassified as shapes. This can lead to the loss of important visual information in the reconstructed design. An improved classification algorithm that accounts for additional features or context could help reduce this failure mode.
  \item \textbf{Stylized Fonts.} In some cases, the generated image produces text that contains highly stylized headlines. In some cases, there are fonts that can match these stylizations to a certain degree. However, in many cases, font fitting fails, as shown in \Cref{fig:supp_stylized_headline_failures}. We try to mitigate this early in the image generation process by explicitly instructing the model not to produce stylized headings. This, of course, only avoids dealing with stylized headings, but at the moment, we consider this outside of the scope of SynthGD. Nonetheless, we hope to support it in the future.
\end{itemize}

\section{Limitations}
\label{sec:supp_limitations}
In addition to the failure cases and limitations discussed above, which focus mostly on specific failure modes of the pipeline, we also note some more general limitations of the current SynthGD pipeline. Data provenance and licensing are discussed separately in \cref{sec:supp_ethics}.

\begin{itemize}
  \item \textbf{Partial Image Objects.} While Crello contains the original image assets used in the design, our current pipeline is limited by the canvas of the generated image. In some cases, image assets are positioned outside the visible canvas, which can result in partial image objects in the reconstructed design. This is especially noticeable in designs that use large background images or images cropped to fit the design layout, and follows from the limitation of current image-to-layer decomposition models, which are unable to recover image content outside the visible canvas.
  \item \textbf{Limited Aspect Ratio and Resolution.} Current image generation models, in particular, GPT Image 2, are tied to certain aspect ratios. This limits the diversity of designs that can be generated, especially those requiring non-standard aspect ratios. While we can mitigate this limitation by using multiple aspect ratios during generation, it remains a constraint that affects the overall diversity of the SynthGD dataset. It might be possible to crop or pad the generated designs to fit a desired aspect ratio, but this can lead to information loss or distortion of the original design intent.
\end{itemize}

\section{Qualitative Results}
\label{sec:supp_qualitative}

\subsection{Curated Reconstruction Examples}
\begin{figure*}[p]
  \centering
  \includegraphics[width=\linewidth,height=0.92\textheight,keepaspectratio]{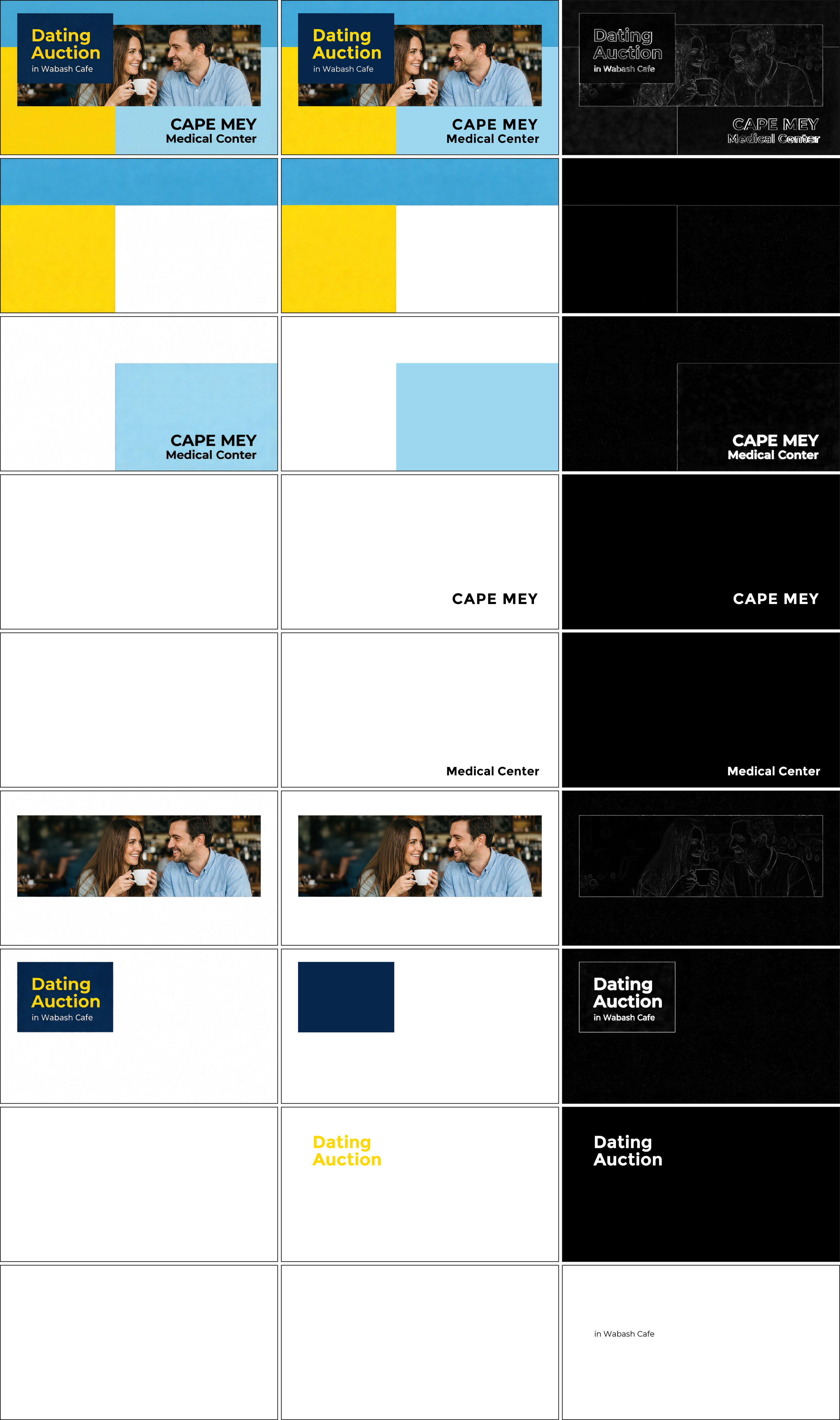}
  \caption{\textbf{Side-by-side layer-wise reconstruction example.} The figure compares the recovered content for each decomposed layer with the corresponding rendered reconstruction, illustrating how the final editable representation is assembled from layer-level elements.}
  \label{fig:supp_layer_recon_a}
\end{figure*}

\begin{figure*}[p]
  \centering
  \includegraphics[width=\linewidth,height=0.92\textheight,keepaspectratio]{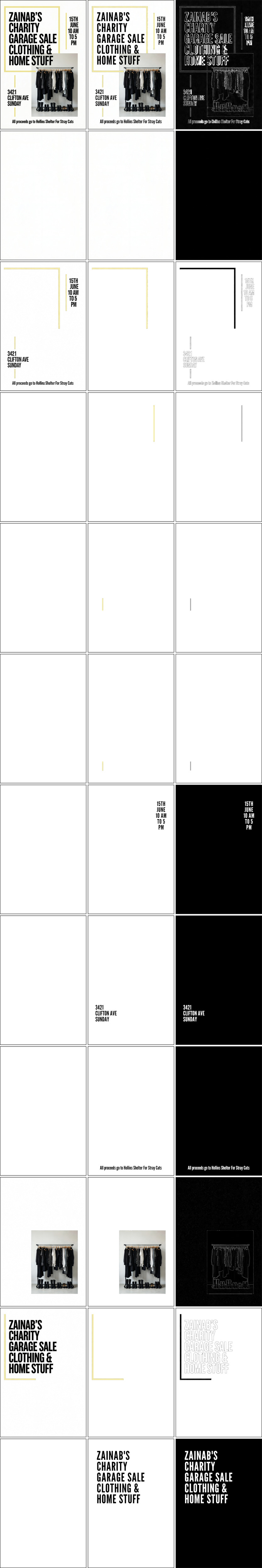}
  \caption{\textbf{Side-by-side layer-wise reconstruction example.} A second example showing the layer-wise comparison between decomposed source layers and their reconstructed renderings.}
  \label{fig:supp_layer_recon_b}
\end{figure*}

In \cref{fig:supp_layer_recon_a} and \cref{fig:supp_layer_recon_b}, we illustrate a side-by-side comparison of the reconstructed designs on a per-layer basis. On the right, we display the reconstruction error. The middle shows the reconstructed elements, where we start a new canvas for a new element.

\subsection{Multilingual Reconstructions}
\label{sec:supp_multilingual}

To probe whether the reconstruction pipeline can operate for languages other than English, we apply SynthGD to five generated designs in German, Spanish, Japanese, Ukrainian, and Chinese. These examples cover Latin and Cyrillic scripts as well as Japanese kanji/kana and Chinese characters. We use the language-specific PaddleOCR configuration for each design while keeping the remaining decomposition, font retrieval, fitting, and rendering pipeline unchanged.

\begin{figure*}[p]
  \centering
  \includegraphics[width=\linewidth]{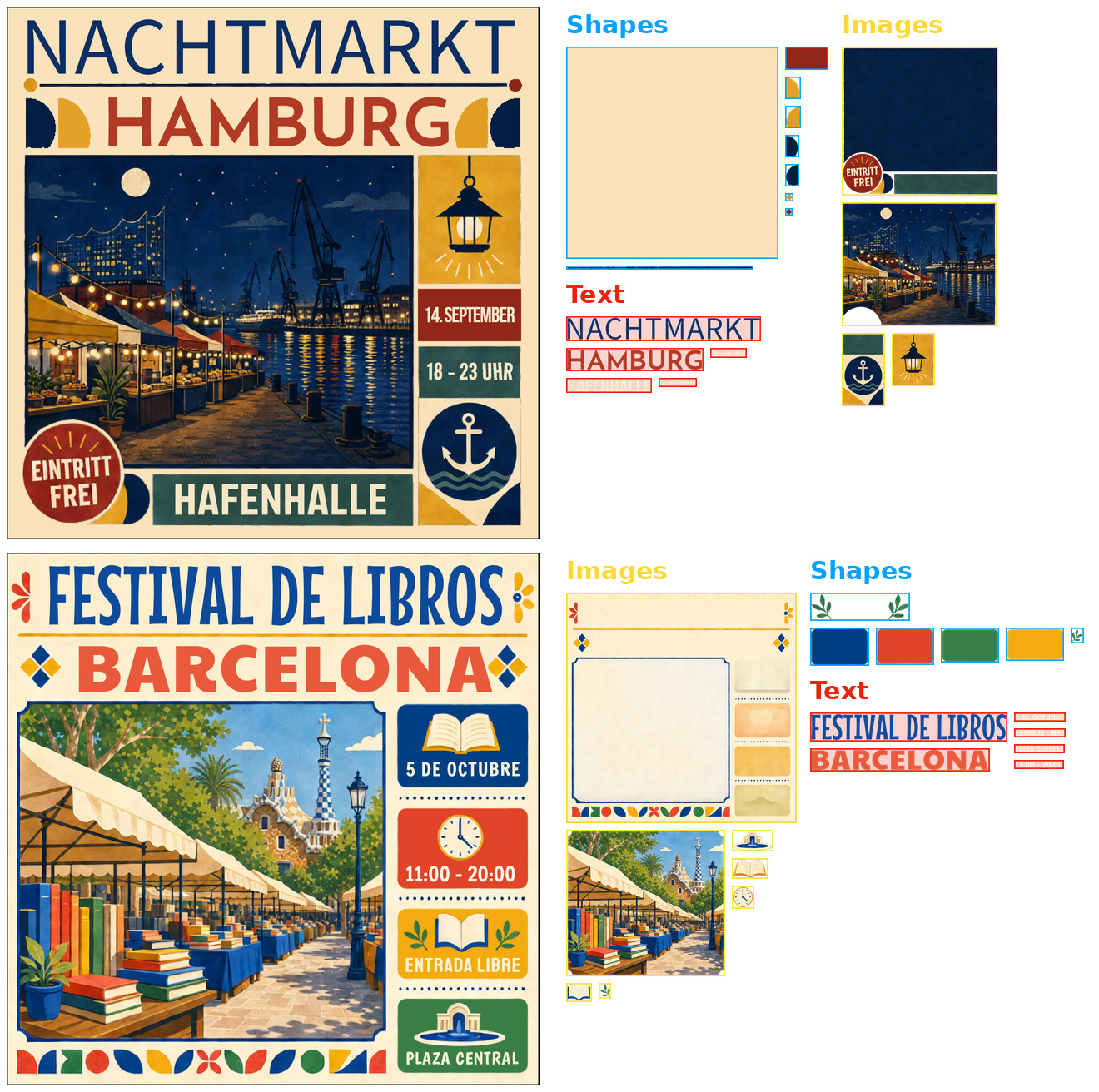}
  \caption{\textbf{Multilingual reconstruction examples.}
  German (top) and Spanish (bottom). For each design, the complete reconstructed render is shown on the left and its recovered shape, image, and text elements are shelf-packed by category on the right. Border colors match the regular qualitative examples: red denotes text, yellow denotes images, and blue denotes shapes.} \label{fig:supp_multilingual_g1}
\end{figure*}

\begin{figure*}[p]
  \centering
  \includegraphics[width=\linewidth]{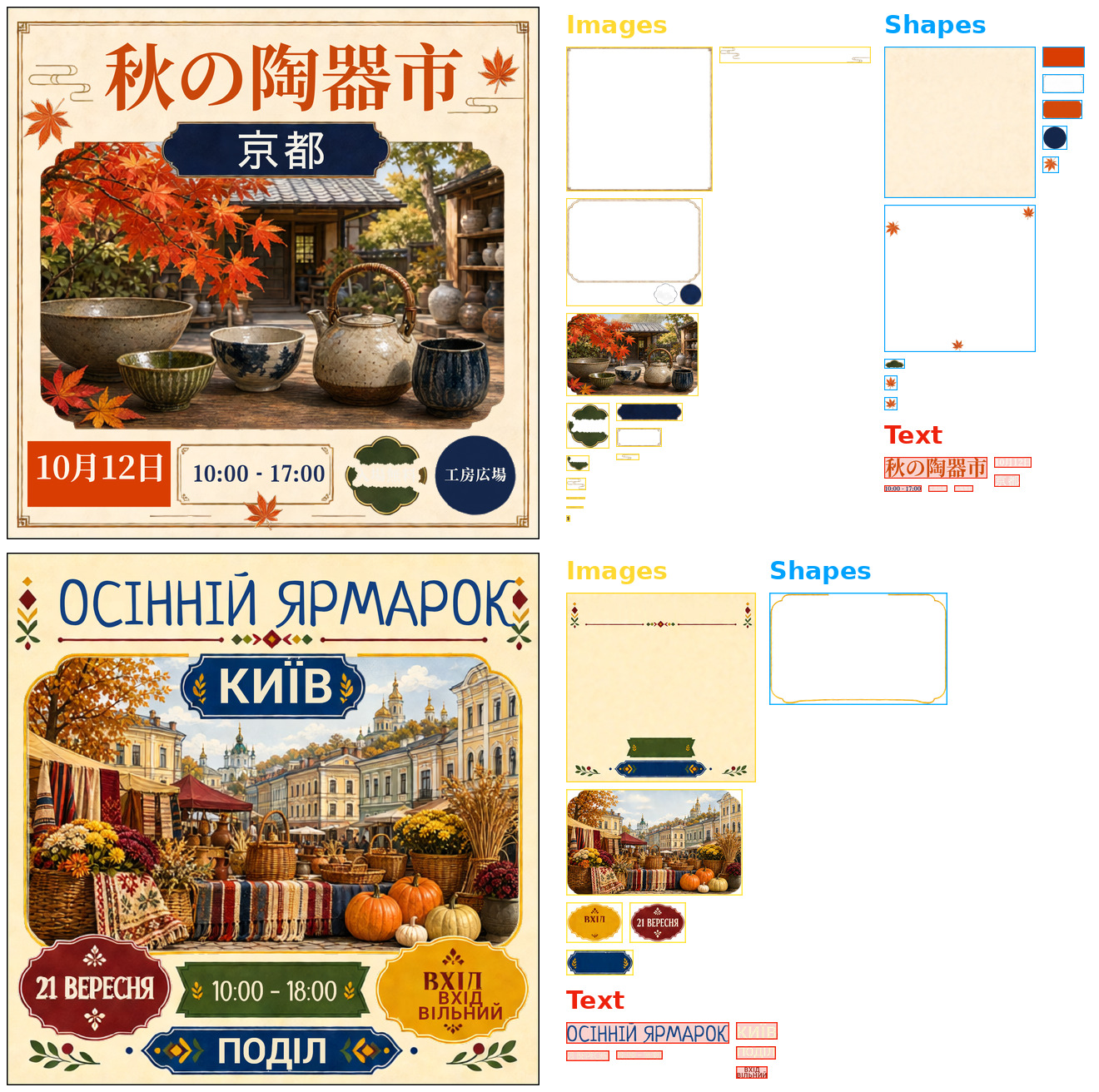}
  \caption{\textbf{Multilingual reconstruction examples.} Japanese (top) and Ukrainian (bottom). Visualization follows \cref{fig:supp_multilingual_g1}.}
  \label{fig:supp_multilingual_g2}
\end{figure*}

\begin{figure*}[p]
  \centering
  \includegraphics[width=\linewidth]{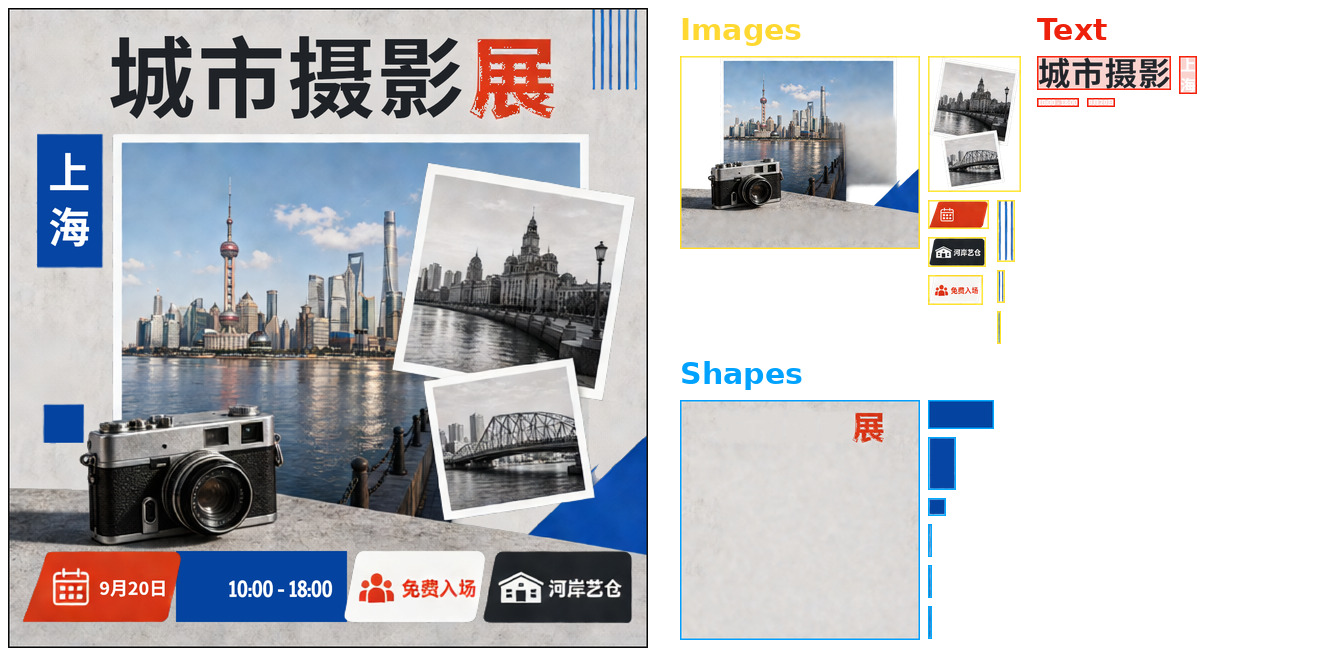}
  \caption{\textbf{Multilingual reconstruction examples.} Chinese. Visualization follows \cref{fig:supp_multilingual_g1}.} \label{fig:supp_multilingual_g3}
\end{figure*}

Across the five designs, all 27 detected text elements yield a valid fitted render. The mean font-fitting score is $0.709$, the mean full-image RGB $L_1$ error is $16.30$, and the mean $\alpha$-IoU (\cref{sec:supp_recon_metrics}) is $0.924$. The reconstructed text masks in this set contain neither pairwise text overlap nor text outside the canvas. \crefrange{fig:supp_multilingual_g1}{fig:supp_multilingual_g3} show the complete reconstructed render beside its recovered elements. The examples demonstrate that the current pipeline can preserve multilingual text and layout across several scripts.

\subsection{Random Samples from SynthCrello}
\begin{figure*}[t]
  \centering
  \includegraphics[width=\linewidth]{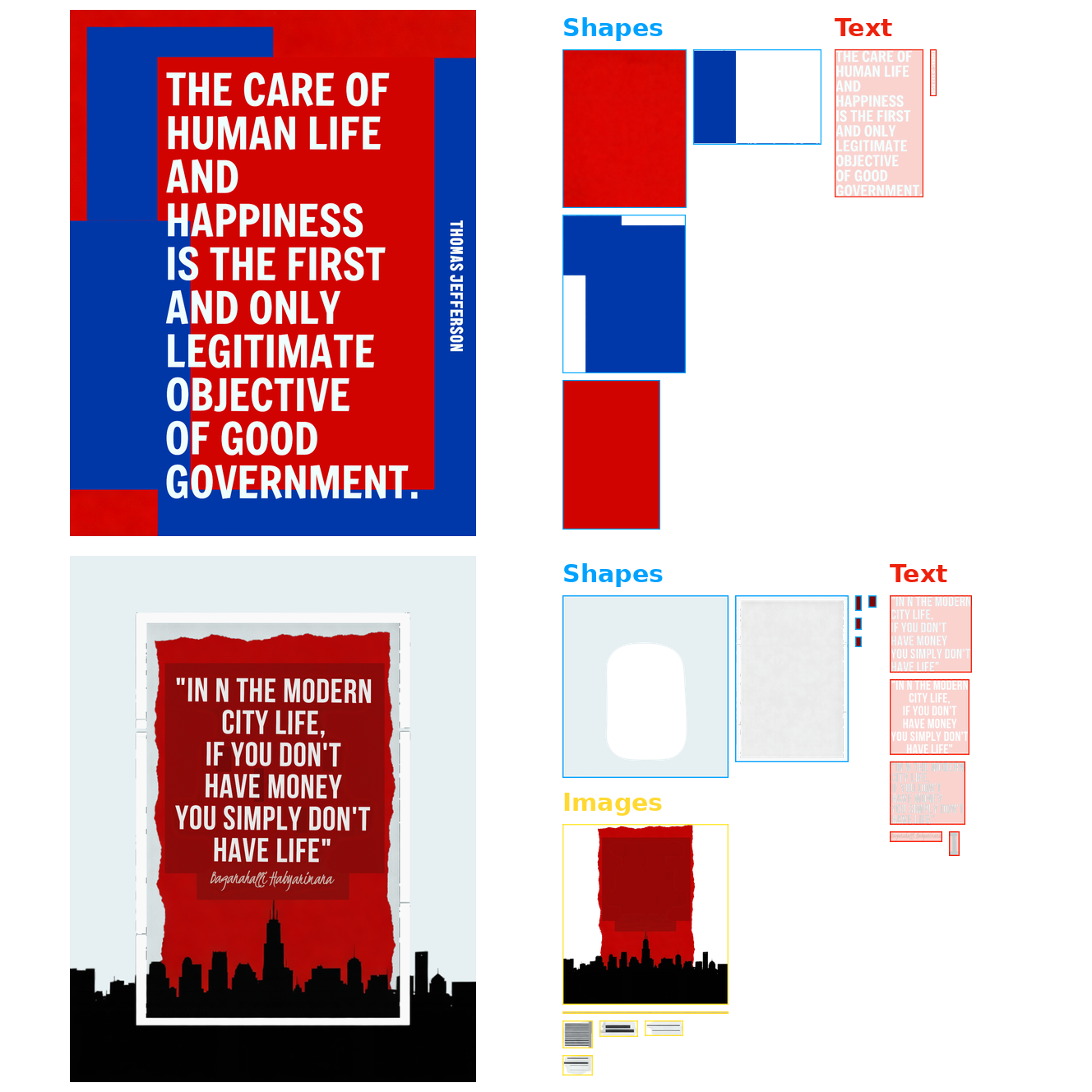}
  \caption{\textbf{Random qualitative examples from SynthCrello (long-description), 1/10.} The first two of twenty designs sampled uniformly at random from the long-description SynthCrello reconstructions. For each design, the re-rendered composite is shown on the left and the per-element decomposition (text in red, images in yellow and shapes in blue) is shelf-packed on the right.}
  \label{fig:supp_qual_crello_long_g1}
\end{figure*}

\begin{figure*}[t]
  \centering
  \includegraphics[width=\linewidth]{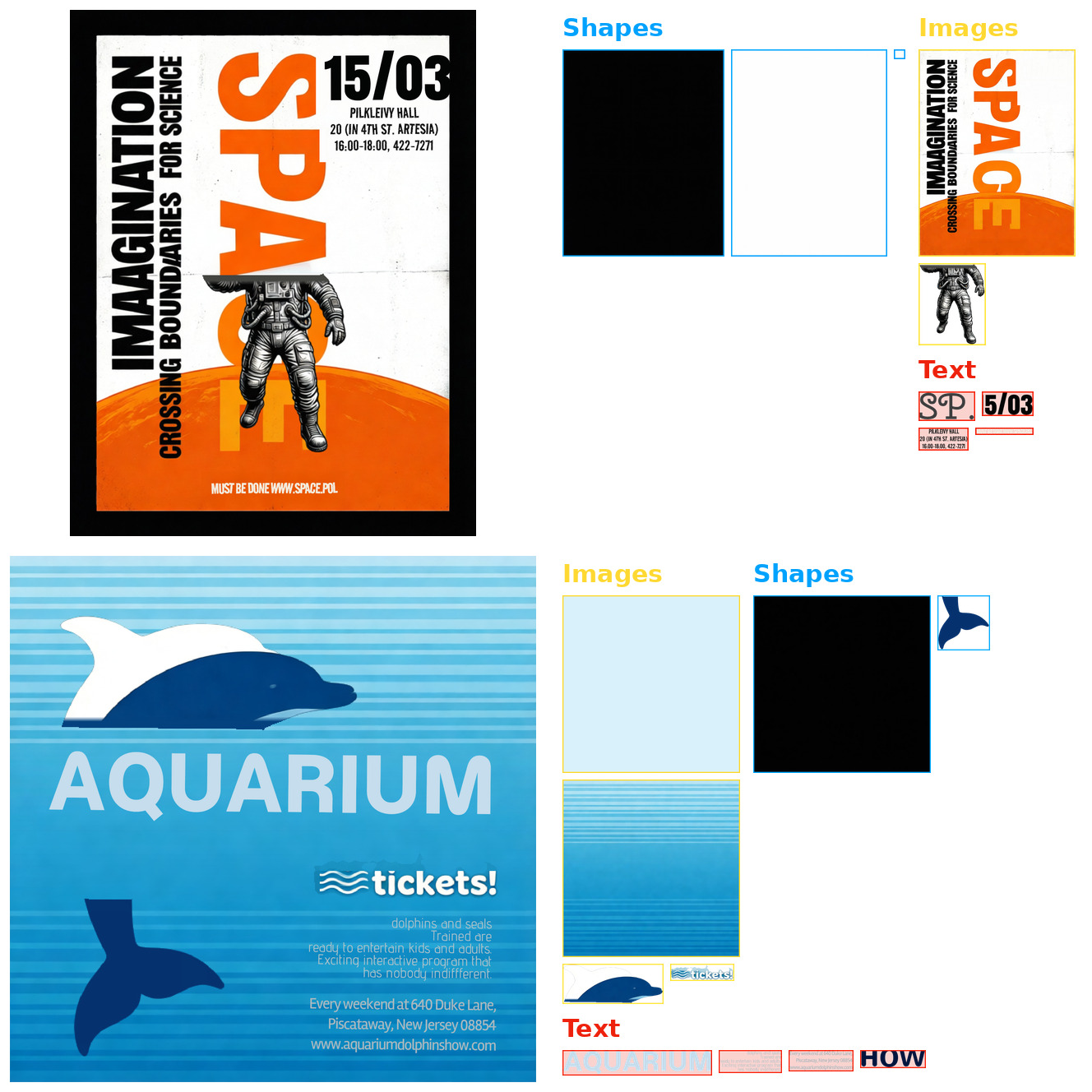}
  \caption{\textbf{Random qualitative examples from SynthCrello (long-description), 2/10.} Continuation of \cref{fig:supp_qual_crello_long_g1}.}
  \label{fig:supp_qual_crello_long_g2}
\end{figure*}

\begin{figure*}[t]
  \centering
  \includegraphics[width=\linewidth]{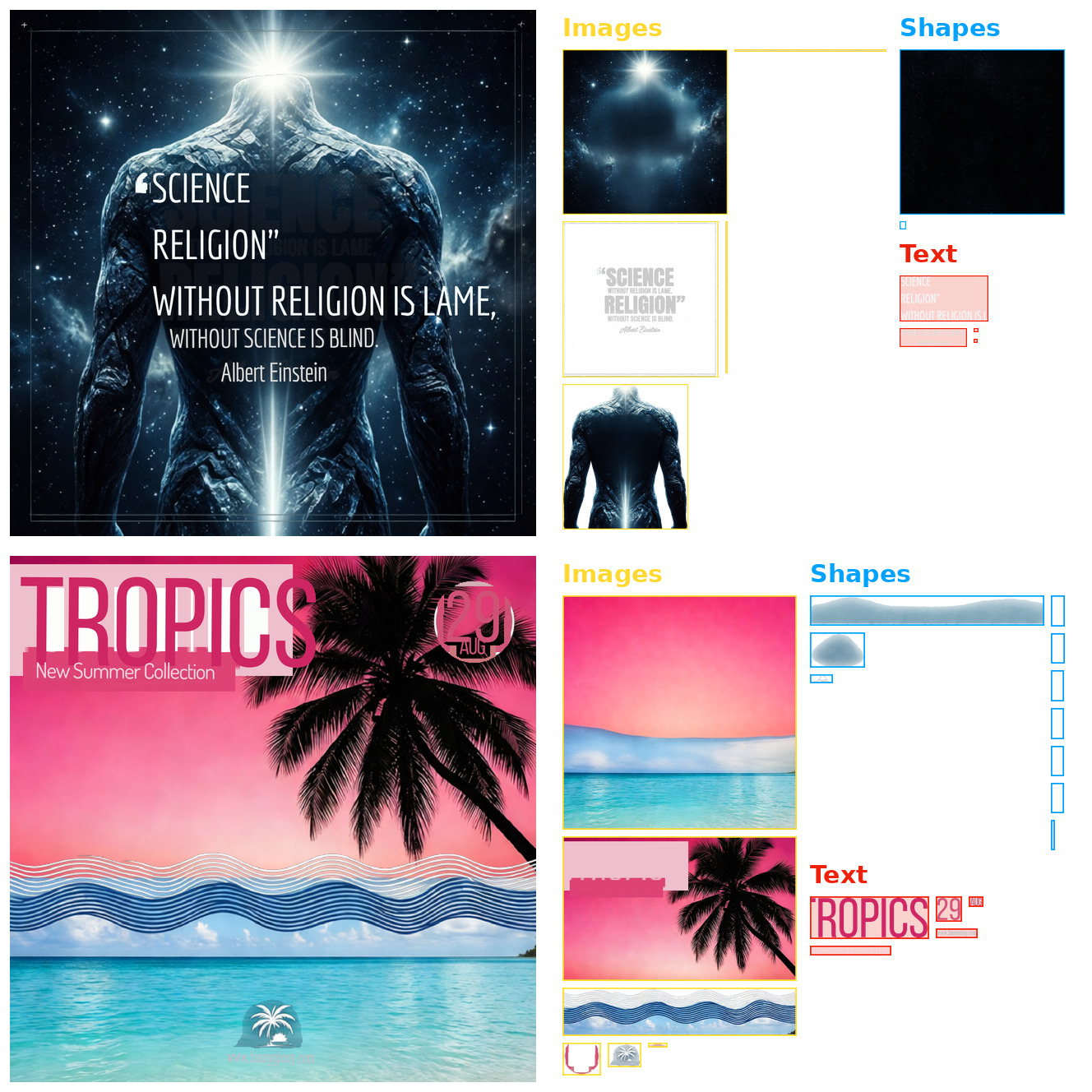}
  \caption{\textbf{Random qualitative examples from SynthCrello (long-description), 3/10.} Continuation of \cref{fig:supp_qual_crello_long_g1}.}
  \label{fig:supp_qual_crello_long_g3}
\end{figure*}

\begin{figure*}[t]
  \centering
  \includegraphics[width=\linewidth]{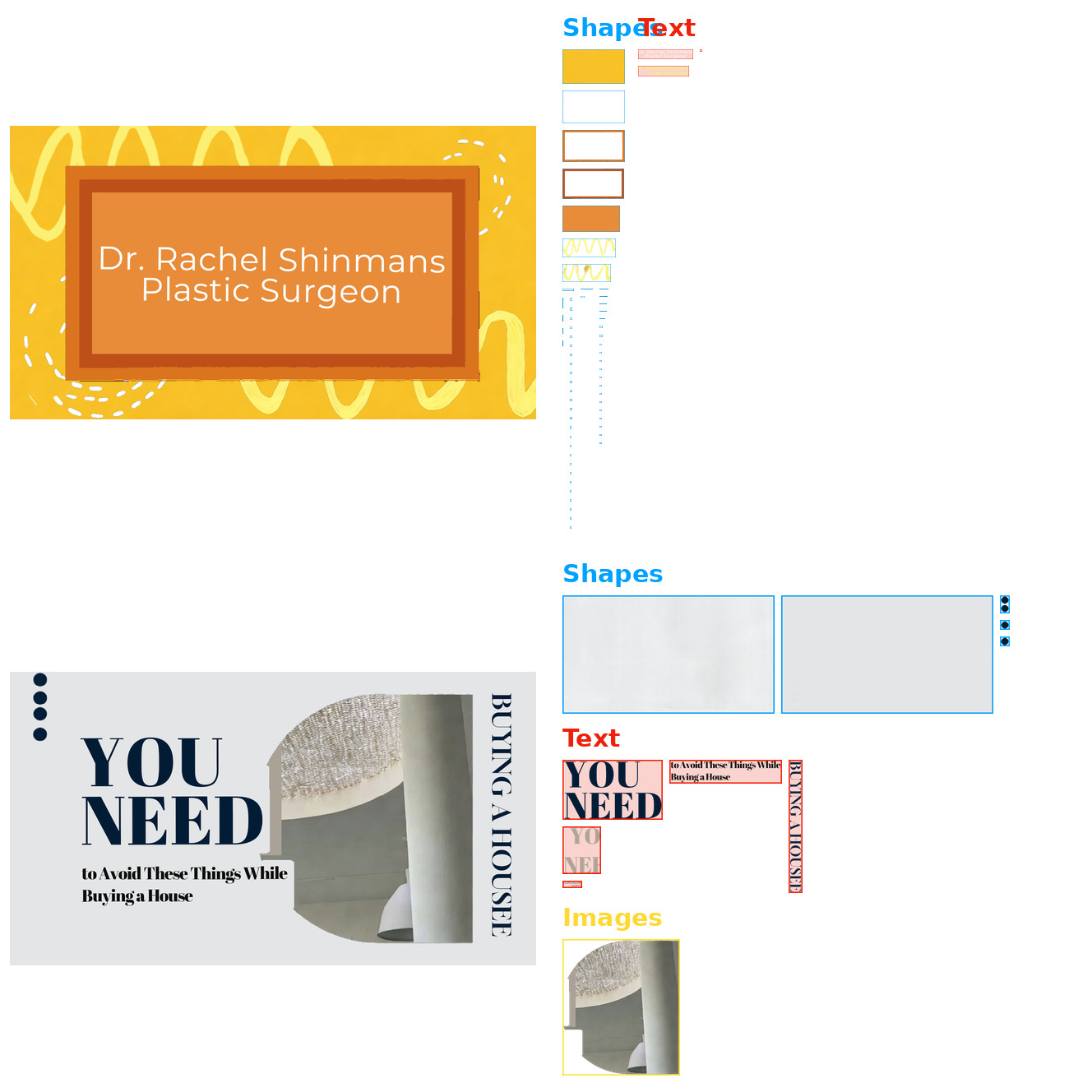}
  \caption{\textbf{Random qualitative examples from SynthCrello (long-description), 4/10.} Continuation of \cref{fig:supp_qual_crello_long_g1}.}
  \label{fig:supp_qual_crello_long_g4}
\end{figure*}

\begin{figure*}[t]
  \centering
  \includegraphics[width=\linewidth]{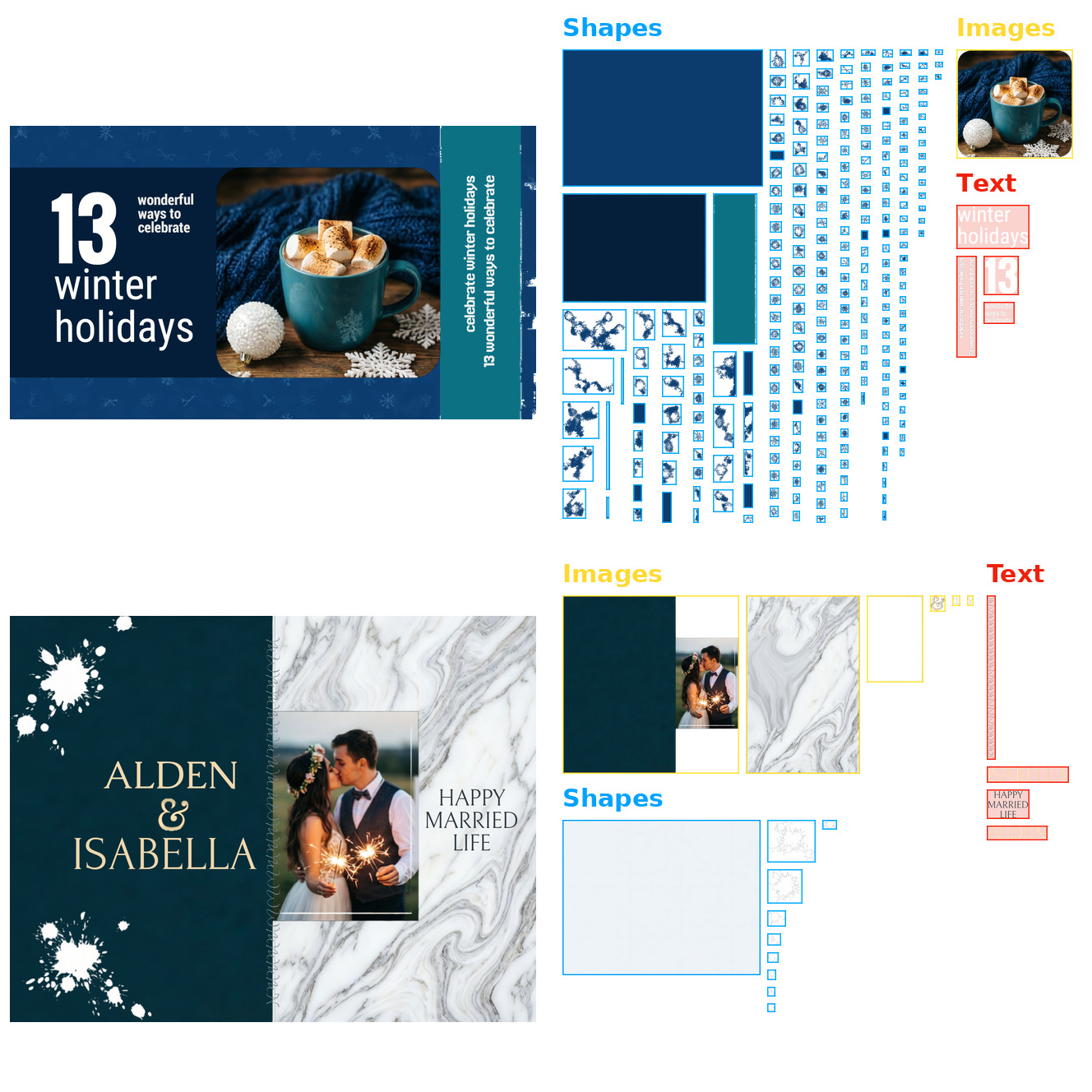}
  \caption{\textbf{Random qualitative examples from SynthCrello (long-description), 5/10.} Continuation of \cref{fig:supp_qual_crello_long_g1}.}
  \label{fig:supp_qual_crello_long_g5}
\end{figure*}

\begin{figure*}[t]
  \centering
  \includegraphics[width=\linewidth]{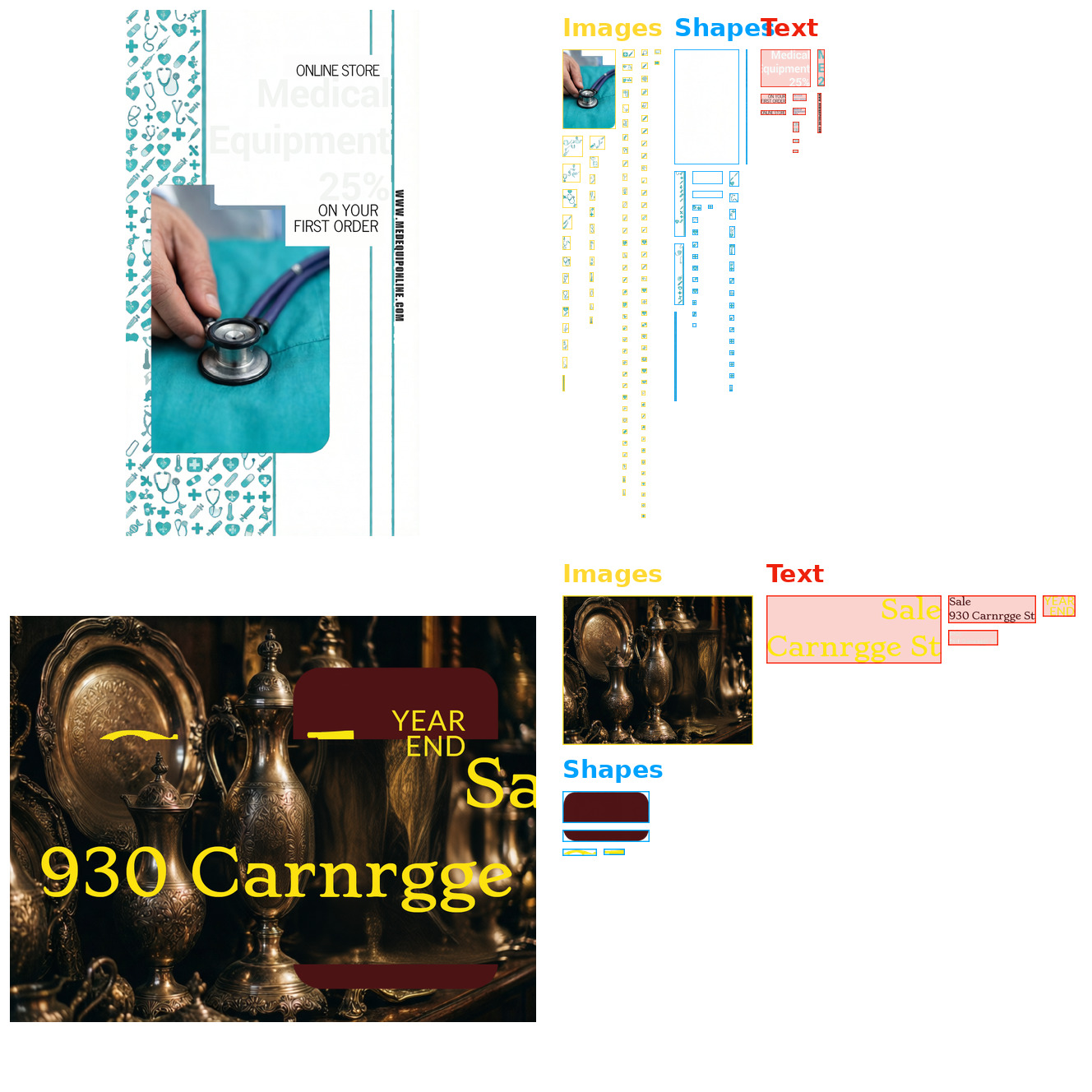}
  \caption{\textbf{Random qualitative examples from SynthCrello (long-description), 6/10.} Continuation of \cref{fig:supp_qual_crello_long_g1}.}
  \label{fig:supp_qual_crello_long_g6}
\end{figure*}

\begin{figure*}[t]
  \centering
  \includegraphics[width=\linewidth]{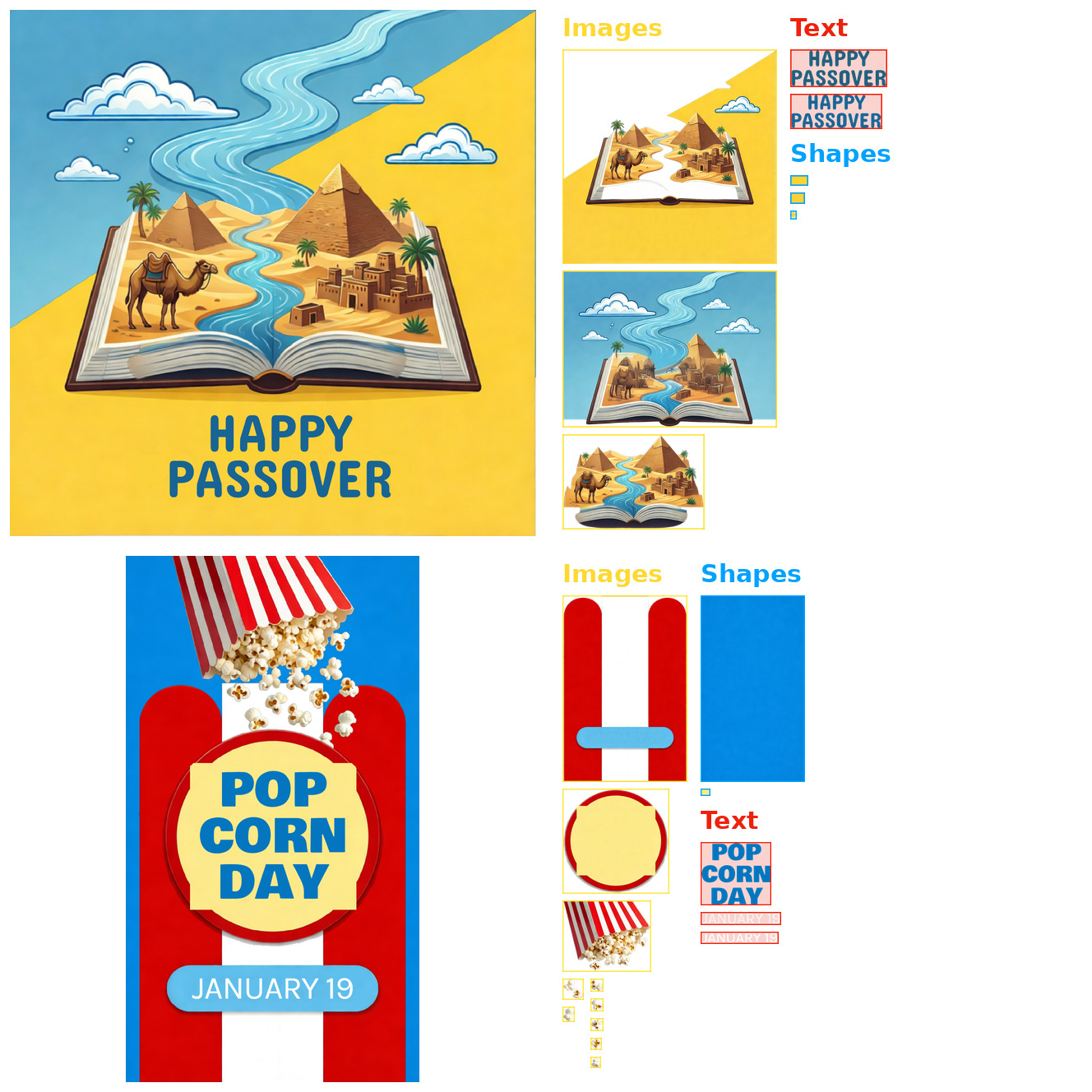}
  \caption{\textbf{Random qualitative examples from SynthCrello (long-description), 7/10.} Continuation of \cref{fig:supp_qual_crello_long_g1}.}
  \label{fig:supp_qual_crello_long_g7}
\end{figure*}

\begin{figure*}[t]
  \centering
  \includegraphics[width=\linewidth]{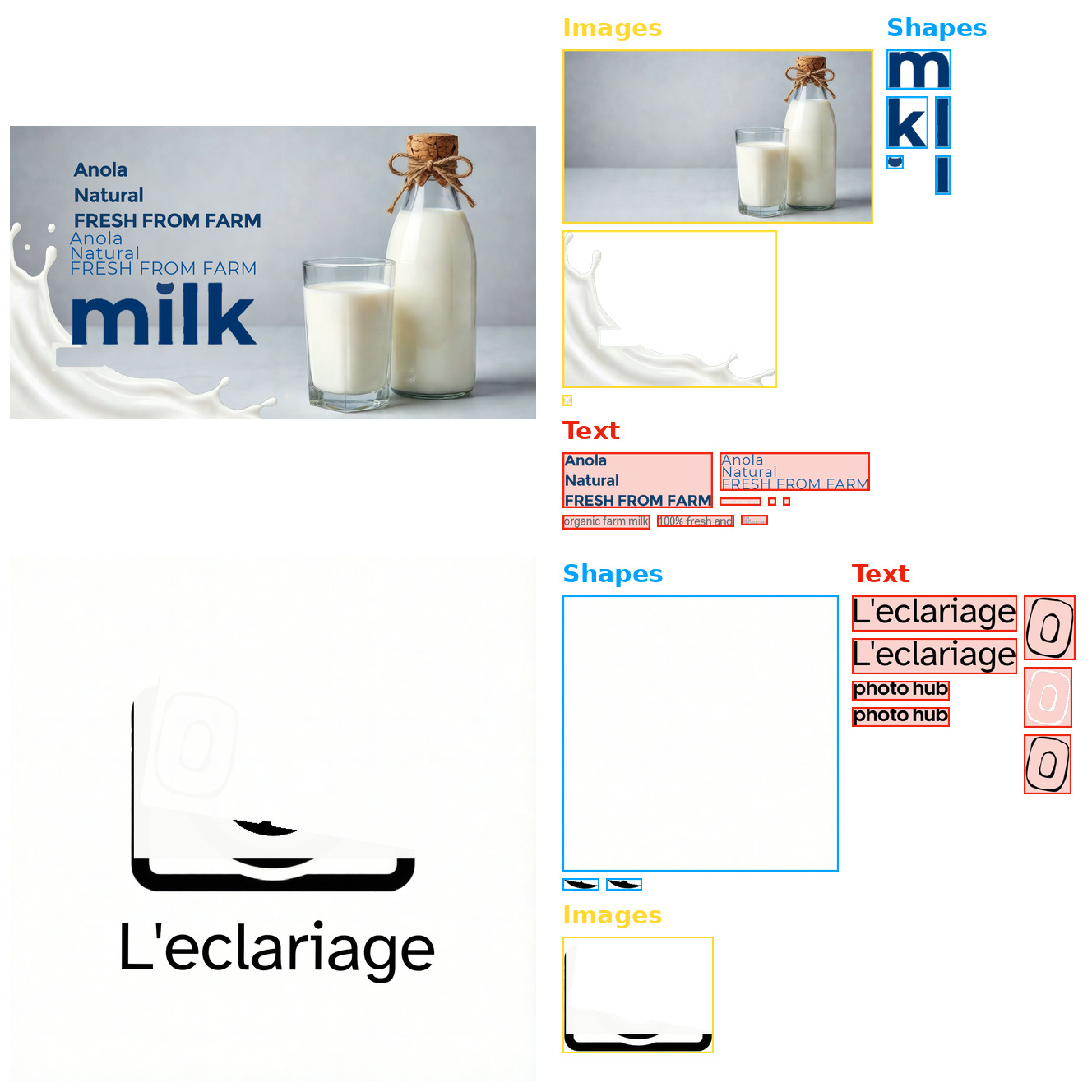}
  \caption{\textbf{Random qualitative examples from SynthCrello (long-description), 8/10.} Continuation of \cref{fig:supp_qual_crello_long_g1}.}
  \label{fig:supp_qual_crello_long_g8}
\end{figure*}

\begin{figure*}[t]
  \centering
  \includegraphics[width=\linewidth]{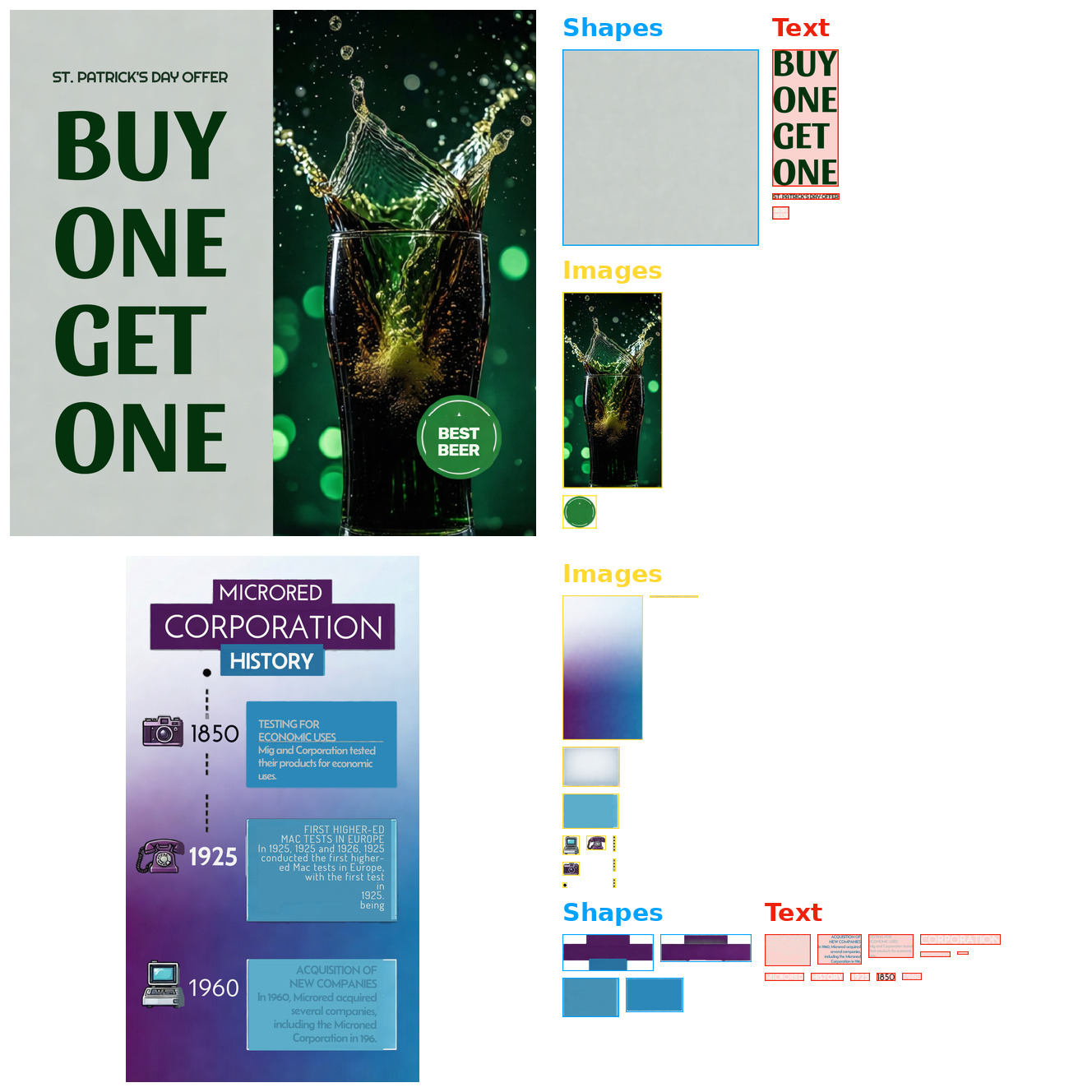}
  \caption{\textbf{Random qualitative examples from SynthCrello (long-description), 9/10.} Continuation of \cref{fig:supp_qual_crello_long_g1}.}
  \label{fig:supp_qual_crello_long_g9}
\end{figure*}

\begin{figure*}[t]
  \centering
  \includegraphics[width=\linewidth]{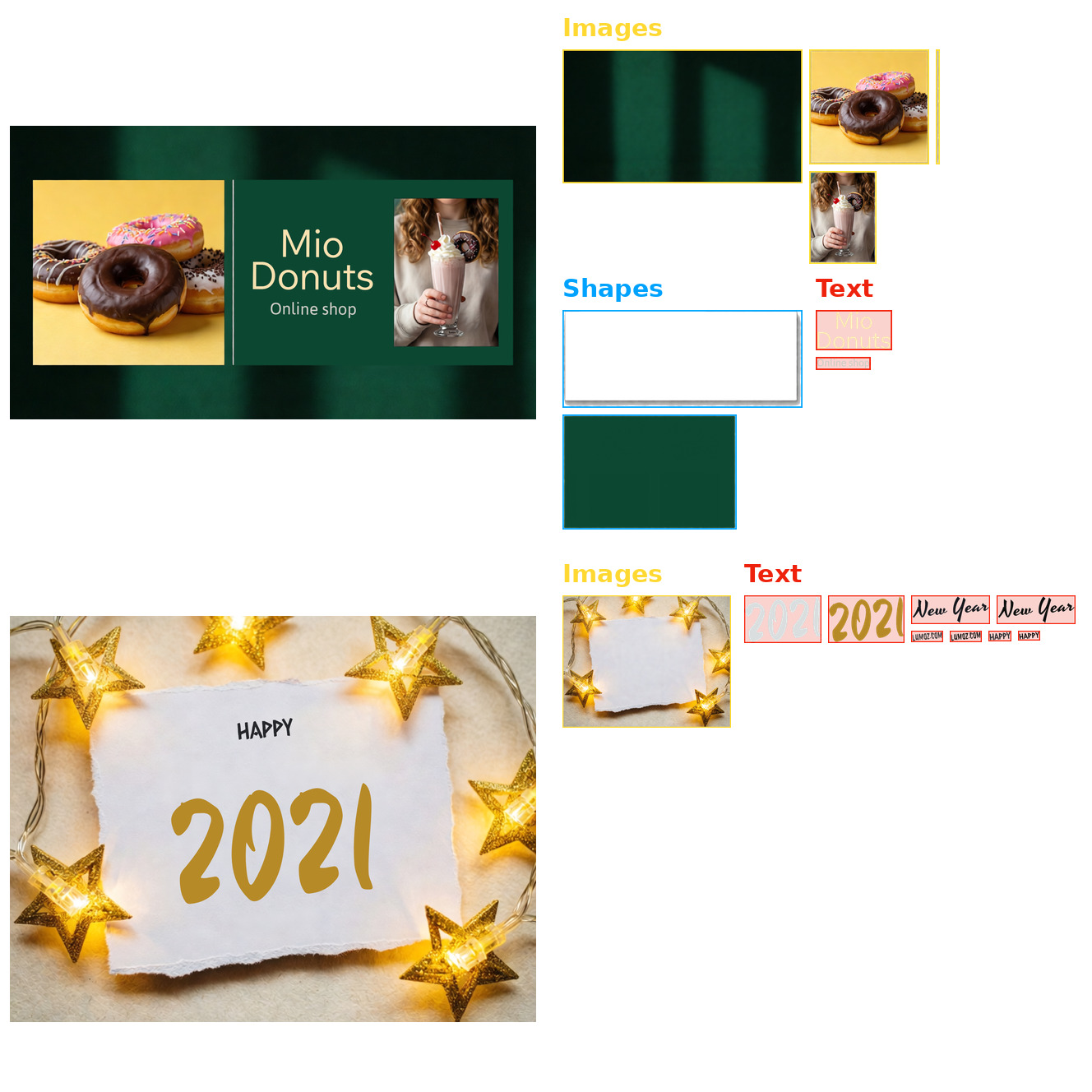}
  \caption{\textbf{Random qualitative examples from SynthCrello (long-description), 10/10.} Continuation of \cref{fig:supp_qual_crello_long_g1}.}
  \label{fig:supp_qual_crello_long_g10}
\end{figure*}

To illustrate the breadth of reconstructions produced by the pipeline without cherry-picking, we show 20 designs sampled uniformly at random from the SynthCrello long-description subset in \Cref{fig:supp_qual_crello_long_g1,fig:supp_qual_crello_long_g2,fig:supp_qual_crello_long_g3,fig:supp_qual_crello_long_g4,fig:supp_qual_crello_long_g5,fig:supp_qual_crello_long_g6,fig:supp_qual_crello_long_g7,fig:supp_qual_crello_long_g8,fig:supp_qual_crello_long_g9,fig:supp_qual_crello_long_g10}. For each design we display the re-rendered composite on the left and the per-element decomposition (text in red, images in yellow and shape elements in blue) shelf-packed on the right.

\subsection{Random Samples from SynthWiki}
\begin{figure*}[t]
  \centering
  \includegraphics[width=\linewidth]{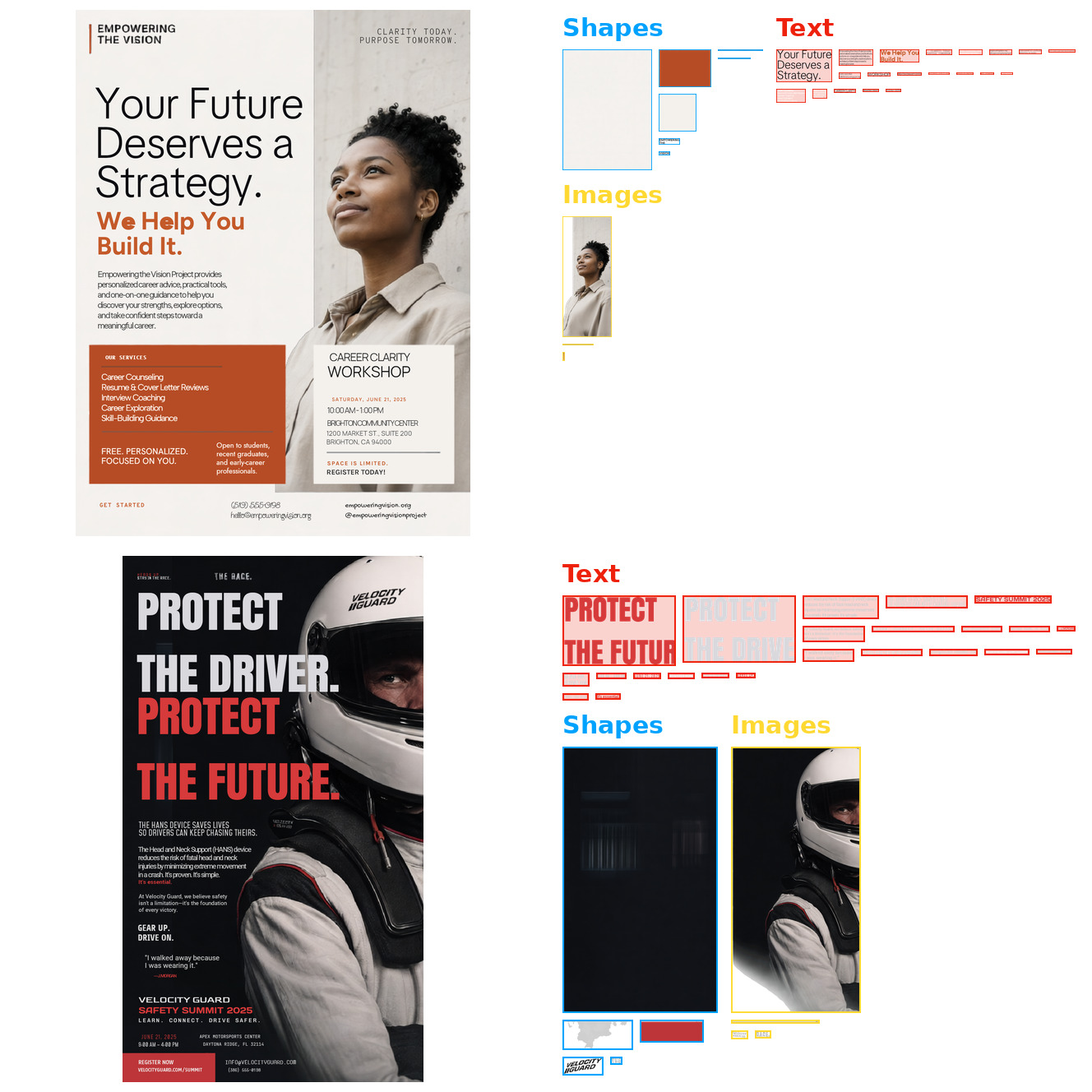}
  \caption{\textbf{Random qualitative examples from SynthWiki (GPT Image 2, flat-design), 1/10.} The first two of twenty designs sampled uniformly at random from the SynthWiki flat-design reconstructions. For each design, the re-rendered composite is shown on the left and the per-element decomposition (text in red, images in yellow and shapes in blue) is shelf-packed on the right.}
  \label{fig:supp_qual_chatgpt_g1}
\end{figure*}

\begin{figure*}[t]
  \centering
  \includegraphics[width=\linewidth]{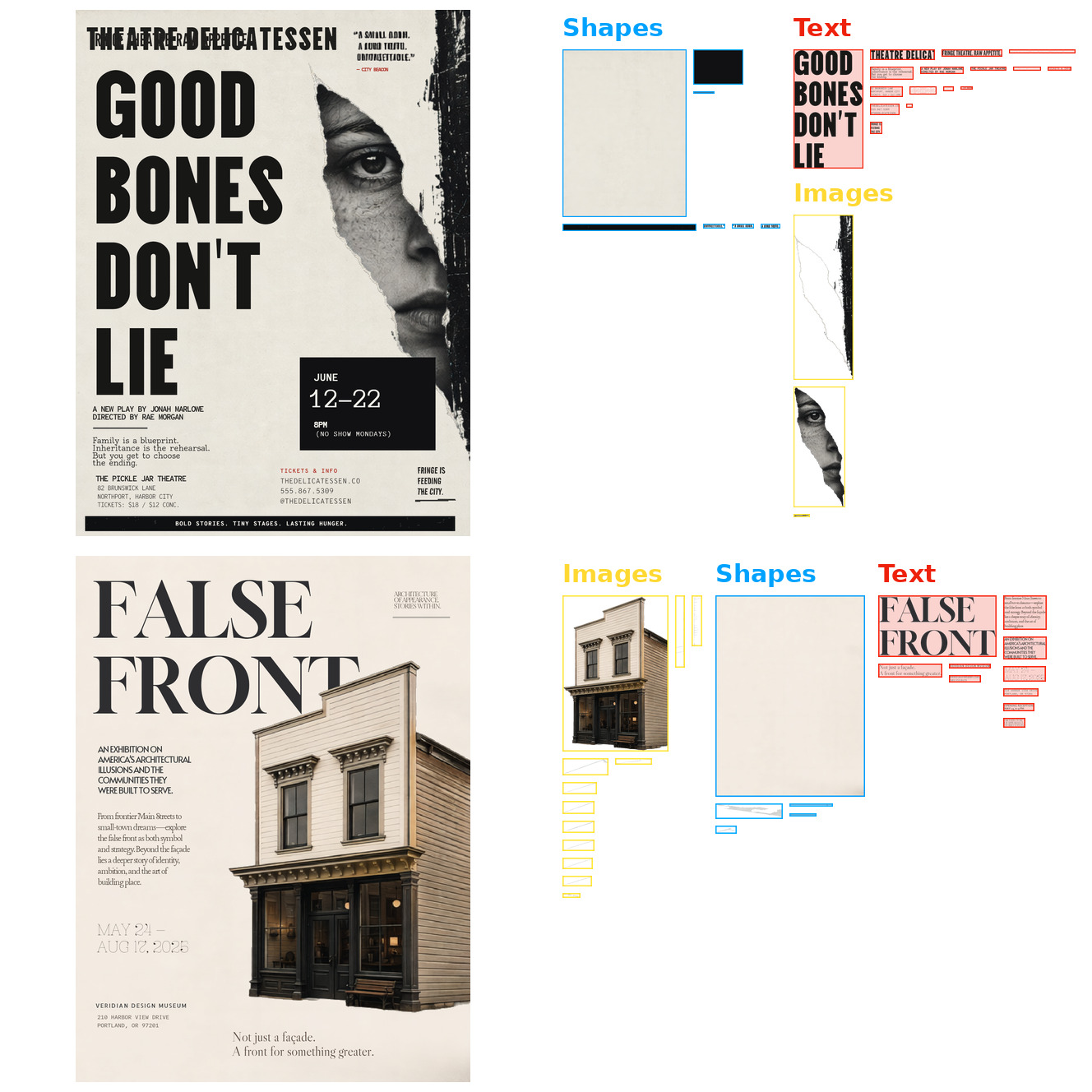}
  \caption{\textbf{Random qualitative examples from SynthWiki (GPT Image 2, flat-design), 2/10.} Continuation of \cref{fig:supp_qual_chatgpt_g1}.}
  \label{fig:supp_qual_chatgpt_g2}
\end{figure*}

\begin{figure*}[t]
  \centering
  \includegraphics[width=\linewidth]{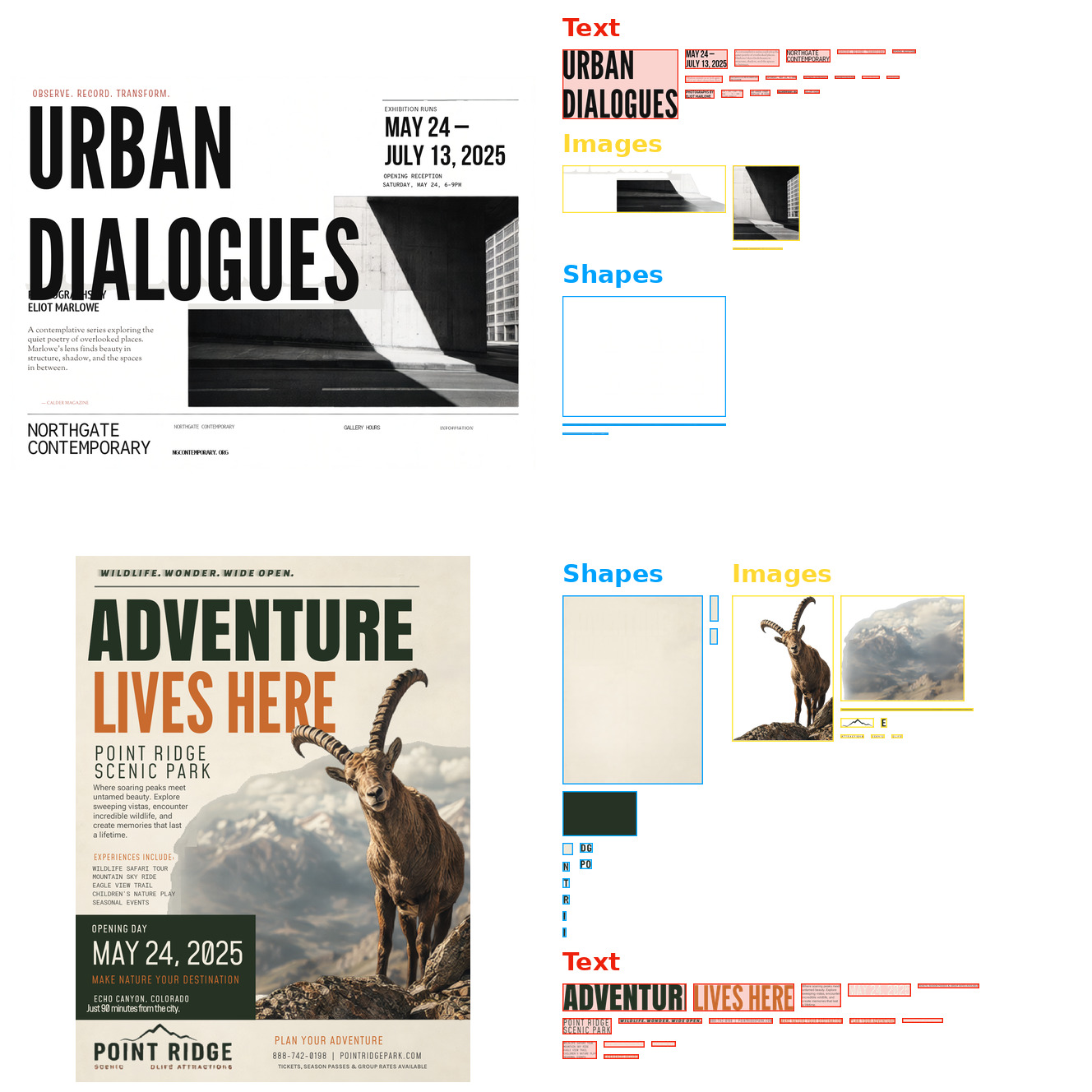}
  \caption{\textbf{Random qualitative examples from SynthWiki (GPT Image 2, flat-design), 3/10.} Continuation of \cref{fig:supp_qual_chatgpt_g1}.}
  \label{fig:supp_qual_chatgpt_g3}
\end{figure*}

\begin{figure*}[t]
  \centering
  \includegraphics[width=\linewidth]{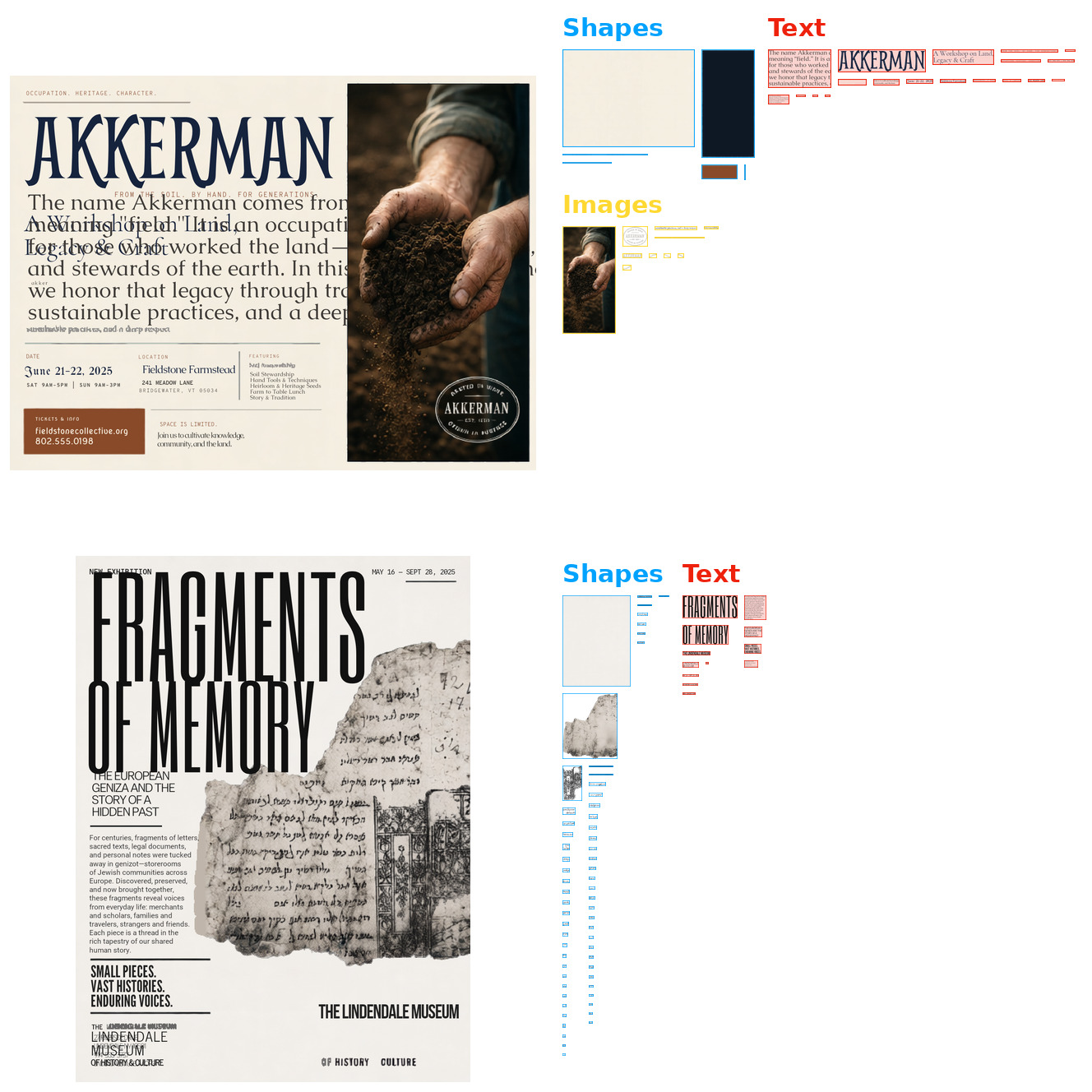}
  \caption{\textbf{Random qualitative examples from SynthWiki (GPT Image 2, flat-design), 4/10.} Continuation of \cref{fig:supp_qual_chatgpt_g1}.}
  \label{fig:supp_qual_chatgpt_g4}
\end{figure*}

\begin{figure*}[t]
  \centering
  \includegraphics[width=\linewidth]{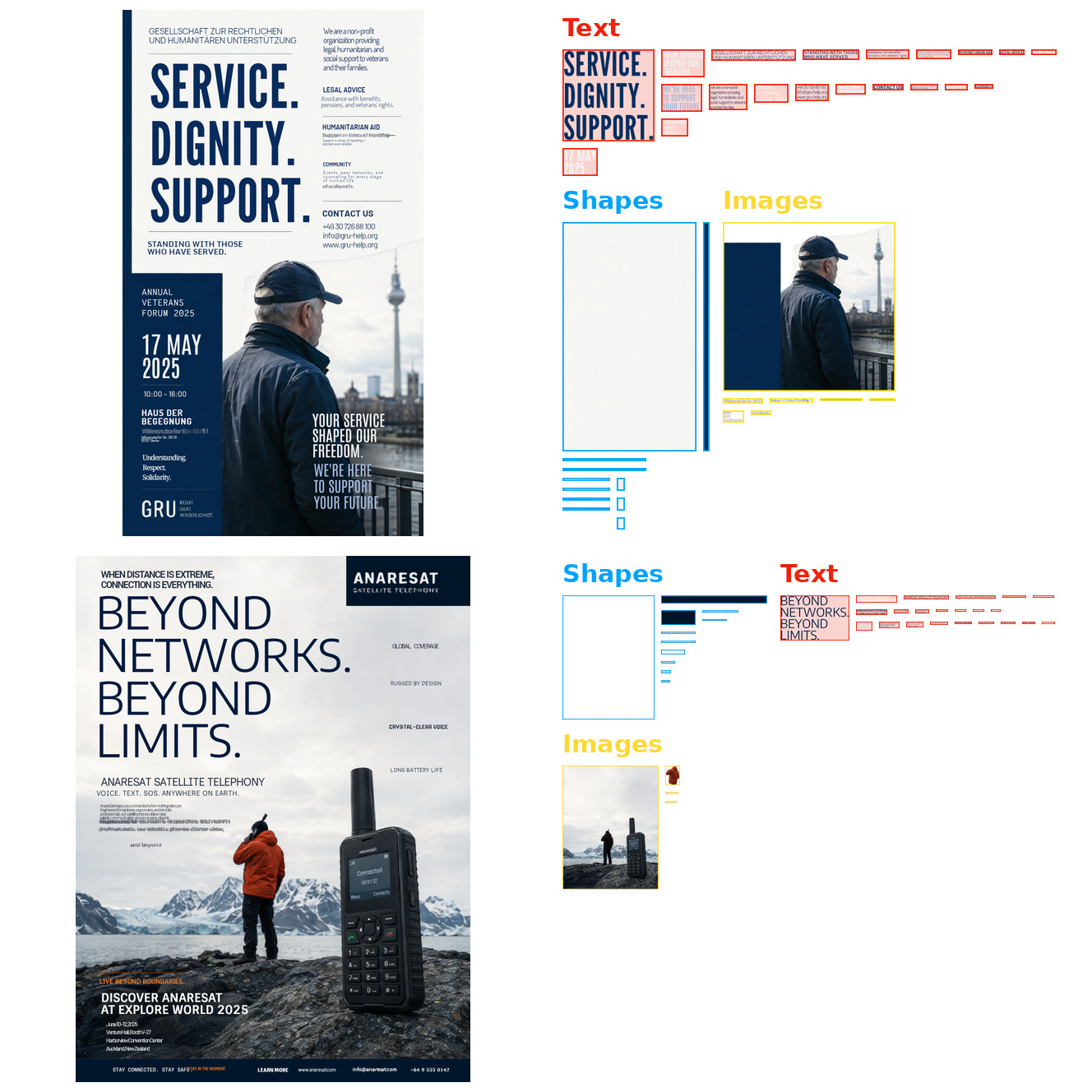}
  \caption{\textbf{Random qualitative examples from SynthWiki (GPT Image 2, flat-design), 5/10.} Continuation of \cref{fig:supp_qual_chatgpt_g1}.}
  \label{fig:supp_qual_chatgpt_g5}
\end{figure*}

\begin{figure*}[t]
  \centering
  \includegraphics[width=\linewidth]{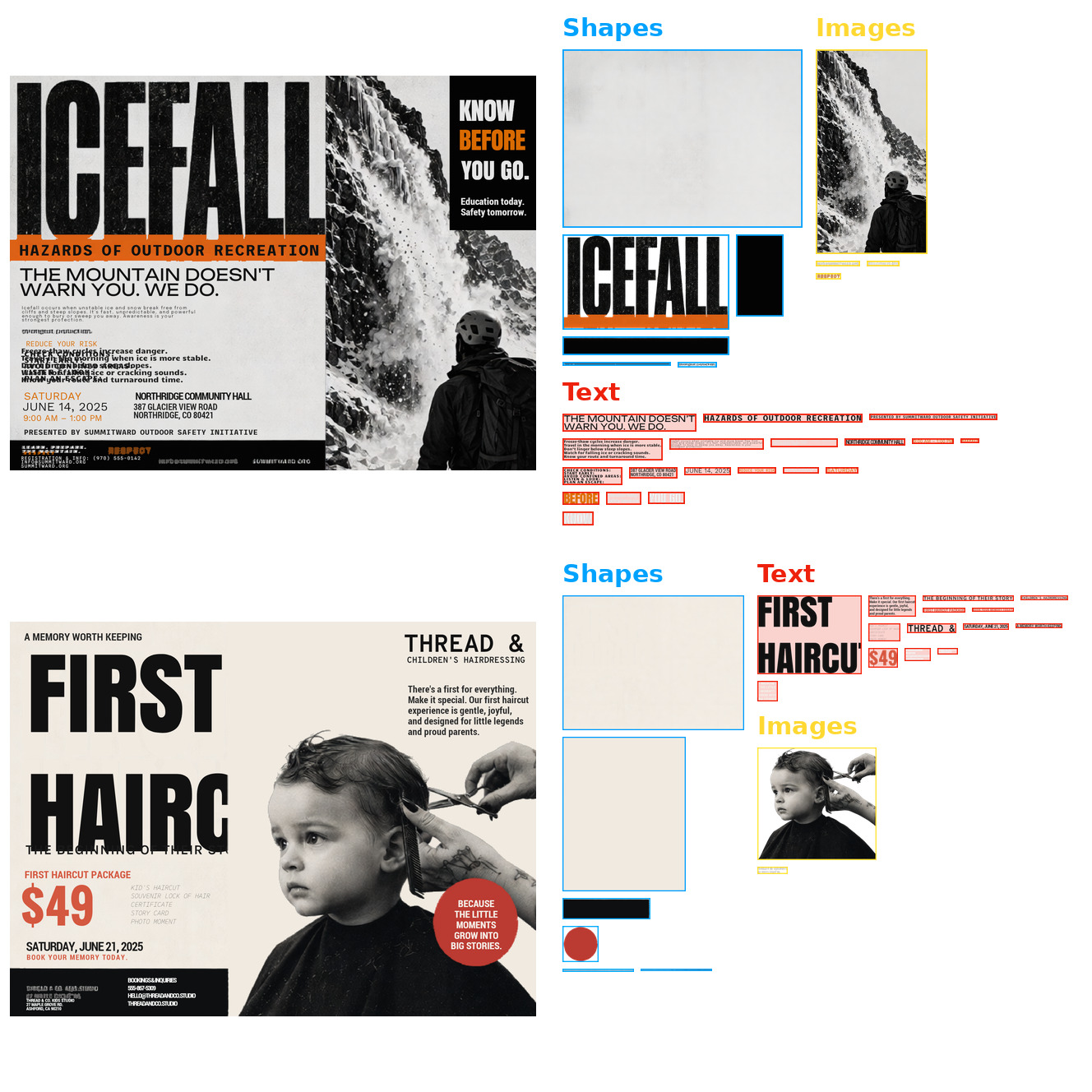}
  \caption{\textbf{Random qualitative examples from SynthWiki (GPT Image 2, flat-design), 6/10.} Continuation of \cref{fig:supp_qual_chatgpt_g1}.}
  \label{fig:supp_qual_chatgpt_g6}
\end{figure*}

\begin{figure*}[t]
  \centering
  \includegraphics[width=\linewidth]{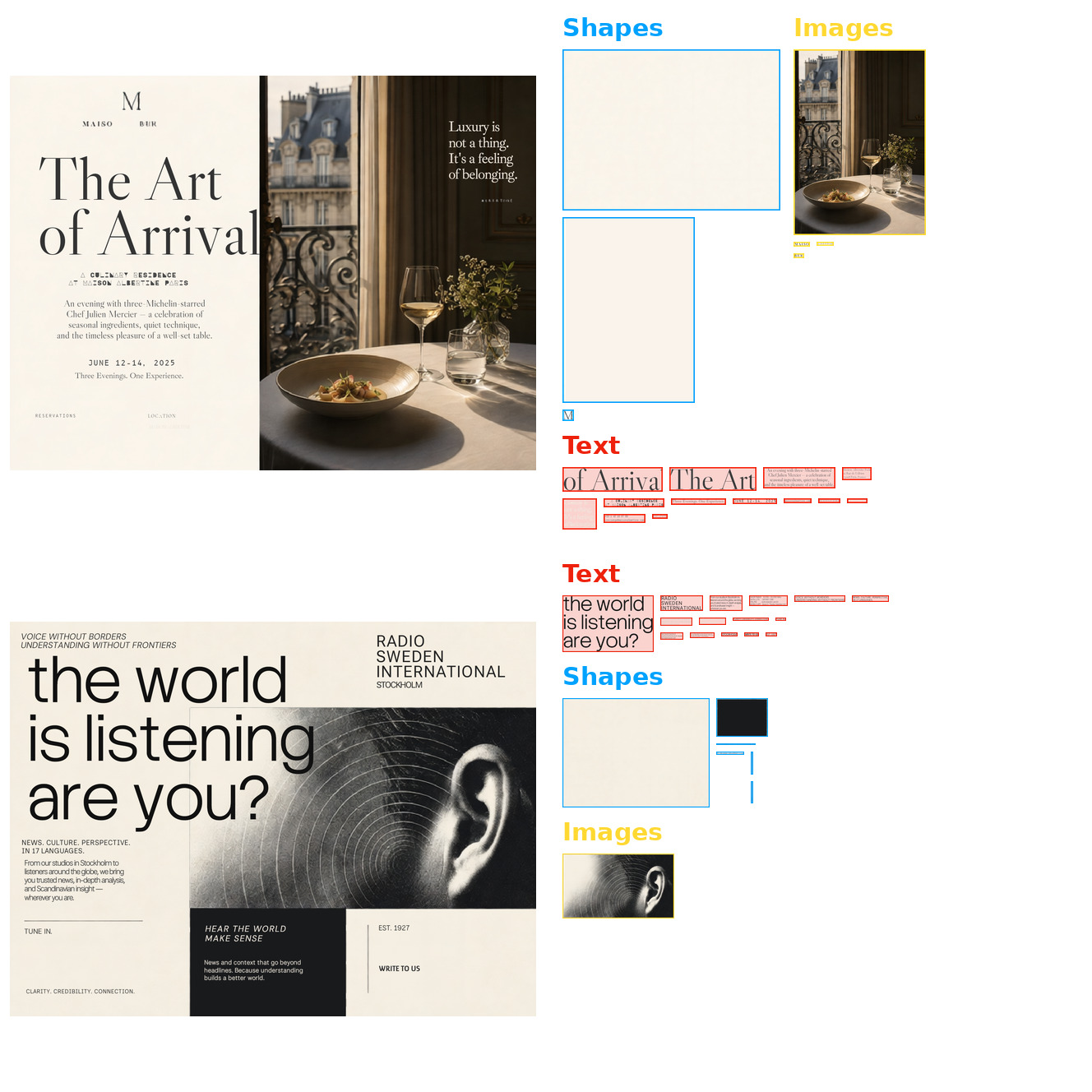}
  \caption{\textbf{Random qualitative examples from SynthWiki (GPT Image 2, flat-design), 7/10.} Continuation of \cref{fig:supp_qual_chatgpt_g1}.}
  \label{fig:supp_qual_chatgpt_g7}
\end{figure*}

\begin{figure*}[t]
  \centering
  \includegraphics[width=\linewidth]{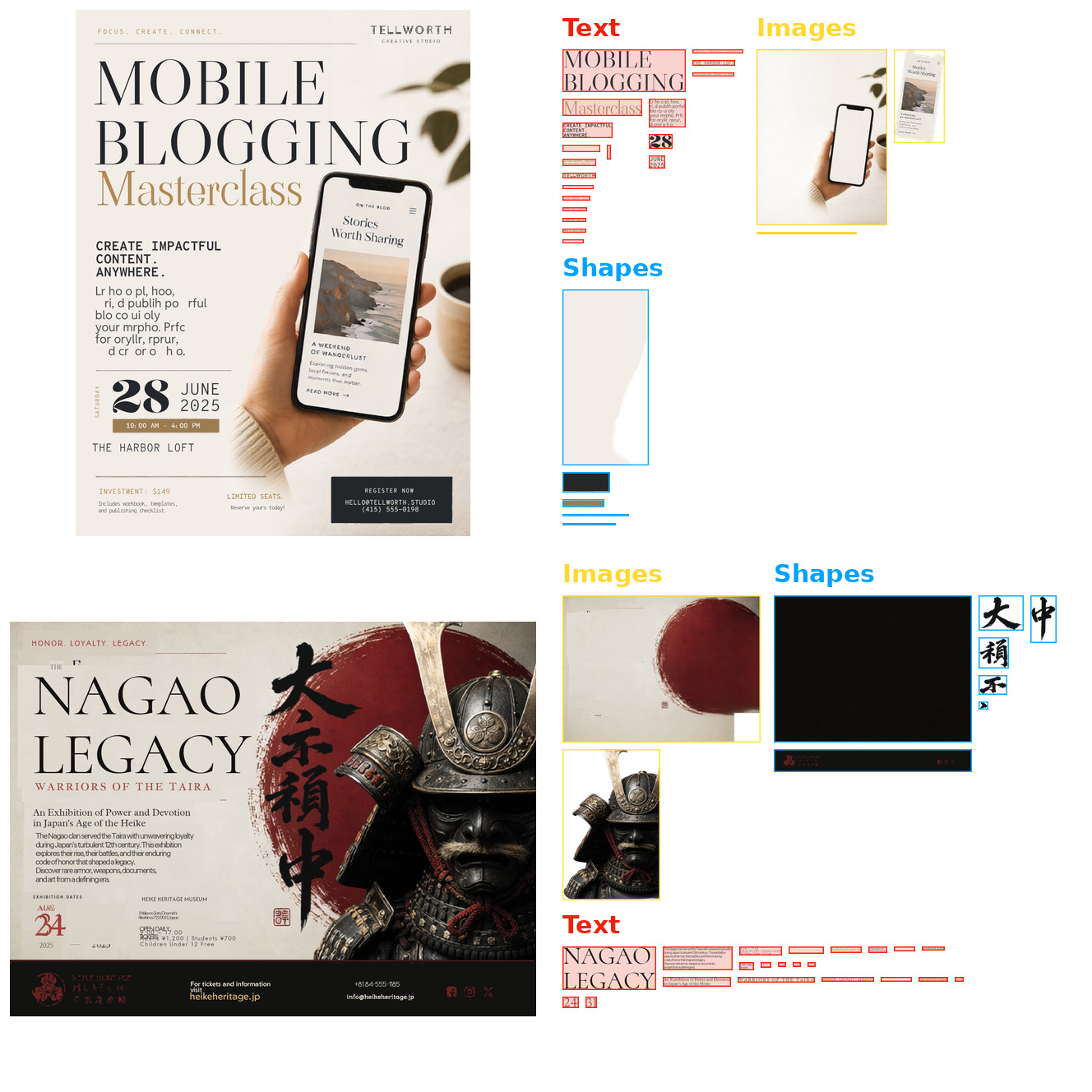}
  \caption{\textbf{Random qualitative examples from SynthWiki (GPT Image 2, flat-design), 8/10.} Continuation of \cref{fig:supp_qual_chatgpt_g1}.}
  \label{fig:supp_qual_chatgpt_g8}
\end{figure*}

\begin{figure*}[t]
  \centering
  \includegraphics[width=\linewidth]{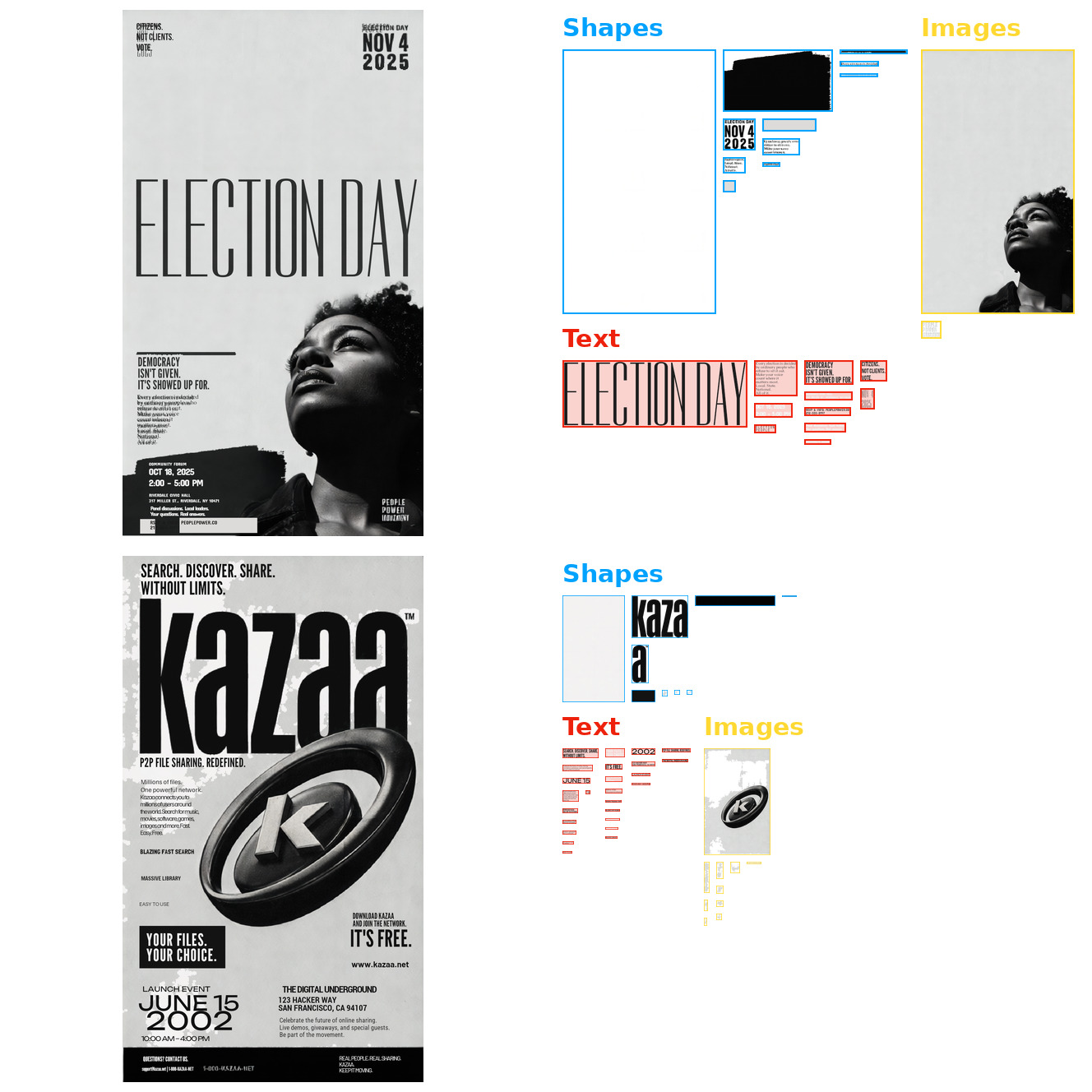}
  \caption{\textbf{Random qualitative examples from SynthWiki (GPT Image 2, flat-design), 9/10.} Continuation of \cref{fig:supp_qual_chatgpt_g1}.}
  \label{fig:supp_qual_chatgpt_g9}
\end{figure*}

\begin{figure*}[t]
  \centering
  \includegraphics[width=\linewidth]{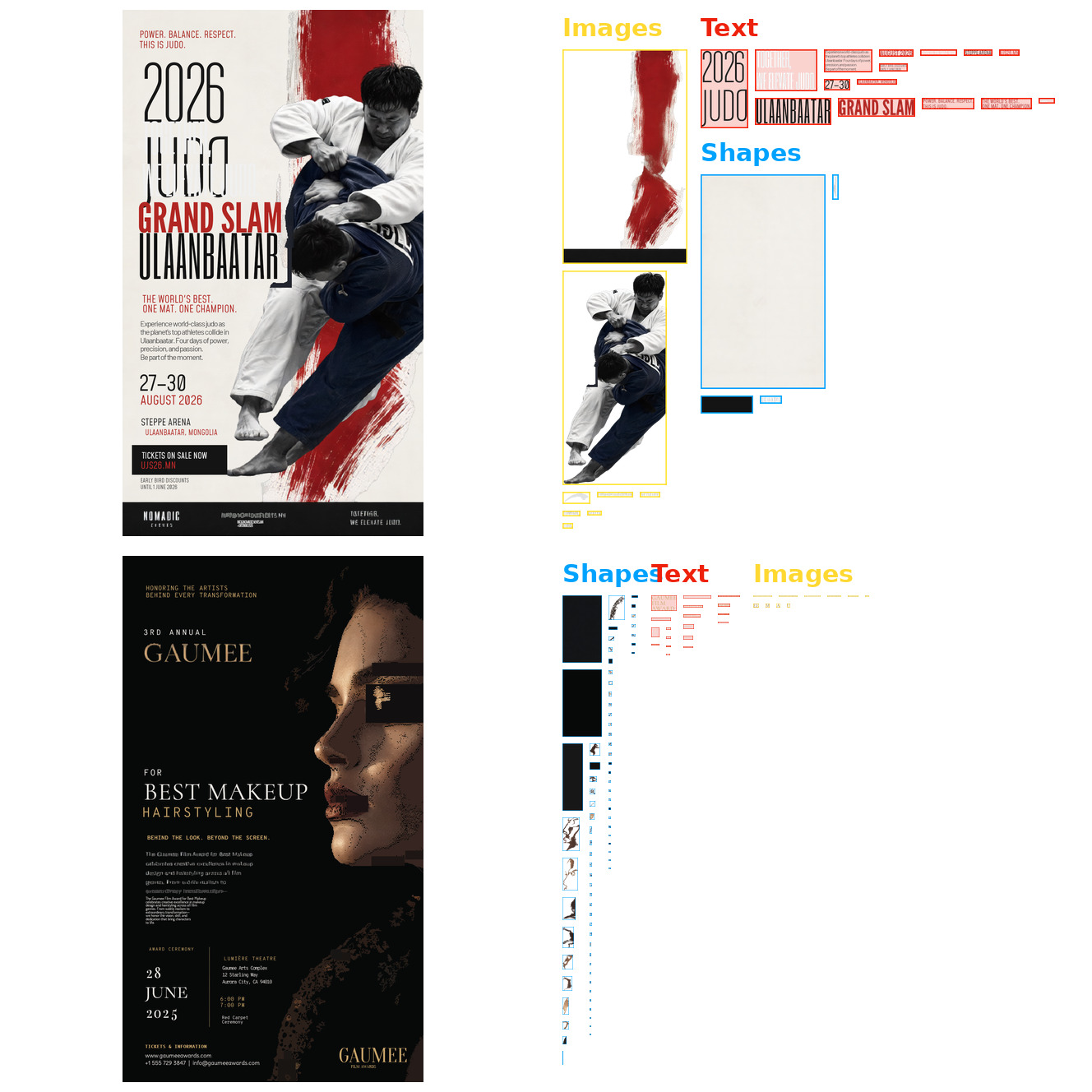}
  \caption{\textbf{Random qualitative examples from SynthWiki (GPT Image 2, flat-design), 10/10.} Continuation of \cref{fig:supp_qual_chatgpt_g1}.}
  \label{fig:supp_qual_chatgpt_g10}
\end{figure*}

Under the same sampling and visualization protocol, \Cref{fig:supp_qual_chatgpt_g1,fig:supp_qual_chatgpt_g2,fig:supp_qual_chatgpt_g3,fig:supp_qual_chatgpt_g4,fig:supp_qual_chatgpt_g5,fig:supp_qual_chatgpt_g6,fig:supp_qual_chatgpt_g7,fig:supp_qual_chatgpt_g8,fig:supp_qual_chatgpt_g9,fig:supp_qual_chatgpt_g10} show 20 designs sampled uniformly at random from the SynthWiki flat-design subset. For each design we display the re-rendered composite on the left and the per-element decomposition (text in red, images in yellow and shape elements in blue) shelf-packed on the right.

\end{document}